\documentclass{article} % For LaTeX2e
\usepackage{./style/iclr2027_conference,times}
\usepackage[T1]{fontenc}

\usepackage{amsmath,amsfonts,bm}

\def\eqref#1{equation~\ref{#1}}
\def\1{\bm{1}}

\DeclareMathAlphabet{\mathsfit}{\encodingdefault}{\sfdefault}{m}{sl}
\SetMathAlphabet{\mathsfit}{bold}{\encodingdefault}{\sfdefault}{bx}{n}

\usepackage{hyperref}
\usepackage{xcolor}
\usepackage{url}
\usepackage{cleveref}

\usepackage{graphicx}

\usepackage[ruled,vlined]{algorithm2e}
\usepackage[most]{tcolorbox}
\usepackage{booktabs}
\usepackage{multirow}
\usepackage[table]{xcolor}
\usepackage{amsmath,amssymb}
\usepackage{amsthm}
\tcbuselibrary{skins}

\definecolor{green0}{HTML}{D6D2C5}
\definecolor{green1}{HTML}{ACA795}
\definecolor{green2}{HTML}{7C7E62}
\definecolor{green3}{HTML}{5E6049}
\definecolor{green4}{HTML}{404230}
\hypersetup{
    citecolor=green2,
    linkcolor=green2,
    urlcolor=green2
}
\title{Noise-conditioned Q-Adjoint Anchoring}

\newcommand{\namebox}[1]{\setlength{\fboxsep}{2pt}\colorbox{green0!25}{#1}}

\author{%
\namebox{Sungyoung Lee}$^{1,2}$\hspace{1.2em}%
\namebox{Dongsu Lee}$^{1}$\hspace{1.2em}%
\namebox{Dongjun Kim}$^{1}$\hspace{1.2em}%
\namebox{Keshav K. Pingali}$^{1}$\\[4pt]
\normalfont $^{1}$The University of Texas at Austin \quad
\normalfont $^{2}$\texttt{sylee@utexas.edu}
}

\iclrfinalcopy % Uncomment for camera-ready version, but NOT for submission.
\begin{document}

\maketitle

\begin{abstract}
We propose \textcolor{green2}{\textbf{Noise-conditioned Q-Adjoint Anchoring (NQA)}}, an inference-efficient technique that advances the state-of-the-art in offline-to-online reinforcement learning (RL). Expressive RL approaches combining generative policies, distributional critics, and action chunking achieve strong performance, yet incur substantial computational overhead. For efficient inference, multi-step integration in diffusion and flow policies can be replaced with straight flow sampling, but existing approaches encounter two expressivity limitations during training. Specifically, they struggle to (1) directly leverage critic guidance along straight flow trajectories and (2) capture distributional returns while reducing bootstrapping bias. To address these limitations, NQA introduces two algorithmic innovations. First, for policy learning, \textcolor{green1}{\textbf{Q-Adjoint Anchoring}} applies Adjoint Matching to propagate critic gradients along straight flow trajectories while eliminating multi-step forward SDE integration. Second, for value learning, \textcolor{green1}{\textbf{Noise-conditioned Q-Chunking}} estimates optimistic values within the return distribution while mitigating bias accumulation and maintaining a short policy execution horizon. In robotic locomotion and manipulation tasks, NQA achieves both high computational efficiency and strong task performance. To the best of our knowledge, NQA is the first method to achieve an average success rate above 90\% on one of the most challenging tasks in OGBench, \texttt{humanoidmaze-giant-navigate}.
\href{https://github.com/brianlsy98/NQA}{[Code]}
\end{abstract}

\begin{figure}[h]
    \centering
    \vskip -0.05in
    % Trim format: trim={left bottom right top}

    \includegraphics[trim=0mm 15mm 0mm 15mm, clip, width=\textwidth]{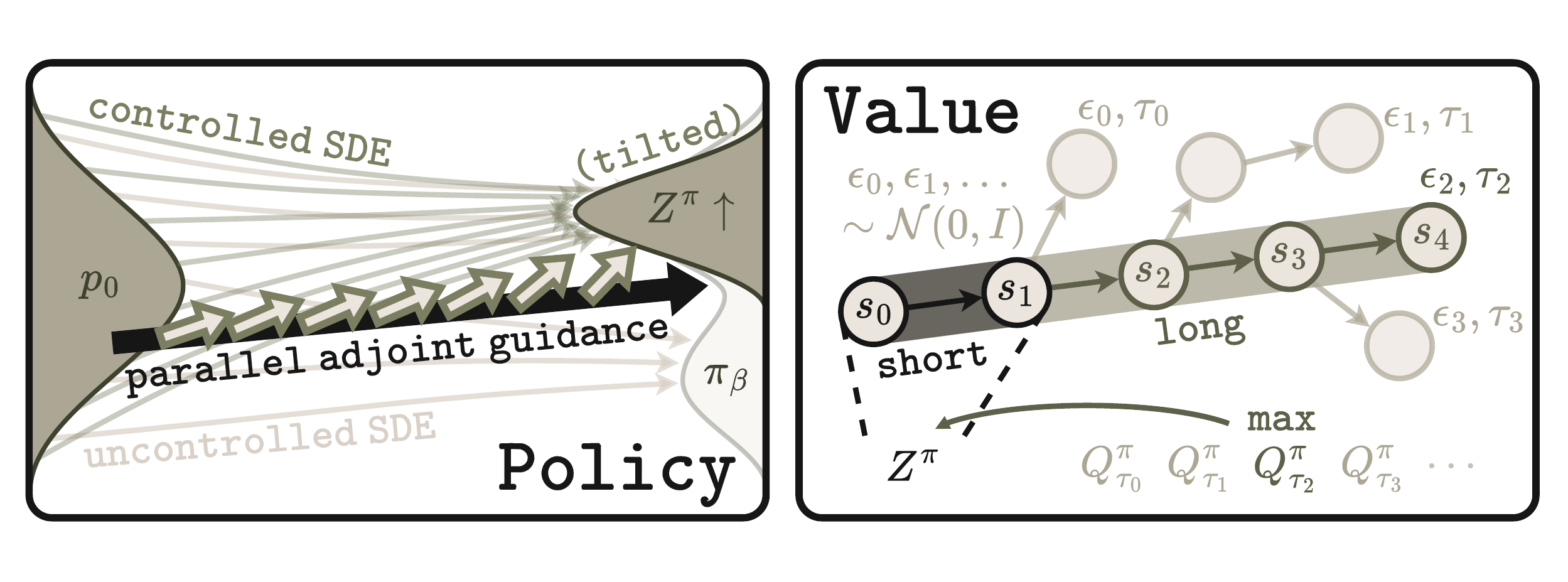}
    \vspace{-0.25in}
    \caption{\textbf{Overview of NQA.} (\textit{Left}) \textcolor{green1}{\textbf{Q-Adjoint Anchoring}} regularizes straight action trajectories toward flow representing the ``tilted'' behavior policy distribution. (\textit{Right}) \textcolor{green1}{\textbf{Noise-conditioned Q-Chunking}} models full return distributions and extracts the maximum for the short-horizon policy.}
    \label{fig:overview}
    \vskip -0.05in
\end{figure}

\section{Introduction} \label{sec:intro}
Offline-to-online reinforcement learning (RL) seeks optimal sequential decision-making strategies through the active \textit{reuse of data}. Since data collection can be expensive, this line of work first trains policies offline~\citep{fujimoto2019batchrl,levine2020offline} on pre-collected datasets, and subsequently fine-tunes them online~\citep{nakamoto2023cal,ball2023efficient,lee2025scenario} while expanding the dataset through direct environment interactions. Because these datasets are often collected by a diverse mixture of behavior policies, effective data reuse calls for \textit{expressive} policy and value function classes capable of capturing complex probability distributions in the data.

Expressivity has therefore been actively pursued in both policy and value learning. For policy learning, diffusion/flow-based modeling~\citep{ho2020ddpm,song2020score,chi2025diffusionpolicy} and action chunking~\citep{lai2022action,zhao2023act} are two widely adopted approaches. Diffusion and flow policies address the limited ability of unimodal Gaussian policies to represent multimodal action distributions, whereas action chunks enable policies to model temporally extended action sequences. For value learning, two prominent directions are distributional RL~\citep{bellemare2017distributional} and Q-chunking~\citep{li2026qc}. Distributional critics model return distributions rather than expected returns alone, whereas Q-chunking takes action chunks as critic inputs to reduce bias accumulation from single-horizon bootstrapping and off-policy execution.
However, such expressivity gains often come at the cost of increased computational complexity. For instance, diffusion and flow policies require iterative sampling to solve the underlying stochastic or ordinary differential equations (SDEs/ODEs), while distributional critics require multiple quantile/expectile estimates or repeated evaluations across noise samples. Action chunking further increases the computational burden.

Consequently, generative policies that omit timestep inputs are highly desirable for inference-efficient offline-to-online RL. Unlike standard generative policies that require multi-step integration, these policies bypass iterative sampling to drastically reduce latency in time-sensitive domains such as robotics. While theoretically retaining the flexibility to model complex action distributions~\citep{mazoure2020leveraging}, they also remain computationally efficient when critic bootstrapping requires evaluating future policy outputs, similar to other inference-efficient approaches~\citep{espinosa2025shortcut,wang2026meanflow}. Despite these advantages, prior work has largely focused on iterative policies with intermediate timestep inputs, motivating the following research question:

\begin{center}
\textcolor{green3}{\textbf{\textit{``Can straight flow policies without timestep inputs solve challenging offline-to-online RL tasks?''}}}
\end{center}

Existing approaches suffer from two primary limitations. 
\begin{enumerate} 
\item In the absence of multi-step flow iterations, directly leveraging critic gradients \textit{at the flow-trajectory level} is challenging, even though such guidance significantly improves multi-step policies~\citep{li2026qam}. This is because generative policies without timestep inputs bypass intermediate flow states, only indirectly modeling the straight flow trajectories. 

\item Current distributional RL methods suffer from \textit{bias accumulation}. While critics with action chunk inputs reduce bootstrapping and off-policy bias~\citep{li2026qc,li2026dqc,song2026chunk}, existing distributional critics do not benefit from this architecture~\citep{dabney2018iqn,dong2026value}, defaulting instead to standard temporal-difference (TD) learning.
\end{enumerate}

To address these problems, we propose \textcolor{green2}{\textbf{Noise-conditioned Q-Adjoint Anchoring (NQA)}}.  \Cref{fig:overview} shows the high-level overview with two components targeting policy and value learning. 
\begin{enumerate}

\item \textcolor{green1}{\textbf{Q-Adjoint Anchoring}} applies Adjoint Matching~\citep{domingo2025adjointmatching,li2026qam} to propagate critic gradients along the flow, while compressing iterative forward SDE integration into one-step flow sampling. The key intuition is that a straight flow trajectory can be interpreted as a forward SDE trajectory, where Brownian noise and the control term jointly correct drift to maintain straight paths (\Cref{fig:insights}, left). 

\item \textcolor{green1}{\textbf{Noise-conditioned Q-chunking}} adopts a noise-conditioned critic~\citep{lee2026fan} to model return distributions, mitigating bias accumulation via Q-chunking while overcoming the challenges of long-horizon policy execution. Our insight is that tracking optimistic returns with a noise-conditioned critic enables both a long critic action input and a short policy execution horizon (\Cref{fig:insights}, right).
\end{enumerate}

% Our experimental results show that 
Across both offline and offline-to-online RL experiments, NQA not only outperforms prior approaches, but is also the first to solve one of the most challenging tasks in recent robotics benchmarks: on the 
\texttt{humanoidmaze-giant-navigate-singletask} task in 
OGBench~\citep{park2025ogbench}, NQA achieves over 90\% average success rate  with the highest inference efficiency, while remaining training-efficient even with distributional critics. These results demonstrate the efficiency and expressivity of our approach in pushing the frontier of offline-to-online RL.

\begin{figure}[t]
    \centering
    \vskip -0.15in
    % Trim format: trim={left bottom right top}
    \includegraphics[trim=10mm 10mm 0mm 10mm, clip, width=\textwidth]{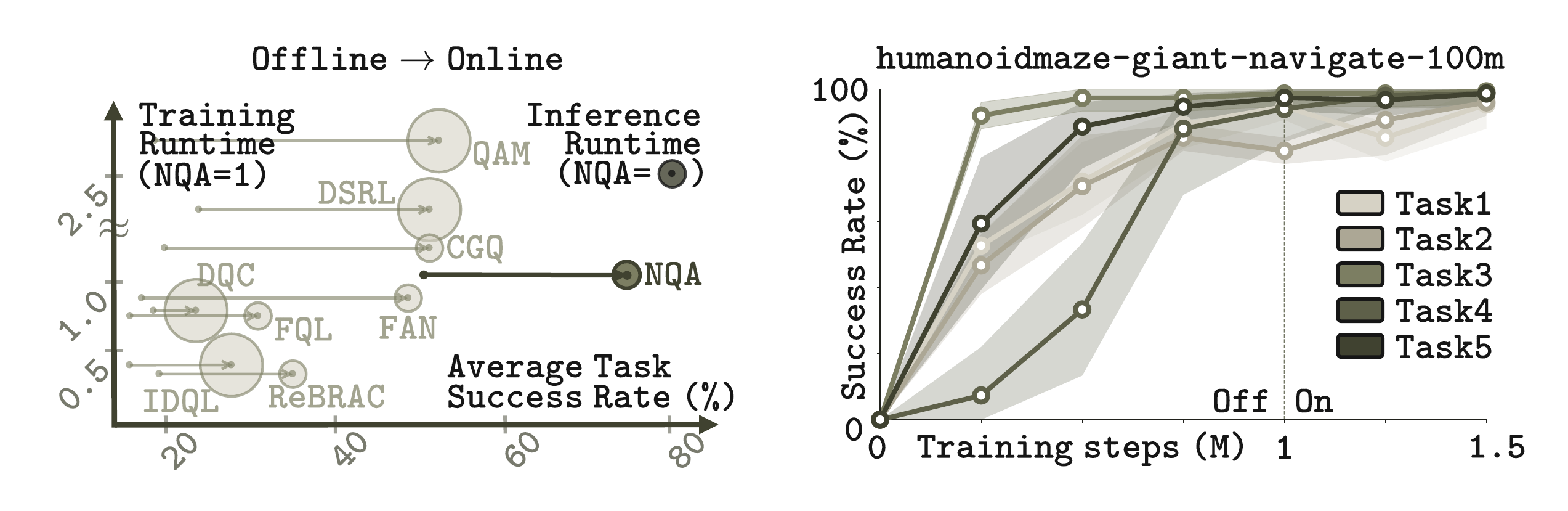}
    \vspace{-0.25in}
    \caption{\textbf{Performance.} (\textit{Left}) NQA demonstrates high task performance and efficiency. (\textit{Right}) NQA solves long-horizon humanoid navigation tasks while considering a horizon length of $15$.}
    \label{fig:performance}
    \vskip -0.15in
\end{figure}

Our contributions are threefold:
\begin{enumerate}
    \item \textcolor{green1}{\textbf{Q-Adjoint Anchoring}} bypasses the multi-step forward SDE integration of Adjoint Matching, guiding the policy with critic gradients propagated directly along the straight flow.
    \item \textcolor{green1}{\textbf{Noise-conditioned Q-chunking}} captures distributional returns while mitigating bootstrapping and off-policy bias accumulation, and also maintains short policy execution horizon.
    \item As in \Cref{fig:performance}, \textcolor{green2}{\textbf{NQA}} solves challenging continuous control tasks with peak inference efficiency. Moreover, considering for longer horizons improves performance on OGBench \texttt{humanoidmaze-giant-navigate}, unlocking the potential of scalable off-policy RL.
\end{enumerate}

\vspace{-0.05in}
\section{Related Work}
\label{sec:related}
\vspace{-0.05in}
% \subsection{Off-Policy Reinforcement Learning}

% \textbf{Offline RL.}
% Offline RL learns from a fixed dataset without further environment interaction and is vulnerable to value overestimation on actions outside the dataset support~\citep{fujimoto2019batchrl,levine2020offline}.
% Prior work controls this distribution shift through behavior regularization~\citep{wu2019behavior,peng2019advantage,fujimoto2021minimalist,tarasov2023rebrac}, conservative value learning~\citep{kumar2020conservative}, or in-sample policy improvement~\citep{kostrikov2021iql,garg2023extreme,xu2023offline}.

% \textbf{Online Off-Policy RL.}
% Online off-policy RL reuses replayed transitions and stabilizes bootstrapped learning through target networks, delayed policy updates, or entropy regularization~\citep{mnih2015dqn,fujimoto2018td3,haarnoja2018sac}.

% \textbf{Offline-to-Online RL.}
% Offline-to-online RL initializes from prior data and stabilizes subsequent adaptation through advantage-weighted updates~\citep{nair2020awac}, balanced replay and pessimistic ensembles~\citep{lee2022off2on}, direct reuse of offline data in online actor--critic learning~\citep{ball2023efficient}, or critic calibration~\citep{nakamoto2023calql}.

\subsection{Expressive Policy Learning}
\vspace{-0.05in}

\textbf{Diffusion and Flow Policies} can represent multimodal action distributions beyond conventional unimodal Gaussian policies, and have been widely adopted as expressive policy classes for continuous control~\citep{yang2023dipo,zhang2024entropy,ren2025dppo,chi2025diffusionpolicy,mcallister2026fpo,lyu2026flow}.
Existing methods can be broadly categorized by whether they use \emph{backpropagation through time (BPTT)}, where BPTT directly conduct backpropagation on critic gradients through iterative denoising or flow trajectories~\citep{wang2023diffusionql,he2023diffcps,wang2024diffusion,ding2024consistency}.
However, BPTT incurs high computational costs and unstable gradients, motivating increasing interest in non-BPTT approaches.
Non-BPTT methods can be categorized by whether value-gradient information is used \emph{(1) only at terminal actions} or \emph{(2) also at intermediate generative timesteps}.
The first line of work typically shows high training~\citep{chen2023score,chen2024diffusiontr} or inference efficiency~\citep{wang2025onedp,nguyen2026ofql}, including approaches with rejection sampling~\citep{hansen2023idql}, behavior regularization~\citep{gao2025behavior}, or latent-space optimization~\citep{wagenmaker2025steering}.
Methods in the second category provide more fine-grained policy optimization through reweighted score matching~\citep{ma2025efficient}, guidance~\citep{fang2025dac,zhou2026qgf}, lean adjoints~\citep{li2026qam,dong2026trust}, or timestep-conditioned value functions~\citep{doo2026qflow,oberai2026reversal}.
\textcolor{green2}{\textbf{NQA}} belongs to the second category, but combines ideas from the first category to achieve high efficiency.

\textbf{Action chunking} deals with multi-step action sequences to capture temporal correlations and trajectory-level behaviors~\citep{lai2022action}.
The concept has been successfully applied to imitation learning~\citep{zhao2023act} and RL~\citep{park2026mac,kim2026deas,seo2026coarse}, and has further scaled to large vision-language-action (VLA) models for complex sequential decision-making problems~\citep{black2024pi0,intelligence2025pi05,dong2026expo,dong2026expoft}.
Long-horizon action chunks suit well with diffusion and flow models, because of their ability to model complex high-dimensional distributions~\citep{janner2022planning,karunratanakul2024optimizing,seo2026stressdream}.
In this work, \textcolor{green2}{\textbf{NQA}} structures its policy to output action chunks, leveraging flow models to capture the complex distributions induced by sequence-level action modeling.

\vspace{-0.02in}
\subsection{Expressive Value Learning}
\vspace{-0.03in}
\textbf{Distributional RL} models the full distribution of returns rather than their expectations~\citep{morimura2010nonparametric}.
This distributional return information is used to address risk-sensitive~\citep{kim2023trust,ma2025dsac}, risk-seeking~\citep{cho2023pitfall}, or standard RL problems~\citep{ma2021codac} with stronger theoretical guarantees~\citep{wang2023benefits,wang2024more,cho2025bellman}.
While prior work deals with quantiles~\citep{dabney2018qrdqn,dabney2018iqn}, expectiles~\citep{rowland2019statistics}, or generative modeling~\citep{dong2026value}, it often suffers from high computational overhead.
In contrast, \textcolor{green2}{\textbf{NQA}} efficiently captures return distributions by extending the work of \citet{lee2026fan} beyond $TD(0)$.

\textbf{Q-chunking.}
Multi-step TD learning is motivated by the limitations of $TD(0)$, i.e., single-transition TD learning, whose updates suffer from high bias and bootstrapping errors. Updating across $n$ transitions reduces bias at the cost of increased variance~\citep{sutton1998rl,watkins2026learning}.
Recently, Q-chunking~\citep{li2026qc} showed that passing action chunks directly to the critic mitigates off-policy and bootstrapping bias accumulated by $TD(0)$. However, it can suffer from suboptimal policies with actions fixed throughout long execution horizon. To address this, decoupled Q-chunking (DQC)~\citep{li2026dqc,song2026chunk} decouples the critic's action input horizon from the policy's execution horizon, preserving the benefit of Q-chunking while reducing the chunk size of the policy. While similar multi-step abstractions have been extended to model-based RL~\citep{park2026mac, chung2026uhm}, \textcolor{green2}{\textbf{NQA}} is model-free and extends the idea of DQC to distributional critics.
\section{Preliminaries}
\label{sec:prelim}

\textbf{Problem setting.}
We consider a Markov decision process (MDP)
$\mathcal{M}=(\mathcal{S},\mathcal{A},r,\rho,P,\gamma)$, where
$\mathcal{S}$ is the state space,
$\mathcal{A}\subseteq\mathbb{R}^{d}$ is the $d$-dimensional action
space,
$r:\mathcal{S}\times\mathcal{A}\rightarrow\mathbb{R}$ is the reward
function, and $\gamma\in(0,1)$ is the discount factor.
Let $\Delta(\mathcal{X})$ denote the set of probability distributions
over a space $\mathcal{X}$. The initial-state distribution is
$\rho\in\Delta(\mathcal{S})$, and the transition kernel is
$P:\mathcal{S}\times\mathcal{A}\rightarrow\Delta(\mathcal{S})$.
We consider a policy
$\pi:\mathcal{S}\rightarrow\Delta(\mathcal{A}^{n})$ that predicts a
sequence of $n$ consecutive actions conditioned on the current state, where $n>1$ corresponds to \emph{action chunking}. Let
$a_{0:n-1}=(a_0,\ldots,a_{n-1})\in\mathcal{A}^{n}$ denote an $n$-step
action chunk, and let $m=nd$ be the total dimension of the policy output. The goal is to find a policy $\pi$ that maximizes the discounted return:
$Q^\pi(s,a)=\mathbb{E}_{\tau\sim P^\pi(\cdot\mid s_0=s,\,a_{0:n-1}=a)}
\left[
\sum_{t=0}^{\infty}
\gamma^t r(s_t,a_t)
\right]$,
where
$\tau=(s_0,a_0,r_0,s_1,a_1,r_1,\ldots)$ denotes a trajectory generated
by executing the action chunk $a\in \mathcal{A}^n$ for the first $n$ steps and
following $\pi$ thereafter.
The policy is trained using the
dataset (or replay buffer)
$\mathcal{D}=\{\tau^{(i)}\}_{i=1}^{N}$ of size $N$, collected by a set of behavior policies that may differ from $\pi$. The dataset is fixed in the offline
setting and may be continually updated through environment interaction
in the online setting. For each state $s$, let
$p_{\mathcal{D}}(\cdot|s)\in\Delta(\mathcal{A}^{n})$ denote the conditional distribution of
action chunks in $\mathcal{D}$. We parameterize this distribution using a behavior policy model $\pi_\beta$, and parameterize $\pi$ with $\pi_\theta$.

\textbf{Flow Matching.}
The behavior policy $\pi_\beta$ can be learned through flow matching~\citep{lipman2022flow,liu2022flow,albergo2022building}. Given a state $s$, flow matching learns a velocity field
$v_\beta(x,t;s):\mathbb{R}^{m}\times[0,1]\rightarrow\mathbb{R}^{m}$ that defines a flow transporting the prior distribution $p_0$ towards the target distribution $p_\mathcal{D}(\cdot|s)$.
The corresponding flow map
$\psi_\beta(x,t;s):\mathbb{R}^{m}\times[0,1]\rightarrow\mathbb{R}^{m}$
is defined by the ordinary differential equation (ODE):
$\frac{d}{dt}\psi_\beta(x,t;s)=
v_\beta\left(\psi_\beta(x,t;s),t;s\right)$, with
$\psi_\beta(x,0;s)=x$.
The flow policy is then defined as $\pi_\beta(\cdot|s)=\left[\psi_\beta(\cdot,1;s)\right]_{\#}p_0
\approx p_{\mathcal D}(\cdot|s)$,
where $\#$ denotes the pushforward operator.
The Optimal Transport (OT)~\citep{villani2009ot} path is typically used, providing $x_t=(1-t)x_0+tx_1$ with
$x_0\sim\mathcal N(0,I_m)$,
$t\sim\operatorname{Unif}([0,1])$, and
$(s,x_1)\sim p_{\mathcal D}$.

Rectified flow~\citep{liu2022flow} and flow matching~\citep{lipman2022flow} learn a velocity field $v_\beta$ whose induced probability path matches the marginal distributions of the interpolation $x_t$, written as $p_t(\cdot|s)$. In other words, $\psi_\beta(x_0,t;s)$ follows $p_t(\cdot|s)$ when $v_\beta$ is optimized for the following loss:
\begin{equation}
\label{eq:cfm_loss}
\mathcal{L}_\text{FM}(\beta)=\mathbb E_{\substack{
(s,x_1)\sim p_{\mathcal D},
x_0\sim\mathcal N(0,I_m),\\
x_t=(1-t)x_0+t x_1,\;
t\sim\operatorname{Unif}([0,1])
}}
\left[
\left\|
v_\beta(x_t,t;s)-(x_1-x_0)
\right\|_2^2
\right].
\end{equation}
Actions following the dataset distribution $p_\mathcal{D}$ can then be sampled by numerically integrating the flow ODE defined by $v_\beta$. However, in this work, we do not sample dataset actions with $v_\beta$, but instead use $v_\beta$ to construct the ODE for the ``tilted'' distribution introduced in the next paragraph.

\textbf{Adjoint Matching}~\citep{domingo2025adjointmatching} aims to learn an exponentially tilted distribution $\tilde{p}_\mathcal{D}\propto p_\mathcal{D}\exp(Q)$, which is a solution to the following stochastic optimal control (SOC) problem:
\begin{equation}
\label{eq:soc}
\begin{aligned}
\min_{u}\quad &
\mathbb{E}\left[
\frac{1}{2}\int_0^1
\left\|u(X_t^u,t;s)\right\|_2^2\,dt
-
Q(s,X_1^u)
\right] \\
\text{s.t.}\quad &
dX_t^u
=
\left[
b_\beta(X_t^u,t;s)
+
\sigma(t)u(X_t^u,t;s)
\right]dt
+
\sigma(t)dB_t,
\qquad
X_0^u\sim p_0.
\end{aligned}
\end{equation}
Here, the expectation is taken over SDE trajectories. $b_\beta$ is the SDE base drift and $\sigma(t)$ is the time-dependent diffusion coefficient of the SDE, and both are fixed for a given SOC problem. $X_t^u$ is the state of the stochastic process, $B_t$ is Brownian motion, and $u$ is the control function.
To obtain the optimal control solution $u$, \citeauthor{domingo2025adjointmatching} introduced the lean adjoint $\tilde a_t$ that satisfies $\frac{d}{dt}\tilde a_t=-\left[\nabla_x b_\beta(X_t^{\bar u},t;s)\right]^\top
\tilde a_t$, and $\tilde a_1=-\nabla_x Q(s,X_1^{\bar u})$. This leads to the Adjoint Matching loss:
\begin{equation}
\label{eq:adjoint_matching}
\mathcal{L}_{\mathrm{AM}}(u)
=
\mathbb{E}
\left[
\int_0^1
\frac{1}{2}
\left\|
u(X_t^{\bar u},t;s)
+
\sigma(t)^\top
\tilde a_t
\right\|_2^2
\,dt
\right],
\qquad
\bar u=\operatorname{stopgrad}(u),
\end{equation}
where they first generate the forward SDE controlled process $X_t^{\bar u}$, and perform vector--Jacobian products (VJPs) to numerically solve the ODE of $\tilde a_t$.
\textcolor{green2}{\textbf{NQA}} embraces these forward and backward processes, but replaces forward numerical integration with a single-step flow sampling.

\textbf{Flow Anchoring}~\citep{lee2026fan} enables efficient behavior regularization of straight flow policies.
The main idea is to bypass iterative sampling during training, using the following objective:
\begin{equation}
\label{eq:flow_anchoring}
    \mathcal{L}_\text{FA}(\theta) = \mathbb{E}_{s \sim \mathcal{D}, z \sim p_0, t \sim \mathcal{U}(0,1)} \left[ \left\Vert{} \left( \mu^\pi_\theta(s, z) - z \right) - v_\beta \big((1-t)\,z + t\,\bar\mu^\pi_\theta(s, z), t; s \big) \right\Vert{}_2^2 \right].
\end{equation}
Here, $\mu^\pi_\theta$ is the straight flow action sampler for the learning policy $\pi_\theta$ with $\bar \mu_\theta^\pi=\operatorname{stopgrad}(\mu^\pi_\theta)$, and $v_\beta$ is the velocity field that forms the behavior policy distribution $\pi_\beta$. Minimizing Eq.\ref{eq:flow_anchoring} is known to minimize an upper bound on the Wasserstein-2 ($W_2$) distance between $\pi_\beta$ and $\pi_\theta$. \textcolor{green2}{\textbf{NQA}} adopts this efficient training mechanism, but anchors $\mu^\pi_\theta$ to the flow of the tilted distribution.

\textbf{Noise-conditioned Q-Learning (NQL).}
\cite{lee2026fan} recently noted that tracking multiple distributional critic samples is inefficient since the optimal value changes during policy improvement. To this end, NQL mainly tracks optimistic value estimates within the return distribution:
\begin{equation}
\label{eq:nql}
    \begin{aligned}
        \mathcal{L}_Q(\phi) &= \mathbb{E}_{\substack{(s,a,r,s')\sim\mathcal{D},\\ \epsilon'\sim\mathcal{N}(0,I_d)}} \left[ \left( Q_\phi(s,a,\epsilon') - \left(r + \gamma \, Z_\psi(s', \mu^\pi_\theta(s',\epsilon'))\right) \right)^2 \right], \\
        \mathcal{L}_Z(\psi) &= \mathbb{E}_{\substack{(s,a)\sim\mathcal{D},\\ \epsilon\sim\mathcal{N}(0,I_d)}} \left[ L^\kappa_2 \left( Q_{\hat\phi}(s, a, \epsilon) - Z_\psi(s, a) \right) \right].
    \end{aligned}
\end{equation}
Here, ${L}^\kappa_2(\hat{x}-x)=|\kappa - \mathbf{1}((\hat{x}-x) < 0)|(\hat{x}-x)^2$ lets \(x\) capture the \(\kappa\)-expectile of the \(\hat{x}\) distribution~\citep{newey1987asymmetric}. \(\phi\) parameterizes the distributional critic with its target network parameter \(\hat{\phi}\), and $\psi$ is the parameter for optimistic value estimates targeting for ${\operatorname{lim}}_{\kappa\to 1^-}Z_\psi(s,a)\approx\operatorname{ess\,sup}_\epsilon Q_\phi(s,a,\epsilon)$. Following \cite{lee2026fan}, we fix $\kappa=0.9$ across all experiments, and compute the adjoints with respect to $Z_\psi$ while incorporating the Q-chunking formulation.
\section{Why should we use Adjoints and Distributional Returns?}
\label{sec:obs}

In offline-to-online RL, directly maximizing the value can lead to severe out-of-distribution (OOD) action choices and training instability~\citep{kumar2019stabilizing, nair2020awac, fedus2020revisiting}. To prevent OOD actions, we focus on the following behavior-constrained value maximization problem:
\begin{equation}
\label{eq:constrained_opt}
\max_{\pi}\;\mathbb{E}_{a\sim\pi(\cdot|s)}\left[Q(s,a)\right] \qquad \text{s.t.}\qquad D_{\mathrm{KL}}\left(\pi(\cdot|s) \parallel p_{\mathcal{D}}(\cdot|s)\right) \le \delta,
\end{equation}
where $\delta > 0$ bounds the reverse Kullback--Leibler (KL) divergence, strictly preventing actions outside the dataset action distribution $p_{\mathcal{D}}$. The closed-form solution to Eq.\ref{eq:constrained_opt} is an exponentially tilted distribution, and Adjoint Matching provides a practical sampling method for this solution.
To this end, we begin by analyzing how adjoints and expressive $Q$-value estimates affect offline-to-online RL performance. Specifically, we evaluate on the default \texttt{singletask} robotic manipulation environments \texttt{cube-double-play} and \texttt{puzzle-4x4-play} from OGBench~\citep{park2025ogbench}.

\begin{figure}[b]
    \centering
    \vskip -0.1in
    % Trim format: trim={left bottom right top}
    \includegraphics[trim=10mm 2mm 5mm 5mm, clip, width=\textwidth]{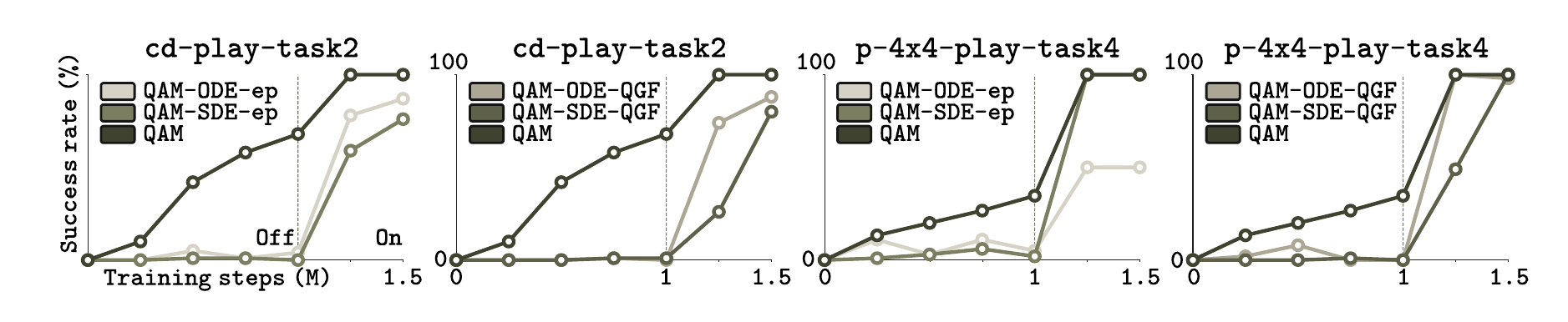}
    \vspace{-0.3in}
    \caption{\textbf{Obs 1.} Adjoint propagation outperforms methods relying on terminal critic gradients.}
    \label{fig:obs1}
    % \vskip -0.15in
\end{figure}

\textbf{Observation 1: Adjoints provide better solutions than terminal critic gradients.}
Multi-step flow methods, \textit{e.g.}, Q-Adjoint Matching (QAM)~\citep{li2026qam}, effectively solve challenging continuous control tasks. Their key distinction from non-iterative flow methods is that they propagate critic gradient information along the entire flow trajectory (\textit{e.g.}, adjoints in QAM). To evaluate the necessity of this trajectory-propagated gradient information, we compare QAM against four variants that omit propagation: \textit{(i) QAM-SDE-endpoint}, \textit{(ii) QAM-ODE-endpoint}, \textit{(iii) QAM-SDE-QGF}, and \textit{(iv) QAM-ODE-QGF}. The \textit{SDE} and \textit{ODE} variants use forward SDE and ODE integrations for action sampling. The \textit{endpoint} variants obtain terminal value gradients with respect to each sampled action, and guide intermediate velocity fields using these gradients. Similarly, the \textit{QGF} variants also guide intermediate velocity fields with terminal value gradients, but compute them with respect to the estimated target action $\widehat{x}_1(t) = x_t + (1-t)v_\beta(s,x_t,t)$, following QGF~\citep{zhou2026qgf}.

\Cref{fig:obs1} compares the performance of QAM against the four variants, where QAM outperforms both \textit{endpoint} and \textit{QGF} variants. This indicates that adjoint-based gradient propagation is more effective than terminal critic gradients, motivating inference-efficient methods that leverage adjoints within non-iterative action sampling frameworks.

\textbf{Observation 2: NQL improves performance with short-horizon policy execution, but naive combination with Q-chunking can degrade performance.}
In theory, Q-chunking (QC)~\citep{li2026qc} mitigates bias accumulation in standard TD learning, while NQL orthogonally leverages distributional returns. To evaluate how these theoretical advantages translate to empirical performance, we retain the policy learning mechanism of Flow Q-Learning (FQL)~\citep{park2025fql} and compare six value-learning variants: \textit{(i) FQL-TD(1)}, \textit{(ii) FQL-TD(5)}, \textit{(iii) FQL-QC(5)}, \textit{(iv) NFQL-TD(1)}, \textit{(v) NFQL-TD(5)}, and \textit{(vi) NFQL-QC(5)}. The \textit{TD(n)} variants apply standard TD learning, whereas the \textit{QC(5)} variants condition critics on five-step action sequence outputs from the policy. The \textit{NFQL} variants incorporate distributional returns following Eq.\ref{eq:nql}.

\begin{figure}[h]
    \centering
    % \vspace{-0.2in}
    % Trim format: trim={left bottom right top}
    \includegraphics[trim=10mm 2mm 5mm 5mm, clip, width=\textwidth]{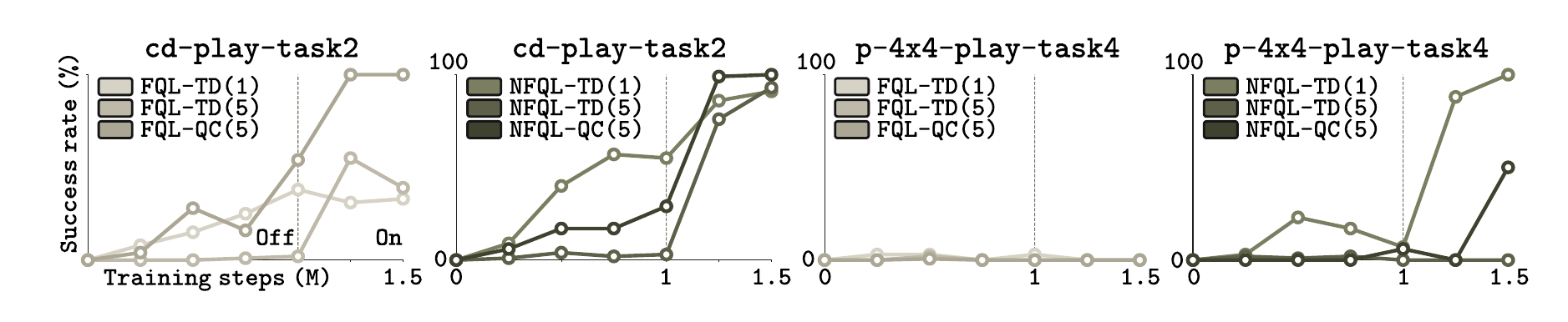}
    \vspace{-0.3in}
    \caption{\textbf{Obs 2.} Average task performance improves with the use of distributional critics, but the combination of \textit{NFQL} and \textit{QC} does not always lead to better performance.}
    \label{fig:obs2}
    \vskip -0.05in
\end{figure}

\Cref{fig:obs2} demonstrates how NQL and Q-chunking affects task performance. Comparing the first two and the latter two plots, we observe that NQL generally improves performance with FQL. However, focusing on the right-most plot, applying Q-chunking to NQL doesn't lead to better performance. In fact, for the \texttt{cube-double-play-task2} cases, \textit{NFQL} only improves \textit{TD} variants. Since the \textit{TD} variants have shorter policy execution horizon than \textit{QC}, this motivates how to design the algorithm that connects Q-chunking with both distributional critics and short-horizon policies.

\section{Noise-conditioned Q-Adjoint Anchoring (NQA)} \label{sec:method}

\begin{figure}[h]
    \centering
    % Trim format: trim={left bottom right top}
    % \vspace{-0.1in}
    \includegraphics[trim=0mm 15mm 0mm 15mm, clip, width=\textwidth]{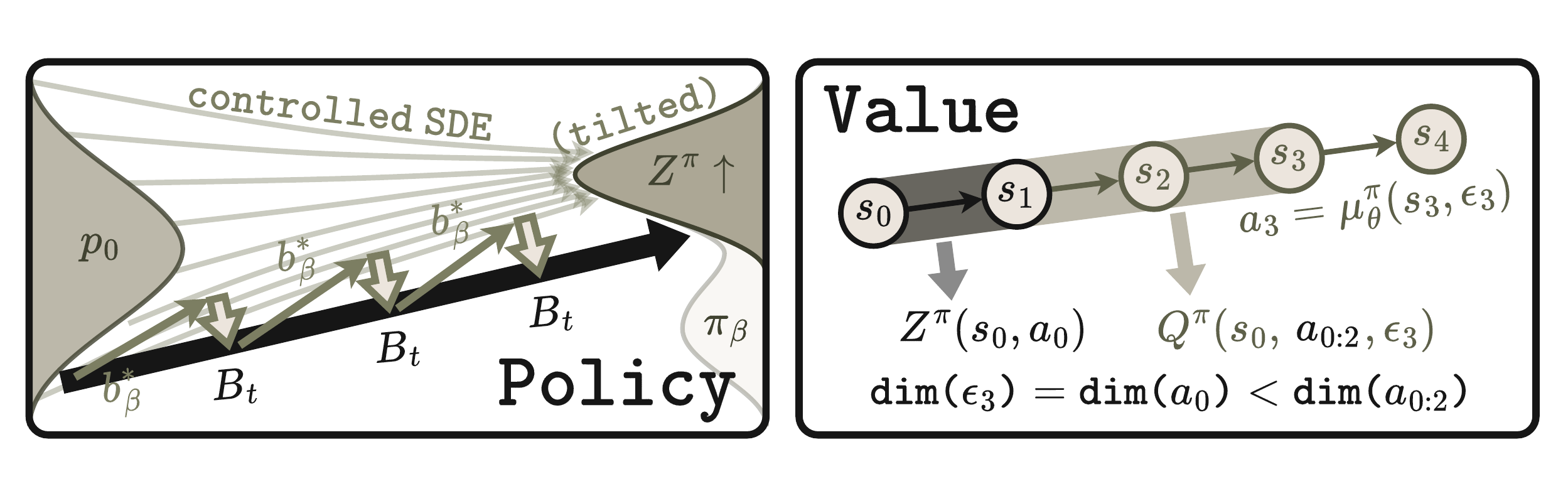}
    \vspace{-0.2in}
    \caption{\textbf{Insights.} (\textit{Left}) Straight flow trajectories can arise within the controlled SDE, calibrated by the Brownian motion term $B_t$. (\textit{Right}) Short-horizon policy execution ($a_0$) can be retained while incorporating Q-chunking ($a_{0:2}$) for distributional returns.}
    \label{fig:insights}
    % \vskip -0.05in
\end{figure}

\Cref{sec:obs} highlights the possible benefits of adjoints, distributional returns, and short-horizon policy execution. To this end, we aim to integrate straight flow policies with these three key components. However, two challenges remain: first, directly applying Adjoint Matching to straight flows is non-trivial, and second, combining the benefits of Q-chunking and short-horizon policy execution remains unexplored for distributional RL. We propose \textcolor{green2}{\textbf{NQA}} to address both challenges, using insights illustrated in \Cref{fig:insights} for (1) policy learning and (2) value learning.

\textbf{(1) Straight flow policies can directly make use of the adjoints.} QAM introduces a variant called QAM-F that learns straight flow policies using adjoints. However, QAM-F \textit{indirectly} applies Adjoint Matching to straight flows, since it applies Adjoint Matching to multi-step flow policies and then distills them. Direct application of Adjoint Matching requires adjoint propagation through straight flow trajectories, which becomes possible with our insight illustrated in \Cref{fig:insights} \textit{(Left)}. If we interpret the straight flow through the optimal controlled drift \(b_\beta^*\) and Brownian noise \(B_t\), it can be viewed as a surrogate realization of the optimal controlled process. This motivates propagating adjoints along the straight trajectory to obtain information about the tilted distribution without iterative forward SDE integration. In \Cref{sec:qaa}, we describe \textcolor{green1}{\textbf{Q-Adjoint Anchoring}} based on this insight, which combines Q-Adjoint Matching with Flow Anchoring (Eq.\ref{eq:flow_anchoring}).

\textbf{(2) Distributional returns with Q-chunking can enable short-horizon policy execution.}
\citet{park2026horizon} highlighted that bias reduction in value learning is crucial for scalable RL performance. Furthermore, \citet{li2026dqc} and \citet{song2026chunk} demonstrated that when mitigating critic bias, one should avoid executing long-horizon action sequences at every inference step. In \Cref{sec:nqc}, we introduce \textcolor{green1}{\textbf{Noise-conditioned Q-Chunking}}, which extends distributional RL to accommodate short-horizon policy execution while mitigating bias accumulation via Q-chunking~\citep{li2026qc}.

%%%%%%%%%%%%%%%% PseudoCode %%%%%%%%%%%%%%%%
\newtcbox{\UpdateTagBox}{
    on line,
    enhanced,
    colback=green1,
    opacityback=0.35,
    colframe=green1,
    opacityframe=0,
    boxrule=0pt,
    arc=0.8mm,
    boxsep=0pt,
    left=1.5pt,
    right=1.5pt,
    top=0.7pt,
    bottom=0.7pt,
    nobeforeafter
}

\newcommand{\UpdateTag}[1]{%
    \UpdateTagBox{%
        \strut\textcolor{green4}{\textbf{#1}}%
    }%
}

\SetKwProg{Fn}{Function}{:}{}
\SetKwFunction{PolicyUpdate}{PolicyUpdate}
\SetKwFunction{ValueUpdate}{ValueUpdate}

\begin{algorithm}[b]
\caption{Noise-conditioned Q-Adjoint Anchoring (NQA)}
\label{alg:training}
\small

\begin{minipage}[t]{0.4\linewidth}
\vspace{-0.05in}

\BlankLine

\textbf{Policy Parameters:}
$\beta,\theta$\;

\textbf{Value Parameters:}
$\phi,\psi$\;

\textbf{Hyperparameters:}
$\alpha,\lambda$\;

\BlankLine

\For{$k=1,\ldots,K$}{
    Sample an $H$-step batch
    $\mathcal B_H\sim\mathcal D$\;

    $\mathcal B_H
    =
    \{(s_i,a_i,r_i,s_{i+1})\}_{i=0}^{H-1}$\;

    \ValueUpdate{$\mathcal B_H$}\;

    \PolicyUpdate{$\mathcal B_H$}\;

}

\BlankLine

\end{minipage}
\hfill
\begin{minipage}[t]{0.55\linewidth}
\vspace{0pt}

\BlankLine

\vspace{-0.05in}

\Fn{\ValueUpdate{$\mathcal B_H$}}{

    \UpdateTag{Update $Q_\phi$}
    by noise-conditioned TD learning
    (Eq.\ref{eq:nqc_q})\;

    \UpdateTag{Update $Z_\psi$}
    by upper expectile regression
    (Eq.\ref{eq:nqc_z})\;
}

\BlankLine

\Fn{\PolicyUpdate{$\mathcal B_H$}}{

    \UpdateTag{Update $v_\beta$}
    by behavior flow matching
    (Eq.\ref{eq:cfm_loss})\;

    Estimate the tilted velocity $v_\beta^*$
    using $\alpha,\lambda$
    (Eqs.~\ref{eq:adjoint_cal}--\ref{eq:tilted_vector_field})\;

    \UpdateTag{Update $\mu_\theta^\pi$}
    by anchoring to $v_\beta^*$
    (Eq.\ref{eq:aa})\;
}

\end{minipage}

\end{algorithm}
%%%%%%%%%%%%%%%%%%%%%%%%%%%%%%%%%%%%%%%%%%%%

%% DS.08.30: Suggestion. Putting a toy example here (or after method, i.e., 4.3) to show our insight and motivation about ODE approximation about controlled SDE. 
%% DS.08.30: Showing Oracle (SDE) < NQA (adjoint anchoring) <<< flow anchoring. Major metric might be W2 error(?) - CGQ's toy example is good to compare NQA and flow anchoring, but not sure.

\subsection{Policy Learning: Q-Adjoint Anchoring}
\label{sec:qaa}
To realize our first insight, we jointly train $v_\beta$ and $\mu_\theta^\pi$, where $v_\beta$ estimates the velocity field of the behavior policy $\pi_\beta\approx p_\mathcal{D}$, and $\mu_\theta^\pi$ is a straight flow action sampler for the learning policy $\pi_\theta\approx\pi$.

\textbf{Adjoint propagation along straight flows.}
Given $s\in\mathcal{S}$, $\epsilon\sim\mathcal{N}(0,I_m)$, and $t\sim\operatorname{Unif}([0,1])$, $a_\theta=\mu_\theta^\pi(s,\epsilon)$ defines the linear interpolation $x_{t,\theta}=(1-t)\epsilon+t a_\theta$. Using $v_\beta$ trained with Eq.\ref{eq:cfm_loss}, we obtain the adjoint $\tilde a_t$ by solving the following ODE backward in time:
\begin{equation}
\label{eq:adjoint_cal}
\frac{d}{dt}\tilde a_t=-\left[\nabla_x \left(2v_\beta(x_{t,\bar\theta},t;s)-\frac{x_{t,\bar\theta}}{t}\right)\right]^\top
\tilde a_t, \qquad \tilde a_1=-\frac{1}{\alpha}\nabla_x Z_{\bar\psi}(s,a_{\bar\theta}),
\end{equation}
where $\bar\cdot$ over $\theta$ and $\psi$ indicates the $\operatorname{stopgrad}$ operation, and $\alpha$ is a temperature hyperparameter. The computational advantage over prior work arises because the intermediate states $x_{t,\bar\theta}$ can be constructed in \textit{parallel}, without forward numerical integration.
Given the resulting adjoints, we construct a sample-wise estimate of the tilted velocity field as:
\begin{equation}
\label{eq:tilted_vector_field}
\widehat v_\beta^*(x_{t,\bar\theta},t;s)
=
v_\beta(x_{t,\bar\theta},t;s)
-\frac{\sigma(t)^2}{2}\tilde a_t,
\qquad
\sigma(t)=\sqrt{\frac{2(1-t)}{t}},
\end{equation}
where Appendix~\ref{appendix:v_beta_star} shows that the corresponding conditional average under the optimal controlled process recovers the exact tilted velocity field $v_\beta^*$. Here, we propagate the adjoints along $\mu_\theta^\pi$'s straight interpolation as an efficient approximation. For stable training, we introduce a second and final hyperparameter, $\lambda$, that clips $\sigma(t)^2\tilde a_t/2$ to be within the range of $[-\lambda,\lambda]$. Intuitively, $\lambda$ limits how far the estimated tilted velocity can deviate from the behavior velocity field $v_\beta$.

\textbf{Adjoint Anchoring.}
Given $\widehat v_\beta^*$, we apply the flow anchoring objective from Eq.\ref{eq:flow_anchoring}:
\begin{equation}
\label{eq:aa}
\mathcal{L}_{\mathrm{AA}}(\theta)
=
\mathbb{E}_{\substack{
s\sim\mathcal{D},\,
\epsilon\sim\mathcal{N}(0,I_m),\\
t\sim\operatorname{Unif}([0,1])
}}
\left[
\left\|
\left(\mu_\theta^\pi(s,\epsilon)-\epsilon\right)
-
\widehat v_\beta^*
\left(
(1-t)\epsilon+t\mu_{\bar\theta}^\pi(s,\epsilon),
t;s
\right)
\right\|_2^2
\right].
\end{equation}
Eq.\ref{eq:aa} minimizes the $W_2$ upper bound between $\pi_\theta$ and the tilted distribution (Appendix~\ref{appendix:qaa}).

\vspace{-0.05in}
\subsection{Value Learning: Noise-conditioned Q-Chunking}
\label{sec:nqc}
\vspace{-0.05in}
With our second insight, we jointly train $Q_\phi$ and $Z_\psi$. Please refer to Appendix~\ref{appendix:nqc} for more details.

\textbf{Noise-conditioned critic update.}
Let $M=Hd$, where $H\geq n$ is the length of the horizon that is potentially longer than the horizon of the policy output. Given $s\in\mathcal{S}$, $a_{0:H-1}\in \mathbb{R}^M$, and $\epsilon'\sim\mathcal{N}(0,I_m)$, the noise-conditioned critic $Q_\phi$ is learned through the following objective:
\begin{equation}
\label{eq:nqc_q}
    \begin{aligned}
        \mathcal{L}_Q(\phi) &= \mathbb{E}\left[ \left( Q_\phi(s_0,a_{0:H-1},\epsilon') - \left(\sum_{i=0}^{H-1} \gamma^i\,r_i + \gamma^H \, Z_\psi\big(s_H, \mu^\pi_{\theta}(s_H,\epsilon')\big)\right) \right)^2 \right].
    \end{aligned}
\end{equation}
The expectation is over $\epsilon'$ and $\{(s_i,a_i,r_i,s_{i+1})\}_{i=0}^{H-1}\sim\mathcal{D}$, with $\epsilon'$ determining the actions at $s_H$. $Q_\phi$ uses an $H$-step backup to reduce bootstrapping frequency and mitigate bias accumulation.

\textbf{Upper expectile regression.}
We then optimize the following objective:
\begin{equation}
\label{eq:nqc_z}
    \begin{aligned}
        \mathcal{L}_Z(\psi) &= \mathbb{E}_{\substack{\epsilon\sim\mathcal{N}(0,I_m),\\(s,a_{0:H-1})\sim\mathcal{D}}} \left[ L^\kappa_2 \left( Q_{\hat\phi}(s, a_{0:H-1}, \epsilon) - Z_\psi(s, a_{0:n-1}) \right) \right],
    \end{aligned}
\end{equation}
where the input of $Z_\psi$ only contains the first $n$-step actions of $a_{0:H-1}\sim \mathcal{D}$. With $\kappa\to 1^-$, this recovers $Z_\psi$ to estimate $\operatorname{ess\,sup}_{\epsilon,a_{n:H-1}}Q_N^\pi(s,a_{0:H-1},\epsilon)$, where $Q_N^\pi$ is the fixed point of Eq.\ref{eq:nqa_bellman_operator}.
\section{Experiments} \label{sec:exp}

We evaluate \textcolor{green2}{\textbf{NQA}} through offline-to-online experiments in OGBench~\citep{park2025ogbench}, which contains challenging long-horizon robotics locomotion and manipulation tasks.

\textbf{Baseline.}
We organize state-of-the-art algorithms that applies to both offline and offline-to-online setups.
The three most related algorithms are \textcolor{green3}{\textbf{QAM}}~\citep{li2026qam} applying Adjoint Matching, \textcolor{green3}{\textbf{DQC}}~\citep{li2026dqc} using chunked value decoupling, and \textcolor{green3}{\textbf{FAN}}~\citep{lee2026fan} with Flow Anchoring and Noise-conditioned Q-Learning. Next, \textcolor{green3}{\textbf{CGQ}}~\citep{song2026chunk} builds upon DQC, and \textcolor{green3}{\textbf{ReBRAC}}~\citep{tarasov2023rebrac} and \textcolor{green3}{\textbf{FQL}}~\citep{park2025fql} are simple yet effective inference-efficient methods. \textcolor{green3}{\textbf{IDQL}}~\citep{hansen2023idql} and \textcolor{green3}{\textbf{DSRL}}~\citep{wagenmaker2025steering} also show high task success rates by post-processing the diffusion policies. For fair comparison, we extend all methods to deal with action chunks if not implemented in the original paper.

\textbf{Setup.} We tackle \texttt{navigate} environments for locomotion, and \texttt{play} for manipulation tasks. 
For offline training, we use 100M-sized datasets for \texttt{humanoidmaze-giant}, \texttt{cube-quadruple}, and \texttt{puzzle-4x6}, and default sizes for all other datasets. For all tasks, we target version \texttt{v0} of \texttt{singletask} cases, and the horizon length $H=5$ is fixed using Q-chunking as default unless specified otherwise. We train 1M steps offline and then additionally train 0.5M steps online. Reported scores are averaged over the final three evaluation checkpoints: 0.9M, 0.95M, 1.0M steps for offline, and 1.4M, 1.45M, 1.5M steps for offline-to-online. Please refer to Appendix~\ref{appendix:experiments} for details.

\subsection{Main Results}
As NQA has the highest inference efficiency, we focus on training efficiency and task performance.

\begin{figure}[h]
    \centering
    % \vskip -0.05in
    % Trim format: trim={left bottom right top}
    \includegraphics[trim=0mm 5mm 0mm 0mm, clip, width=\textwidth]{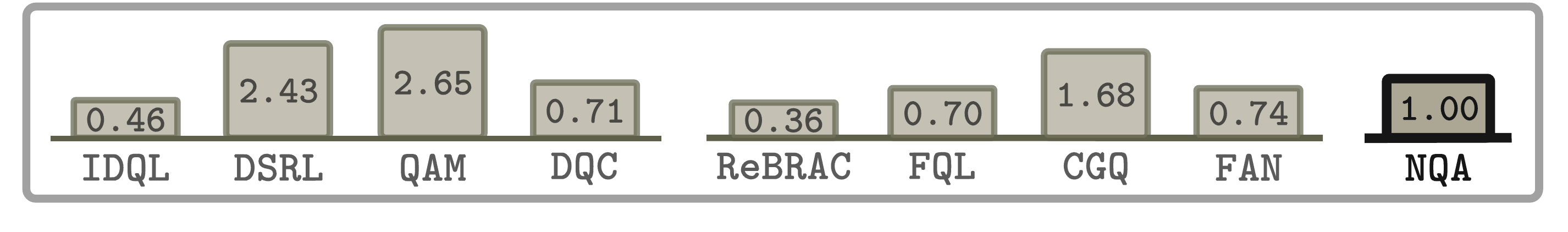}
    \vspace{-0.3in}
    \caption{\textbf{Normalized training runtime} with respect to NQA, averaged over all tasks in \Cref{tab:main_result}.}
    \label{fig:runtime}
    % \vskip -0.25in
\end{figure}

\textbf{Training compute efficiency.}
\Cref{fig:runtime} presents relative efficiency of each algorithm compared to NQA, where we measure runtime per training step using JAX and RTX 6000 ADA architecture.
NQA training is more than 2.5$\times$ faster than QAM training, even with the use of distributional critics.

\newpage

\textbf{Task performance.}
\Cref{tab:main_result} reports the average task success rates of NQA and the baselines. After offline-to-online fine-tuning, NQA achieves an overall average success rate approximately $1.4\times$ that of the strongest baseline. NQA performs particularly well on the \texttt{humanoidmaze} environments.

\begingroup
\newcommand{\mainresultvalue}[3]{%
  \overset{\text{\large [#1,#2]}}{\text{\huge \makebox[1.8em][c]{\scalebox{1.08}{\Huge #3}}}}%
}
\newcommand{\mainresultcell}[6]{%
  \smash{\scalebox{0.35}{$
    \mainresultvalue{#1}{#2}{#3}
    \hspace{-0.40em}\raisebox{1.2ex}{\scalebox{2.0}[1.7]{$\to$}}\hspace{-0.40em}
    \mainresultvalue{#4}{#5}{#6}
  $}}%
}

\begin{table}[t]
  \caption{\textbf{Offline-to-online results.} We use 8 seeds with hyperparameters in Tables~\ref{tab:nqa_hyperparams}--\ref{tab:hyperparams_baselines}. Results are bolded if they are within the 95\% range of the best value in each task, and are colored in green if both offline and online results are bolded. Please refer to the full results stated in Table~\ref{tab:full_result}.}
  % \vspace{-0.05in}
  \label{tab:main_result}
  \begin{center}
    \begin{small}
    \begin{sc}
      \renewcommand{\arraystretch}{1.26}
      \resizebox{\textwidth}{!}{%
        \begin{tabular}{lccccccccc}
          \toprule
          & \multicolumn{4}{c}{Multi-step Flow Inference} & \multicolumn{5}{c}{Single-step Flow Inference} \\
          \cmidrule(lr){2-5} \cmidrule(lr){6-10}
          Task Envs & \textcolor{green3}{\textbf{IDQL}} & \textcolor{green3}{\textbf{DSRL}} & \textcolor{green3}{\textbf{QAM}} & \textcolor{green3}{\textbf{DQC}} & \textcolor{green3}{\textbf{ReBRAC}} & \textcolor{green3}{\textbf{FQL}} & \textcolor{green3}{\textbf{CGQ}} & \textcolor{green3}{\textbf{FAN}} & \textbf{NQA} \\
          \midrule
          antmaze-large           & \mainresultcell{2}{9}{6}{83}{91}{87} & \mainresultcell{4}{10}{7}{85}{91}{88} & \mainresultcell{5}{10}{7}{92}{94}{93} & \mainresultcell{6}{12}{9}{13}{26}{19} & \mainresultcell{63}{71}{67}{38}{76}{57} & \mainresultcell{0}{0}{0}{42}{88}{66} & \mainresultcell{51}{57}{54}{97}{100}{\textbf{99}} & \mainresultcell{4}{4}{4}{64}{92}{77} &
            \mainresultcell{84}{89}{\textbf{86}}{91}{97}{94} \\
          antmaze-giant           & \mainresultcell{0}{2}{1}{17}{20}{19} & \mainresultcell{0}{0}{0}{44}{74}{56} & \mainresultcell{0}{0}{0}{71}{79}{75} & \mainresultcell{0}{0}{0}{0}{0}{0} & \mainresultcell{24}{30}{27}{56}{70}{62} & \mainresultcell{0}{0}{0}{5}{64}{32} & \mainresultcell{0}{0}{0}{74}{86}{81} & \mainresultcell{0}{0}{0}{22}{61}{43} &
            \textcolor{green3}{\mainresultcell{38}{53}{\textbf{45}}{78}{91}{\textbf{86}}} \\
          antsoccer-arena         & \mainresultcell{4}{6}{5}{8}{9}{8} & \mainresultcell{12}{13}{13}{61}{65}{62} & \mainresultcell{31}{37}{33}{69}{75}{72} & \mainresultcell{10}{16}{13}{0}{1}{1} & \mainresultcell{28}{31}{30}{9}{13}{12} & \mainresultcell{0}{0}{0}{6}{8}{7} & \textcolor{green3}{\mainresultcell{61}{65}{\textbf{63}}{83}{87}{\textbf{85}}} & \mainresultcell{0}{0}{0}{63}{68}{65} &
          \textcolor{green3}{\mainresultcell{58}{68}{\textbf{63}}{85}{91}{\textbf{88}}} \\
          humanoidmaze-medium     & \mainresultcell{20}{34}{27}{9}{20}{14} & \mainresultcell{32}{47}{39}{53}{71}{62} & \mainresultcell{8}{14}{10}{30}{36}{33} & \mainresultcell{41}{53}{47}{12}{17}{15} & \mainresultcell{41}{58}{50}{15}{32}{21} & \mainresultcell{0}{2}{1}{25}{30}{27} & \mainresultcell{37}{39}{38}{38}{40}{39} & \mainresultcell{0}{0}{0}{18}{20}{19} &
            \textcolor{green3}{\mainresultcell{88}{96}{\textbf{93}}{84}{97}{\textbf{92}}} \\
          humanoidmaze-large      & \mainresultcell{0}{0}{0}{0}{0}{0} & \mainresultcell{0}{0}{0}{7}{20}{12} & \mainresultcell{0}{0}{0}{1}{2}{1} & \mainresultcell{3}{9}{6}{0}{2}{1} & \mainresultcell{2}{2}{2}{0}{2}{1} & \mainresultcell{0}{0}{0}{0}{0}{0} & \mainresultcell{0}{0}{0}{9}{18}{13} & \mainresultcell{0}{0}{0}{0}{0}{0} &
          \textcolor{green3}{\mainresultcell{46}{67}{\textbf{57}}{62}{83}{\textbf{74}}} \\
          humanoidmaze-giant      & \mainresultcell{9}{10}{9}{0}{0}{0} & \mainresultcell{0}{0}{0}{0}{0}{0} & \mainresultcell{0}{2}{1}{0}{0}{0} & \mainresultcell{12}{14}{13}{0}{8}{5} & \mainresultcell{3}{8}{6}{22}{25}{23} & \mainresultcell{0}{0}{0}{0}{0}{0} & \mainresultcell{0}{0}{0}{7}{19}{13} & \mainresultcell{0}{0}{0}{0}{0}{0} &
          \textcolor{green3}{\mainresultcell{35}{53}{\textbf{44}}{56}{78}{\textbf{68}}} \\
          \midrule
          cube-double             & \mainresultcell{9}{15}{12}{59}{70}{65} & \textcolor{green3}{\mainresultcell{63}{74}{\textbf{68}}{96}{99}{\textbf{97}}} & \mainresultcell{52}{69}{61}{99}{100}{\textbf{99}} & \mainresultcell{6}{13}{9}{67}{73}{70} & \mainresultcell{4}{6}{5}{56}{68}{63} & \mainresultcell{26}{40}{34}{95}{98}{\textbf{97}} & \mainresultcell{34}{46}{40}{82}{89}{86} & \mainresultcell{32}{51}{42}{99}{100}{\textbf{99}} &
            \textcolor{green3}{\mainresultcell{58}{72}{\textbf{65}}{96}{99}{\textbf{98}}} \\
          cube-triple             & \mainresultcell{0}{1}{0}{0}{0}{0} & \mainresultcell{2}{8}{5}{6}{10}{8} & \mainresultcell{1}{6}{3}{29}{37}{33} & \mainresultcell{0}{0}{0}{0}{0}{0} & \mainresultcell{2}{4}{3}{17}{20}{19} & \mainresultcell{0}{0}{0}{0}{0}{0} & \mainresultcell{3}{6}{4}{41}{51}{46} & \mainresultcell{3}{10}{6}{87}{92}{\textbf{89}} &
            \mainresultcell{6}{14}{\textbf{10}}{79}{89}{84} \\
          cube-quadruple          & \mainresultcell{6}{13}{\textbf{9}}{55}{58}{56} & \mainresultcell{2}{8}{5}{77}{80}{\textbf{79}} & \mainresultcell{2}{7}{4}{76}{79}{\textbf{77}} & \mainresultcell{0}{1}{1}{0}{0}{0} & \mainresultcell{1}{5}{2}{49}{52}{50} & \mainresultcell{0}{12}{6}{39}{40}{39} & \mainresultcell{0}{1}{0}{23}{41}{29} & \mainresultcell{0}{0}{0}{59}{72}{66} &
          \mainresultcell{5}{12}{8}{63}{77}{70} \\
          scene                   & \mainresultcell{12}{15}{14}{0}{4}{2} & \textcolor{green3}{\mainresultcell{98}{99}{\textbf{99}}{100}{100}{\textbf{100}}} & \mainresultcell{55}{56}{56}{79}{81}{80} & \mainresultcell{42}{47}{45}{51}{54}{52} & \mainresultcell{32}{42}{37}{58}{60}{59} & \mainresultcell{50}{55}{52}{66}{78}{73} & \mainresultcell{31}{36}{34}{78}{78}{78} & \mainresultcell{47}{55}{51}{60}{79}{72} &
          \textcolor{green3}{\mainresultcell{93}{98}{\textbf{96}}{97}{100}{\textbf{98}}} \\
          puzzle-4x4              & \mainresultcell{13}{20}{16}{44}{57}{51} & \mainresultcell{20}{33}{26}{66}{80}{73} & \textcolor{green3}{\mainresultcell{37}{47}{\textbf{42}}{100}{100}{\textbf{100}}} & \mainresultcell{18}{26}{22}{90}{100}{\textbf{96}} & \mainresultcell{2}{6}{4}{46}{66}{55} & \mainresultcell{2}{7}{5}{13}{40}{27} & \mainresultcell{11}{20}{15}{53}{80}{67} & \mainresultcell{16}{35}{26}{33}{60}{47} &
          \textcolor{green3}{\mainresultcell{36}{46}{\textbf{41}}{99}{100}{\textbf{100}}} \\
          puzzle-4x5              & \mainresultcell{8}{11}{9}{19}{20}{\textbf{19}} & \textcolor{green3}{\mainresultcell{19}{20}{\textbf{19}}{20}{20}{\textbf{20}}} & \mainresultcell{17}{18}{17}{20}{20}{\textbf{20}} & \textcolor{green3}{\mainresultcell{18}{20}{\textbf{19}}{20}{20}{\textbf{20}}} & \mainresultcell{14}{17}{16}{20}{20}{\textbf{20}} & \mainresultcell{10}{14}{12}{20}{20}{\textbf{20}} & \mainresultcell{10}{17}{13}{20}{20}{\textbf{20}} & \mainresultcell{12}{19}{16}{20}{20}{\textbf{20}} &
          \textcolor{green3}{\mainresultcell{20}{20}{\textbf{20}}{20}{20}{\textbf{20}}} \\
          puzzle-4x6-100m         & \mainresultcell{1}{10}{5}{20}{20}{\textbf{20}} & \textcolor{green3}{\mainresultcell{19}{20}{\textbf{19}}{20}{20}{\textbf{20}}} & \mainresultcell{9}{10}{10}{20}{20}{\textbf{20}} & \mainresultcell{4}{10}{7}{20}{20}{\textbf{20}} & \mainresultcell{0}{6}{2}{20}{20}{\textbf{20}} & \mainresultcell{8}{18}{13}{20}{20}{\textbf{20}} & \mainresultcell{0}{0}{0}{20}{20}{\textbf{20}} & \mainresultcell{0}{14}{5}{20}{20}{\textbf{20}} & \mainresultcell{6}{10}{8}{18}{20}{\textbf{19}} \\
          \midrule[1.2pt]
          \rowcolor{green0}[\dimexpr\tabcolsep+0.5pt\relax][\dimexpr\tabcolsep+0.5pt\relax] \rule[-1.1ex]{0pt}{4.0ex} \textcolor{green4}{\textbf{OVERALL}} & \textcolor{green3}{\mainresultcell{5}{13}{9}{12}{42}{26}} & \textcolor{green3}{\mainresultcell{9}{40}{23}{33}{70}{52}} & \textcolor{green3}{\mainresultcell{8}{31}{19}{35}{73}{54}} & \textcolor{green3}{\mainresultcell{7}{23}{15}{9}{41}{23}} & \textcolor{green3}{\mainresultcell{9}{31}{19}{24}{47}{36}} & \textcolor{green3}{\mainresultcell{2}{19}{9}{16}{48}{31}} & \textcolor{green3}{\mainresultcell{9}{32}{20}{36}{69}{52}} & \textcolor{green3}{\mainresultcell{3}{21}{12}{30}{65}{47}} & \textcolor{green3}{\mainresultcell{33}{65}{\textbf{49}}{61}{89}{\textbf{76}}} \\
          \bottomrule[1.2pt]
        \end{tabular}
      }
    \end{sc}
    \end{small}
  \end{center}
  \vskip -0.1in
\end{table}
\endgroup

% \vspace{-0.1in}

\subsection{Ablation Studies}
We conduct three ablation studies. First, we test how the success rates change when scaling up the horizon length $H$. Second, we check how \textcolor{green1}{\textbf{Q-Adjoint Anchoring (QAA)}} and \textcolor{green1}{\textbf{Noise-conditioned Q-Chunking (NQC)}} each contributes to the performance. Third, we analyze sensitivities on our main hyperparameters $\alpha$ and $\lambda$, the expectile coefficient $\kappa$, and the policy execution horizon $n$.

\begin{figure}[b]
    \centering
    \vskip -0.05in
    % Trim format: trim={left bottom right top}
    \includegraphics[trim=8mm 6mm 8mm 6mm, clip, width=\textwidth]{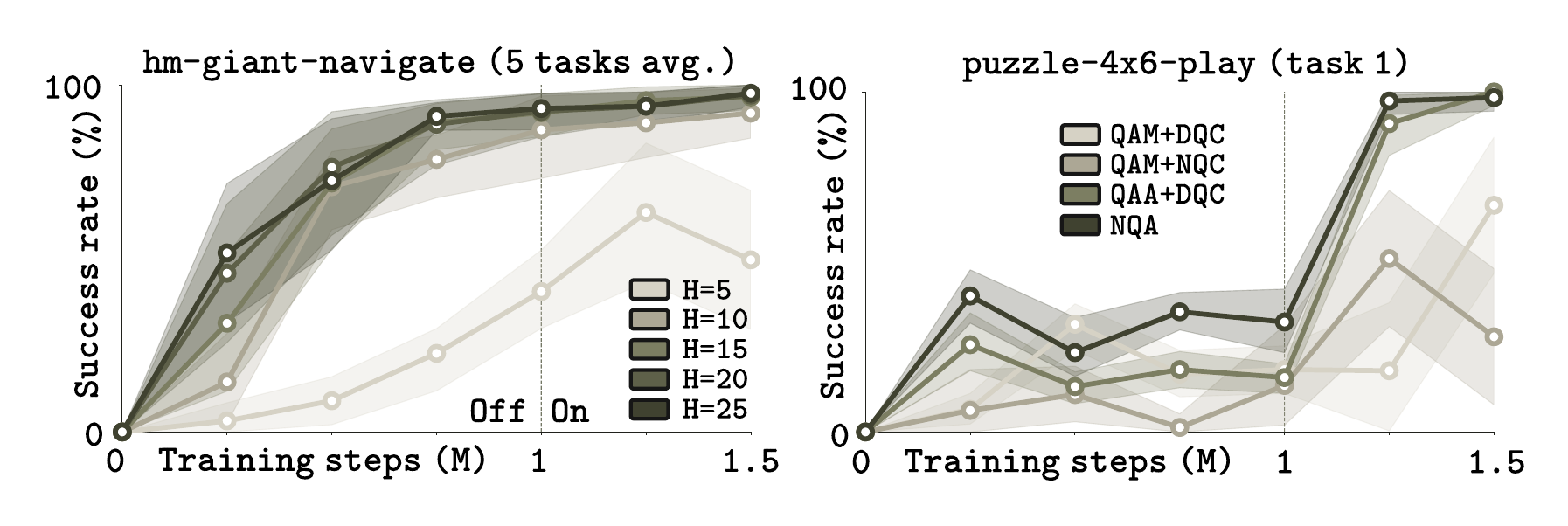}
    \vspace{-0.3in}
    \caption{\textbf{Ablation studies.} \textit{(Left)} Average success rates and sample efficiency improves as the horizon length $H$ increases. \textit{(Right)} Combination of NQA shows the best stability and success rates.}
    \label{fig:ablation}
    \vskip -0.1in
\end{figure}

\textbf{1. Scaling up the horizon length $H$.}
With \texttt{humanoidmaze-giant-navigate}, we evaluate how NQA performs on long-horizon sparse-reward tasks with different horizon length $H$. The left part of \Cref{fig:ablation} reveals the training curve averaged over 4 seeds, and we observe that the final offline and offline-to-online task success rates improve as $H$ increases from 5 to 25. Moreover, the sample efficiency gets better. Please refer to the full result at \Cref{tab:h_ablation} in Appendix~\ref{appendix:H_sensitivity}.

\begin{figure}[t]
    \centering
    \vskip -0.05in
    % Trim format: trim={left bottom right top}
    \includegraphics[trim=0mm 6mm 0mm 7mm, clip, width=\textwidth]{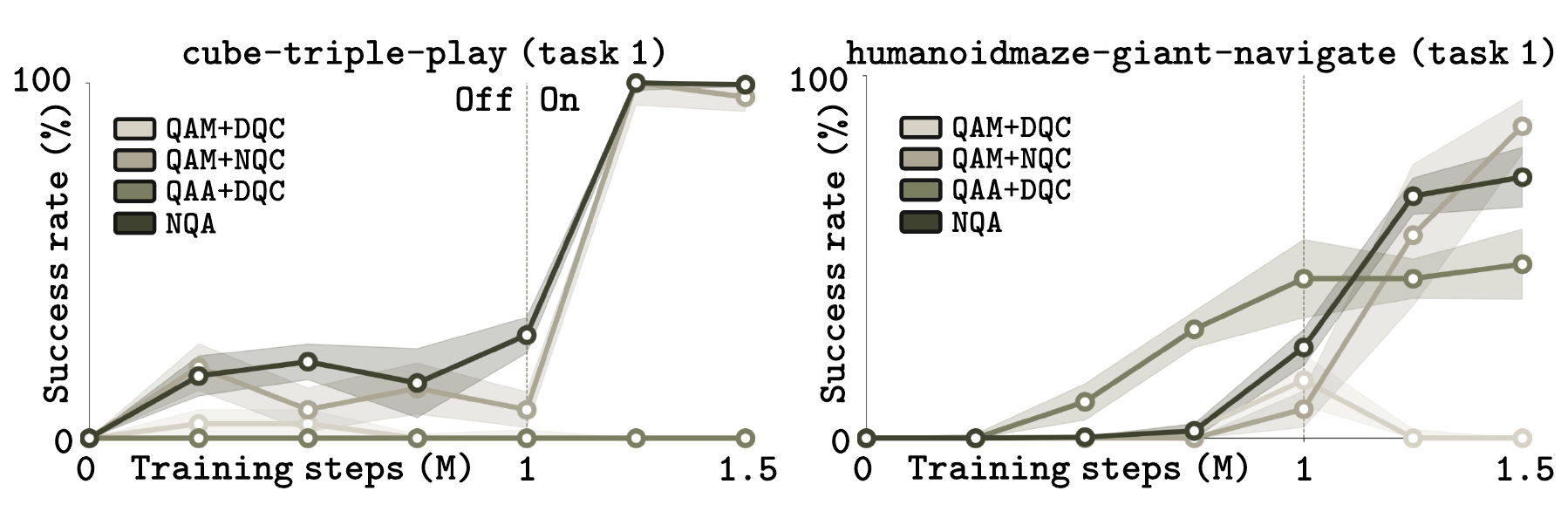}
    \vspace{-0.25in}
    \caption{\textbf{QAA and NQC orthogonally improves performance} on additional tasks.}
    \label{fig:ablation2}
    \vskip -0.2in
\end{figure}

\textbf{2. Why Q-Adjoint Anchoring (QAA) + Noise-conditioned Q-Chunking (NQC)?}
\textcolor{green2}{\textbf{NQA}}'s policy and value training mechanisms can be applied \textit{independently} to existing methods. Therefore, we conduct an ablation study on $\texttt{puzzle-4x6-play-task1}$ comparing (1) QAM + DQC, (2) QAM + NQC, (3) QAA + DQC, and (4) NQA to isolate their respective effects. With 8 seeds and following \Cref{tab:hyperparams_ablation2}, the right part of \Cref{fig:ablation} and \Cref{fig:ablation2} demonstrates that applying QAA and NQC both orthogonally improves performance. Our further analysis in Appendix~\ref{appendix:ablation_2} provides additional evidence that NQC is itself powerful when attached to various straight flow policy learning approaches.

\textbf{3. Sensitivity analysis.}
We provide sensitivity analyses for $\alpha$ and $\lambda$ in Appendix~\ref{appendix:alpha_lambda} and evaluate performance across different $\kappa$ values in Appendix~\ref{appendix:kappa}. Moreover, analysis on the policy execution horizon $n$ is provided in Appendix~\ref{appendix:action_horizon}.
In summary, $\alpha$ should be selected carefully, whereas $\lambda = 1\text{ or }3$ generally yields strong performance across all tasks. Furthermore, while $\kappa = 0.9$ serves as a robust default, tuning $\kappa \in [0.7, 0.9]$ can yield additional gains.

\subsection{Further Analyses}
\vspace{-0.05in}
We further investigate on why a larger $H$ improves task performance, and why QAA also yields stronger performance despite being motivated by efficiency. We use 3 seeds and follow Tables~\ref{tab:nqa_hyperparams},~\ref{tab:hyperparams_baselines}.

\begin{figure}[h]
    \centering
    \vskip -0.1in
    % Trim format: trim={left bottom right top}
    \includegraphics[trim=0mm 6mm 0mm 6mm, clip, width=\textwidth]{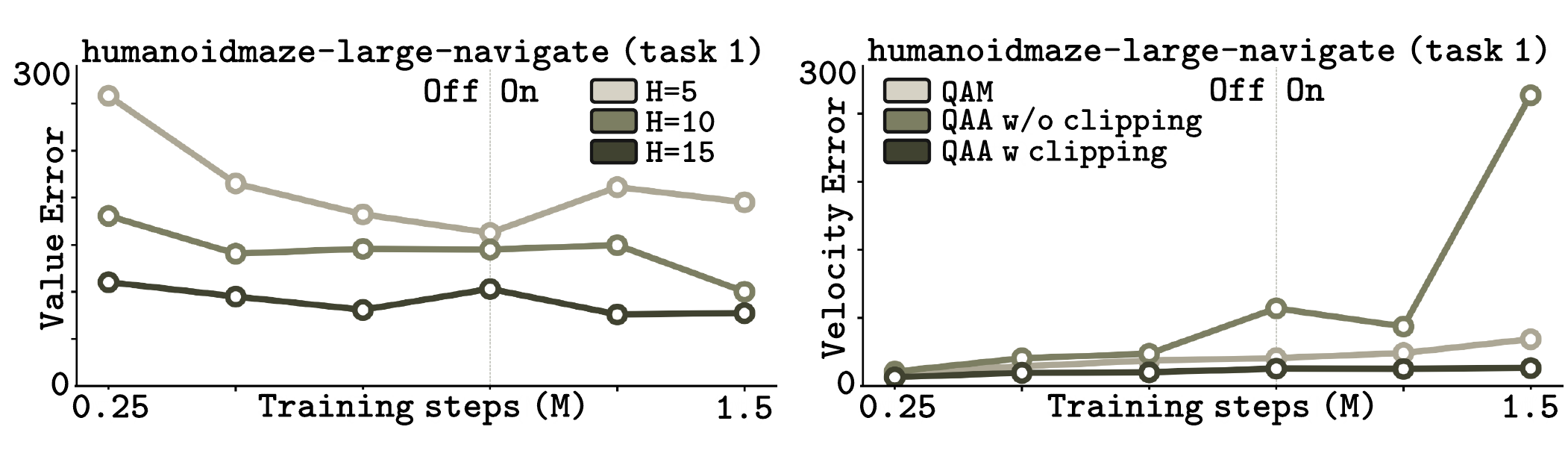}
    \vspace{-0.25in}
    \caption{\textbf{Further analyses} support why \textit{(Left)} NQC and \textit{(Right)} QAA improve task performance.}
    \label{fig:analyses}
    \vskip -0.1in
\end{figure}

\textbf{1. In NQC, larger $H$ reduces the error between $Z_\psi$ and the maximum sampled return.} To evaluate how accurately $Z_\psi$ estimates values, we measure the value error $|Z_\psi(s_0, a_0) - \max_\tau \{R(\tau)\}|$ during NQA training, where $s_0$ is a fixed initial state and $a_0$ is the all-zero action. Specifically, we sample 32 rollouts starting from $s_0$, where each rollout executes $a_0$ first and subsequently follows the current policy, and record the maximum discounted return $R(\tau)$ across them. \Cref{fig:analyses} \textit{(Left)} indicates that a larger $H$ lowers this error, supporting our first ablation study.

\textbf{2. In QAA, $\lambda$-clipping stabilizes policy learning.}
We additionally compare the velocity error $\mathbb{E}[\Vert v_\beta - \widehat{v}_\beta^*\Vert_2^2]$ during QAM and QAA training, which can be interpreted as the magnitude of the relative adjoint guidance. Because QAM and QAA sample different SDE trajectories, this metric reflects the relative strength of the adjoint guidance across different intermediate action states. Here, we use DQC to completely decouple the effect of the policy when computing the adjoints.
\Cref{fig:analyses} \textit{(Right)} indicates that QAA without $\lambda$-clipping can be highly unstable, whereas clipping yields even more stable training than QAM. This explains why QAA alone can also outperform QAM.

\section{Conclusion} \label{sec:conclu}
\vspace{-0.1in}
We propose \textcolor{green2}{\textbf{Noise-conditioned Q-Adjoint Anchoring (NQA)}}, an off-policy reinforcement learning (RL) algorithm that solves challenging offline-to-online tasks with high computational efficiency. Since offline-to-online RL aims to solve tasks with minimal environment interactions, balancing training and inference efficiency with high task performance is crucial. By overcoming the limitations of diffusion/flow policies and distributional critics, NQA solves complex robotic control tasks that prior methods could not, while maintaining high efficiency during both training and inference. Notably, in long-horizon humanoid navigation, NQA's performance scales as the proposed distributional critic incorporates longer action sequence inputs. We believe this unlocks the scaling potential of off-policy RL to efficiently solve long-horizon and sparse-reward tasks.

\newpage

\subsubsection*{Acknowledgments}
We would like to thank Seohong Park at UC Berkeley and Professor Amy Zhang at UT Austin for their valuable feedback. This research was supported in part by NSF grant SHF-2505085, and by the W.A."Tex" Moncrief Chair of Computing at the University of Texas at Austin.

\subsection*{AI use statement}

In this work, large language models (LLMs) were used to assist in formulating mathematical claims and drafting proofs. Additionally, LLMs were used for recommended disclosure subtasks, including searching for and identifying related literature, editing manuscript text for grammatical clarity, and modifying non-core software code (\textit{e.g.}, script refactoring, formatting, and minor debugging). LLMs were not used for any other required disclosure tasks, such as generating synthetic datasets, developing theoretical frameworks, proposing hypotheses, designing research methodology, implementing core algorithmic methods, cleaning datasets, or interpreting empirical results. All LLM-assisted outputs were thoroughly vetted by the authors: mathematical proofs were re-derived line-by-line, code modifications were tested and verified, retrieved literature was cross-referenced against primary sources, and prose edits were reviewed for accurate technical expression. The authors take full responsibility for all content, code, mathematical claims, and references in this submission.

\subsection*{Ethics statement}

This work presents foundational machine learning research and does not involve human subjects, sensitive personal data, or high-risk dual-use applications. The authors have evaluated the potential ethical implications of this work and anticipate no foreseeable negative societal impacts, safety risks, or ethical concerns beyond those standard to general computational research.

\subsection*{Reproducibility statement}

To ensure the full reproducibility of our results, all theoretical claims, underlying assumptions, and complete step-by-step proofs are provided in Appendix~\ref{appendix:theory}. Full details regarding datasets, data preprocessing pipelines, baseline configurations, hyperparameter settings, and experimental setups are described in Section~\ref{sec:exp} and Appendix~\ref{appendix:experiments}. Furthermore, source code, model implementations, execution scripts, and environment dependencies required to reproduce all empirical findings are anonymously hosted at \url{https://anonymous.4open.science/r/NQA-ICLR26}.


\bibliography{ref/iclr2027_conference}

@inproceedings{fujimoto2019batchrl,
  author = {Fujimoto, Scott and Meger, David and Precup, Doina},
  title = {Off-policy deep reinforcement learning without exploration},
  booktitle = {International Conference on Machine Learning},
  series = {Proceedings of Machine Learning Research},
  volume = {97},
  pages = {2052--2062},
  publisher = {PMLR},
  year = {2019},
  url = {https://proceedings.mlr.press/v97/fujimoto19a.html}
}

@article{levine2020offline,
  author = {Levine, Sergey and Kumar, Aviral and Tucker, George and Fu, Justin},
  title = {Offline reinforcement learning: Tutorial, review, and perspectives on open problems},
  journal = {arXiv preprint arXiv:2005.01643},
  year = {2020},
  url = {https://arxiv.org/abs/2005.01643}
}

@inproceedings{nakamoto2023cal,
  author = {Nakamoto, Mitsuhiko and Zhai, Simon and Singh, Anikait and Sobol Mark, Max and Ma, Yi and Finn, Chelsea and Kumar, Aviral and Levine, Sergey},
  title = {{Cal-QL}: Calibrated offline {RL} pre-training for efficient online fine-tuning},
  booktitle = {Advances in Neural Information Processing Systems},
  volume = {36},
  pages = {62244--62269},
  year = {2023},
  url = {https://proceedings.neurips.cc/paper_files/paper/2023/hash/c44a04289beaf0a7d968a94066a1d696-Abstract-Conference.html}
}

@inproceedings{ball2023efficient,
  author = {Ball, Philip J. and Smith, Laura and Kostrikov, Ilya and Levine, Sergey},
  title = {Efficient online reinforcement learning with offline data},
  booktitle = {International Conference on Machine Learning},
  series = {Proceedings of Machine Learning Research},
  volume = {202},
  pages = {1577--1594},
  publisher = {PMLR},
  year = {2023},
  url = {https://proceedings.mlr.press/v202/ball23a.html}
}

@article{lee2025scenario,
  author = {Lee, Dongsu and Kwon, Minhae},
  title = {Scenario-free autonomous driving with multi-task offline-to-online reinforcement learning},
  journal = {IEEE Transactions on Intelligent Transportation Systems},
  volume = {26},
  number = {9},
  pages = {13317--13330},
  year = {2025},
  doi = {10.1109/TITS.2025.3583635}
}

@inproceedings{mazoure2020leveraging,
  author = {Mazoure, Bogdan and Doan, Thang and Durand, Audrey and Pineau, Joelle and Hjelm, R. Devon},
  title = {Leveraging exploration in off-policy algorithms via normalizing flows},
  booktitle = {Conference on Robot Learning},
  series = {Proceedings of Machine Learning Research},
  volume = {100},
  pages = {430--444},
  publisher = {PMLR},
  year = {2020},
  url = {https://proceedings.mlr.press/v100/mazoure20a.html}
}

@inproceedings{ho2020ddpm,
  author = {Ho, Jonathan and Jain, Ajay and Abbeel, Pieter},
  title = {Denoising diffusion probabilistic models},
  booktitle = {Advances in Neural Information Processing Systems},
  volume = {33},
  pages = {6840--6851},
  year = {2020},
  url = {https://proceedings.neurips.cc/paper/2020/hash/4c5bcfec8584af0d967f1ab10179ca4b-Abstract.html}
}

@inproceedings{song2020score,
  author = {Song, Yang and Sohl-Dickstein, Jascha and Kingma, Diederik P. and Kumar, Abhishek and Ermon, Stefano and Poole, Ben},
  title = {Score-based generative modeling through stochastic differential equations},
  booktitle = {International Conference on Learning Representations},
  year = {2021},
  url = {https://arxiv.org/abs/2011.13456}
}

@article{chi2025diffusionpolicy,
  author = {Chi, Cheng and Xu, Zhenjia and Feng, Siyuan and Cousineau, Eric and Du, Yilun and Burchfiel, Benjamin and Tedrake, Russ and Song, Shuran},
  title = {Diffusion policy: Visuomotor policy learning via action diffusion},
  journal = {The International Journal of Robotics Research},
  volume = {44},
  number = {10-11},
  pages = {1684--1704},
  year = {2025},
  doi = {10.1177/02783649241273668}
}

@inproceedings{zhao2023act,
  author = {Zhao, Tony Z. and Kumar, Vikash and Levine, Sergey and Finn, Chelsea},
  title = {Learning fine-grained bimanual manipulation with low-cost hardware},
  booktitle = {Robotics: Science and Systems},
  year = {2023},
  url = {https://www.roboticsproceedings.org/rss19/p016.html}
}

@article{lai2022action,
  author = {Lai, Lucy and Huang, Ann Z. X. and Gershman, Samuel J.},
  title = {Action chunking as conditional policy compression},
  journal = {Cognition},
  volume = {264},
  pages = {106201},
  year = {2025},
  doi = {10.1016/j.cognition.2025.106201}
}

@book{sutton1998rl,
  author = {Sutton, Richard S. and Barto, Andrew G.},
  title = {Reinforcement learning: An introduction},
  publisher = {MIT Press},
  address = {Cambridge, MA},
  year = {1998}
}

@inproceedings{seo2026coarse,
  author = {Seo, Younggyo and Abbeel, Pieter},
  title = {Coarse-to-fine {Q}-Network with action sequence for data-efficient reinforcement learning},
  booktitle = {Advances in Neural Information Processing Systems},
  volume = {38},
  pages = {109915--109940},
  year = {2025},
  url = {https://proceedings.neurips.cc/paper_files/paper/2025/hash/9eecce65f1f93d7a3e7ae677c31942ab-Abstract-Conference.html}
}

@article{li2026qam,
  author = {Li, Qiyang and Levine, Sergey},
  title = {{Q}-Learning with adjoint matching},
  journal = {arXiv preprint arXiv:2601.14234},
  year = {2026},
  url = {https://arxiv.org/abs/2601.14234}
}

@inproceedings{domingo2025adjointmatching,
  author = {{Domingo i Enrich}, Carles and Drozdzal, Michal and Karrer, Brian and Chen, Ricky T. Q.},
  title = {Adjoint matching: Fine-tuning flow and diffusion generative models with memoryless stochastic optimal control},
  booktitle = {International Conference on Learning Representations},
  year = {2025},
  url = {https://proceedings.iclr.cc/paper_files/paper/2025/hash/852f50969a9e523ec41d26f2f68bd456-Abstract-Conference.html}
}

@inproceedings{li2026qc,
  author = {Li, Qiyang and Zhou, Zhiyuan Paul and Levine, Sergey},
  title = {Reinforcement learning with action chunking},
  booktitle = {Advances in Neural Information Processing Systems},
  volume = {38},
  pages = {55518--55553},
  year = {2025},
  url = {https://proceedings.neurips.cc/paper_files/paper/2025/hash/50348e8f9aef984abe0ea1ec2a326f78-Abstract-Conference.html}
}

@inproceedings{li2026dqc,
  author = {Li, Qiyang and Park, Seohong and Levine, Sergey},
  title = {Decoupled {Q}-Chunking},
  booktitle = {International Conference on Learning Representations},
  year = {2026},
  url = {https://proceedings.iclr.cc/paper_files/paper/2026/hash/eafa5259d9eabb1b501592475dbc82dd-Abstract-Conference.html}
}

@inproceedings{lee2026fan,
  author = {Lee, Sungyoung and Kim, Dohyeong and Balachandar, Eshan and Mustafaoglu, Zelal Su and Pingali, Keshav},
  title = {Towards Efficient and Expressive Offline {RL} via Flow-Anchored Noise-conditioned {Q}-Learning},
  booktitle = {International Conference on Machine Learning},
  series = {Proceedings of Machine Learning Research},
  volume = {306},
  pages = {63940--63968},
  publisher = {PMLR},
  year = {2026},
  url = {https://proceedings.mlr.press/v306/lee26t.html}
}

@inproceedings{fujimoto2021minimalist,
  author = {Fujimoto, Scott and Gu, Shixiang Shane},
  title = {A minimalist approach to offline reinforcement learning},
  booktitle = {Advances in Neural Information Processing Systems},
  volume = {34},
  pages = {20132--20145},
  year = {2021},
  url = {https://proceedings.neurips.cc/paper/2021/hash/a8166da05c5a094f7dc03724b41886e5-Abstract.html}
}

@inproceedings{ren2025dppo,
  author = {Ren, Allen and Lidard, Justin and Ankile, Lars and Simeonov, Anthony and Agrawal, Pulkit and Majumdar, Anirudha and Burchfiel, Benjamin and Dai, Hongkai and Simchowitz, Max},
  title = {Diffusion policy policy optimization},
  booktitle = {International Conference on Learning Representations},
  year = {2025},
  url = {https://proceedings.iclr.cc/paper_files/paper/2025/hash/c0749c39aaff9e9e4c91f7118bf21b1e-Abstract-Conference.html}
}

@inproceedings{mcallister2026fpo,
  author = {McAllister, David and Ge, Songwei and Yi, Brent and Kim, Chung Min and Weber, Ethan and Choi, Hongsuk and Feng, Haiwen and Kanazawa, Angjoo},
  title = {Flow matching policy gradients},
  booktitle = {International Conference on Learning Representations},
  year = {2026},
  url = {https://proceedings.iclr.cc/paper_files/paper/2026/hash/3d43cc5692bf68944ee7cd31b97d0c11-Abstract-Conference.html}
}

@article{he2023diffcps,
  author = {He, Longxiang and Shen, Li and Zhang, Linrui and Tan, Junbo and Wang, Xueqian},
  title = {{DiffCPS}: Diffusion model based constrained policy search for offline reinforcement learning},
  journal = {arXiv preprint arXiv:2310.05333},
  year = {2023},
  url = {https://arxiv.org/abs/2310.05333}
}

@inproceedings{ding2024consistency,
  author = {Ding, Zihan and Jin, Chi},
  title = {Consistency models as a rich and efficient policy class for reinforcement learning},
  booktitle = {International Conference on Learning Representations},
  year = {2024},
  url = {https://proceedings.iclr.cc/paper_files/paper/2024/hash/e9e1a0abc1a5b19a4aeb80dab19c82ae-Abstract-Conference.html}
}

@inproceedings{wang2024diffusion,
  author = {Wang, Yinuo and Wang, Likun and Jiang, Yuxuan and Zou, Wenjun and Liu, Tong and Song, Xujie and Wang, Wenxuan and Xiao, Liming and Wu, Jiang and Duan, Jingliang and Li, Shengbo Eben},
  title = {Diffusion actor-critic with entropy regulator},
  booktitle = {Advances in Neural Information Processing Systems},
  volume = {37},
  pages = {54183--54204},
  year = {2024},
  url = {https://papers.neurips.cc/paper_files/paper/2024/hash/6174c67b136621f3f2e4a6b1d3286f6b-Abstract-Conference.html}
}

@inproceedings{zhang2024entropy,
  author = {Zhang, Ruoqi and Luo, Ziwei and Sj{\"o}lund, Jens and Sch{\"o}n, Thomas B. and Mattsson, Per},
  title = {Entropy-regularized diffusion policy with {Q}-ensembles for offline reinforcement learning},
  booktitle = {Advances in Neural Information Processing Systems},
  volume = {37},
  pages = {98871--98897},
  year = {2024},
  url = {https://proceedings.neurips.cc/paper_files/paper/2024/hash/b319c0e8092ba726cb22e718d7d9a95e-Abstract-Conference.html}
}

@inproceedings{wang2023diffusionql,
  author = {Wang, Zhendong and Hunt, Jonathan J. and Zhou, Mingyuan},
  title = {Diffusion policies as an expressive policy class for offline reinforcement learning},
  booktitle = {International Conference on Learning Representations},
  year = {2023}
}

@article{hansen2023idql,
  author = {Hansen-Estruch, Philippe and Kostrikov, Ilya and Janner, Michael and Kuba, Jakub Grudzien and Levine, Sergey},
  title = {{IDQL}: Implicit {Q}-Learning as an actor-critic method with diffusion policies},
  journal = {arXiv preprint arXiv:2304.10573},
  year = {2023},
  url = {https://arxiv.org/abs/2304.10573}
}

@inproceedings{wagenmaker2025steering,
  author = {Wagenmaker, Andrew and Zhang, Yunchu and Nakamoto, Mitsuhiko and Park, Seohong and Yagoub, Waleed and Nagabandi, Anusha and Gupta, Abhishek and Levine, Sergey},
  title = {Steering your diffusion policy with latent space reinforcement learning},
  booktitle = {Conference on Robot Learning},
  series = {Proceedings of Machine Learning Research},
  volume = {305},
  pages = {258--282},
  publisher = {PMLR},
  year = {2025},
  url = {https://proceedings.mlr.press/v305/wagenmaker25a.html}
}

@article{zhou2026qgf,
  author = {Zhou, Zhiyuan and Peng, Andy and Xu, Charles and Li, Qiyang and Springenberg, Tobias and Frans, Kevin and Levine, Sergey},
  title = {Test-Time Gradient Guidance of Flow Policies in Reinforcement Learning},
  journal = {arXiv preprint arXiv:2606.11087},
  year = {2026},
  url = {https://arxiv.org/abs/2606.11087}
}

@article{dong2026trust,
  author = {Dong, Yonghoon and Lee, Kyungmin and Kim, Changyeon and Kim, Jaehyuk and Shin, Jinwoo},
  title = {Trust Region {Q} Adjoint Matching},
  journal = {arXiv preprint arXiv:2605.27079},
  year = {2026},
  url = {https://arxiv.org/abs/2605.27079}
}

@inproceedings{lyu2026flow,
  author = {Lyu, Lei and Li, Yunfei and Luo, Yu and Sun, Fuchun and Kong, Tao and Xu, Jiafeng and Ma, Xiao},
  title = {Flow-based policy for online reinforcement learning},
  booktitle = {Advances in Neural Information Processing Systems},
  volume = {38},
  pages = {93967--93990},
  year = {2025},
  url = {https://proceedings.neurips.cc/paper_files/paper/2025/hash/871a06b60cf087bbdb854ebfcdf5349a-Abstract-Conference.html}
}

@inproceedings{park2025fql,
  author = {Park, Seohong and Li, Qiyang and Levine, Sergey},
  title = {Flow {Q}-Learning},
  booktitle = {International Conference on Machine Learning},
  series = {Proceedings of Machine Learning Research},
  volume = {267},
  pages = {48104--48127},
  publisher = {PMLR},
  year = {2025},
  url = {https://proceedings.mlr.press/v267/park25f.html}
}

@inproceedings{chen2023score,
  author = {Chen, Huayu and Lu, Cheng and Wang, Zhengyi and Su, Hang and Zhu, Jun},
  title = {Score Regularized Policy Optimization through Diffusion Behavior},
  booktitle = {International Conference on Learning Representations},
  year = {2024},
  url = {https://proceedings.iclr.cc/paper_files/paper/2024/hash/2a8ce71baac4c89bf9ff479d8240c7d9-Abstract-Conference.html}
}

@inproceedings{chen2024diffusiontr,
  author = {Chen, Tianyu and Wang, Zhendong and Zhou, Mingyuan},
  title = {Diffusion Policies Creating a Trust Region for Offline Reinforcement Learning},
  booktitle = {Advances in Neural Information Processing Systems},
  volume = {37},
  pages = {50098--50125},
  year = {2024},
  url = {https://proceedings.neurips.cc/paper_files/paper/2024/hash/59a48c111f97f2174709ea9ed8e920d1-Abstract-Conference.html}
}

@inproceedings{gao2025behavior,
  author = {Gao, Chen-Xiao and Wu, Chenyang and Cao, Mingjun and Xiao, Chenjun and Yu, Yang and Zhang, Zongzhang},
  title = {Behavior-Regularized Diffusion Policy Optimization for Offline Reinforcement Learning},
  booktitle = {International Conference on Machine Learning},
  series = {Proceedings of Machine Learning Research},
  volume = {267},
  pages = {18630--18657},
  publisher = {PMLR},
  year = {2025},
  url = {https://proceedings.mlr.press/v267/gao25q.html}
}

@inproceedings{doo2026qflow,
  author = {Doo, Jaehyeok and Jeon, Byeongguk and Ye, Seonghyeon and Lee, Kimin and Seo, Minjoon},
  title = {{Q}-Flow: Stable and Expressive Reinforcement Learning with Flow-Based Policy},
  booktitle = {International Conference on Machine Learning},
  series = {Proceedings of Machine Learning Research},
  volume = {306},
  pages = {26152--26178},
  publisher = {PMLR},
  year = {2026},
  url = {https://proceedings.mlr.press/v306/doo26a.html}
}

@article{yang2023dipo,
  author = {Yang, Long and Huang, Zhixiong and Lei, Fenghao and Zhong, Yucun and Yang, Yiming and Fang, Cong and Wen, Shiting and Zhou, Binbin and Lin, Zhouchen},
  title = {Policy Representation via Diffusion Probability Model for Reinforcement Learning},
  journal = {arXiv preprint arXiv:2305.13122},
  year = {2023},
  url = {https://arxiv.org/abs/2305.13122}
}

@inproceedings{ma2025efficient,
  author = {Ma, Haitong and Chen, Tianyi and Wang, Kai and Li, Na and Dai, Bo},
  title = {Efficient Online Reinforcement Learning for Diffusion Policy},
  booktitle = {International Conference on Machine Learning},
  series = {Proceedings of Machine Learning Research},
  volume = {267},
  pages = {41837--41853},
  publisher = {PMLR},
  year = {2025},
  url = {https://proceedings.mlr.press/v267/ma25d.html}
}

@inproceedings{fang2025dac,
  author = {Fang, Linjiajie and Liu, Ruoxue and Zhang, Jing and Wang, Wenjia and Jing, Bingyi},
  title = {Diffusion Actor-Critic: Formulating Constrained Policy Iteration as Diffusion Noise Regression for Offline Reinforcement Learning},
  booktitle = {International Conference on Learning Representations},
  year = {2025},
  url = {https://proceedings.iclr.cc/paper_files/paper/2025/hash/bca7a9a0dd85e2a68420e5cae27eccfb-Abstract-Conference.html}
}

@inproceedings{wang2025onedp,
  author = {Wang, Zhendong and Li, Max and Mandlekar, Ajay and Xu, Zhenjia and Fan, Jiaojiao and Narang, Yashraj and Fan, Linxi and Zhu, Yuke and Balaji, Yogesh and Zhou, Mingyuan and Liu, Ming-Yu and Zeng, Yu},
  title = {One-Step Diffusion Policy: Fast Visuomotor Policies via Diffusion Distillation},
  booktitle = {International Conference on Machine Learning},
  series = {Proceedings of Machine Learning Research},
  volume = {267},
  pages = {63399--63416},
  publisher = {PMLR},
  year = {2025},
  url = {https://proceedings.mlr.press/v267/wang25ba.html}
}

@article{oberai2026reversal,
  author = {Oberai, Aditya and Park, Seohong and Levine, Sergey},
  title = {Reversal {Q}-Learning},
  journal = {arXiv preprint arXiv:2606.17551},
  year = {2026},
  url = {https://arxiv.org/abs/2606.17551}
}

@inproceedings{nguyen2026ofql,
  author = {Nguyen, Thanh and Yoo, Chang D.},
  title = {One-Step Flow {Q}-Learning: Addressing the Diffusion Policy Bottleneck in Offline Reinforcement Learning},
  booktitle = {International Conference on Learning Representations},
  year = {2026},
  url = {https://proceedings.iclr.cc/paper_files/paper/2026/hash/14f75513f0f1ca01de1e826b52e6b840-Abstract-Conference.html}
}

@inproceedings{black2024pi0,
  author = {Black, Kevin and Brown, Noah and Driess, Danny and Esmail, Adnan and Equi, Michael and Finn, Chelsea and Fusai, Niccolo and Groom, Lachy and Hausman, Karol and Ichter, Brian and Jakubczak, Szymon and Jones, Tim and Ke, Liyiming and Levine, Sergey and Li-Bell, Adrian and Mothukuri, Mohith and Nair, Suraj and Pertsch, Karl and Shi, Lucy Xiaoyang and Tanner, James and Vuong, Quan and Walling, Anna and Wang, Haohuan and Zhilinsky, Ury},
  title = {{$\pi_0$}: A Vision-Language-Action Flow Model for General Robot Control},
  booktitle = {Robotics: Science and Systems},
  year = {2025},
  url = {https://roboticsproceedings.org/rss21/p010.html}
}

@article{intelligence2025pi05,
  author = {{Physical Intelligence} and Kevin Black and Noah Brown and James Darpinian and Karan Dhabalia and Danny Driess and Adnan Esmail and Michael Equi and Chelsea Finn and Niccolo Fusai and Manuel Y. Galliker and Dibya Ghosh and Lachy Groom and Karol Hausman and Brian Ichter and Szymon Jakubczak and Tim Jones and Liyiming Ke and Devin LeBlanc and Sergey Levine and Adrian Li-Bell and Mohith Mothukuri and Suraj Nair and Karl Pertsch and Allen Z. Ren and Lucy Xiaoyang Shi and Laura Smith and Jost Tobias Springenberg and Kyle Stachowicz and James Tanner and Quan Vuong and Homer Walke and Anna Walling and Haohuan Wang and Lili Yu and Ury Zhilinsky},
  title = {{$\pi_{0.5}$}: A Vision-Language-Action Model with Open-World Generalization},
  journal = {arXiv preprint arXiv:2504.16054},
  year = {2025},
  url = {https://arxiv.org/abs/2504.16054}
}

@inproceedings{park2026mac,
  author = {Park, Kwanyoung and Park, Seohong and Lee, Youngwoon and Levine, Sergey},
  title = {Scalable Offline Model-Based {RL} with Action Chunks},
  booktitle = {International Conference on Learning Representations},
  year = {2026},
  url = {https://proceedings.iclr.cc/paper_files/paper/2026/hash/1056d17e239b7f82fbfe47170cced506-Abstract-Conference.html}
}

@inproceedings{dong2026expo,
  author = {Dong, Perry and Li, Qiyang and Sadigh, Dorsa and Finn, Chelsea},
  title = {{EXPO}: Stable reinforcement learning with expressive policies},
  booktitle = {International Conference on Learning Representations},
  year = {2026},
  url = {https://proceedings.iclr.cc/paper_files/paper/2026/hash/d56a652ad743308b24b6c4d0e6411dd7-Abstract-Conference.html}
}

@article{dong2026expoft,
  author = {Dong, Perry and Hung, Kuo-Han and Gao, Tian and Sadigh, Dorsa and Finn, Chelsea},
  title = {{EXPO-FT}: Sample-Efficient Reinforcement Learning Finetuning for Vision-Language-Action Models},
  journal = {arXiv preprint arXiv:2605.25477},
  year = {2026},
  url = {https://arxiv.org/abs/2605.25477}
}

@inproceedings{janner2022planning,
  author = {Janner, Michael and Du, Yilun and Tenenbaum, Joshua B. and Levine, Sergey},
  title = {Planning with diffusion for flexible behavior synthesis},
  booktitle = {International Conference on Machine Learning},
  series = {Proceedings of Machine Learning Research},
  volume = {162},
  pages = {9902--9915},
  publisher = {PMLR},
  year = {2022},
  url = {https://proceedings.mlr.press/v162/janner22a.html}
}

@inproceedings{karunratanakul2024optimizing,
  author = {Karunratanakul, Korrawe and Preechakul, Konpat and Aksan, Emre and Beeler, Thabo and Suwajanakorn, Supasorn and Tang, Siyu},
  title = {Optimizing diffusion noise can serve as universal motion priors},
  booktitle = {2024 IEEE/CVF Conference on Computer Vision and Pattern Recognition (CVPR)},
  pages = {1334--1345},
  organization = {IEEE},
  year = {2024}
}

@inproceedings{seo2026stressdream,
  author = {Seo, Junwon and Veer, Sushant and Tian, Ran and Ding, Wenhao and Sharma, Apoorva and Leung, Karen and Schmerling, Edward and Pavone, Marco and Bajcsy, Andrea},
  title = {{StressDream}: Steering Video World Models for Robust Policy Evaluation and Improvement},
  booktitle = {Conference on Robot Learning},
  year = {2026},
  url = {https://arxiv.org/abs/2606.00267}
}

@phdthesis{watkins2026learning,
  author = {Watkins, Christopher John Cornish Hellaby},
  title = {Learning from delayed rewards},
  school = {University of Cambridge},
  year = {1989},
  doi = {10.17863/CAM.132164}
}

@inproceedings{park2026horizon,
  author = {Park, Seohong and Frans, Kevin and Mann, Deepinder and Eysenbach, Benjamin and Kumar, Aviral and Levine, Sergey},
  title = {Horizon reduction makes {RL} scalable},
  booktitle = {Advances in Neural Information Processing Systems},
  volume = {38},
  pages = {8350--8389},
  year = {2025},
  url = {https://proceedings.neurips.cc/paper_files/paper/2025/hash/0c66099070429b9b49ad8bb19c740c22-Abstract-Conference.html}
}

@inproceedings{song2026chunk,
  author = {Song, Gwanwoo and Park, Kwanyoung and Lee, Youngwoon},
  title = {Chunk-guided {Q}-Learning},
  booktitle = {International Conference on Machine Learning},
  series = {Proceedings of Machine Learning Research},
  volume = {306},
  pages = {114933--114961},
  publisher = {PMLR},
  year = {2026},
  url = {https://proceedings.mlr.press/v306/song26t.html}
}

@inproceedings{kim2026deas,
  author = {Kim, Changyeon and Lee, Haeone and Seo, Younggyo and Lee, Kimin and Zhu, Yuke},
  title = {{DEAS}: {DEtached} Value Learning with Action Sequence for Scalable Offline {RL}},
  booktitle = {International Conference on Learning Representations},
  year = {2026},
  url = {https://proceedings.iclr.cc/paper_files/paper/2026/hash/68b7f71467c83d5d32275c5acbf6b588-Abstract-Conference.html}
}

@inproceedings{chung2026uhm,
  author = {Chung, Hojun and Lee, Junseo and Oh, Songhwai},
  title = {Offline Reinforcement Learning with Universal Horizon Models},
  booktitle = {International Conference on Machine Learning},
  series = {Proceedings of Machine Learning Research},
  volume = {306},
  pages = {20863--20881},
  publisher = {PMLR},
  year = {2026},
  url = {https://proceedings.mlr.press/v306/chung26b.html}
}

@inproceedings{morimura2010nonparametric,
  author = {Morimura, Tetsuro and Sugiyama, Masashi and Kashima, Hisashi and Hachiya, Hirotaka and Tanaka, Toshiyuki},
  title = {Nonparametric return distribution approximation for reinforcement learning},
  booktitle = {Proceedings of the 27th International Conference on Machine Learning (ICML-10)},
  pages = {799--806},
  year = {2010}
}

@inproceedings{dabney2018qrdqn,
  author = {Dabney, Will and Rowland, Mark and Bellemare, Marc G. and Munos, R{\'e}mi},
  title = {Distributional reinforcement learning with quantile regression},
  booktitle = {Proceedings of the AAAI Conference on Artificial Intelligence},
  volume = {32},
  pages = {2892--2901},
  year = {2018},
  doi = {10.1609/aaai.v32i1.11791}
}

@inproceedings{dabney2018iqn,
  author = {Dabney, Will and Ostrovski, Georg and Silver, David and Munos, R{\'e}mi},
  title = {Implicit quantile networks for distributional reinforcement learning},
  booktitle = {International Conference on Machine Learning},
  series = {Proceedings of Machine Learning Research},
  volume = {80},
  pages = {1096--1105},
  publisher = {PMLR},
  year = {2018},
  url = {https://proceedings.mlr.press/v80/dabney18a.html}
}

@inproceedings{rowland2019statistics,
  author = {Rowland, Mark and Dadashi, Robert and Kumar, Saurabh and Munos, R{\'e}mi and Bellemare, Marc G. and Dabney, Will},
  title = {Statistics and samples in distributional reinforcement learning},
  booktitle = {International Conference on Machine Learning},
  series = {Proceedings of Machine Learning Research},
  volume = {97},
  pages = {5528--5536},
  publisher = {PMLR},
  year = {2019},
  url = {https://proceedings.mlr.press/v97/rowland19a.html}
}

@inproceedings{ma2021codac,
  author = {Ma, Yecheng Jason and Jayaraman, Dinesh and Bastani, Osbert},
  title = {Conservative offline distributional reinforcement learning},
  booktitle = {Advances in Neural Information Processing Systems},
  volume = {34},
  pages = {19235--19247},
  year = {2021},
  url = {https://proceedings.neurips.cc/paper_files/paper/2021/hash/a05d886123a54de3ca4b0985b718fb9b-Abstract.html}
}

@inproceedings{cho2023pitfall,
  author = {Cho, Taehyun and Han, Seungyub and Lee, Heesoo and Lee, Kyungjae and Lee, Jungwoo},
  title = {Pitfall of optimism: Distributional reinforcement learning by randomizing risk criterion},
  booktitle = {Advances in Neural Information Processing Systems},
  volume = {36},
  pages = {56802--56824},
  year = {2023},
  url = {https://proceedings.neurips.cc/paper_files/paper/2023/hash/b1eb88348ee19a33c81cf5bc3fb8e9d2-Abstract-Conference.html}
}

@inproceedings{kim2023trust,
  author = {Kim, Dohyeong and Lee, Kyungjae and Oh, Songhwai},
  title = {Trust Region-Based Safe Distributional Reinforcement Learning for Multiple Constraints},
  booktitle = {Advances in Neural Information Processing Systems},
  volume = {36},
  pages = {19908--19939},
  year = {2023}
}

@article{ma2025dsac,
  author = {Ma, Xiaoteng and Chen, Junyao and Xia, Li and Yang, Jun and Zhao, Qianchuan and Zhou, Zhengyuan},
  title = {{DSAC}: Distributional Soft Actor-Critic for Risk-Sensitive Reinforcement Learning},
  journal = {Journal of Artificial Intelligence Research},
  volume = {83},
  year = {2025},
  doi = {10.1613/jair.1.17526}
}

@inproceedings{dong2026value,
  author = {Dong, Perry and Zheng, Chongyi and Finn, Chelsea and Sadigh, Dorsa and Eysenbach, Benjamin},
  title = {Value flows},
  booktitle = {International Conference on Learning Representations},
  year = {2026},
  url = {https://proceedings.iclr.cc/paper_files/paper/2026/hash/d11731354c5e446df4e050a89df78522-Abstract-Conference.html}
}

@inproceedings{lipman2022flow,
  author = {Lipman, Yaron and Chen, Ricky T. Q. and Ben-Hamu, Heli and Nickel, Maximilian and Le, Matt},
  title = {Flow Matching for Generative Modeling},
  booktitle = {International Conference on Learning Representations},
  year = {2023},
  url = {https://openreview.net/forum?id=PqvMRDCJT9t}
}

@inproceedings{liu2022flow,
  author = {Liu, Xingchao and Gong, Chengyue and Liu, Qiang},
  title = {Flow Straight and Fast: Learning to Generate and Transfer Data with Rectified Flow},
  booktitle = {International Conference on Learning Representations},
  year = {2023},
  url = {https://openreview.net/forum?id=XVjTT1nw5z}
}

@inproceedings{albergo2022building,
  author = {Albergo, Michael S. and {Vanden-Eijnden}, Eric},
  title = {Building Normalizing Flows with Stochastic Interpolants},
  booktitle = {International Conference on Learning Representations},
  year = {2023},
  url = {https://openreview.net/forum?id=li7qeBbCR1t}
}

@book{villani2009ot,
  author = {Villani, C{\'e}dric},
  title = {Optimal transport: old and new},
  series = {Grundlehren der mathematischen Wissenschaften},
  volume = {338},
  publisher = {Springer},
  year = {2009},
  doi = {10.1007/978-3-540-71050-9}
}

@inproceedings{bellemare2017distributional,
  author = {Bellemare, Marc G. and Dabney, Will and Munos, R{\'e}mi},
  title = {A Distributional Perspective on Reinforcement Learning},
  booktitle = {International Conference on Machine Learning},
  series = {Proceedings of Machine Learning Research},
  volume = {70},
  pages = {449--458},
  publisher = {PMLR},
  year = {2017},
  url = {https://proceedings.mlr.press/v70/bellemare17a.html}
}

@article{newey1987asymmetric,
  author = {Newey, Whitney K. and Powell, James L.},
  title = {Asymmetric least squares estimation and testing},
  journal = {Econometrica},
  volume = {55},
  number = {4},
  pages = {819--847},
  year = {1987}
}

@inproceedings{kostrikov2021iql,
  author = {Kostrikov, Ilya and Nair, Ashvin and Levine, Sergey},
  title = {Offline reinforcement learning with implicit {Q}-Learning},
  booktitle = {International Conference on Learning Representations},
  year = {2022},
  url = {https://arxiv.org/abs/2110.06169}
}

@inproceedings{espinosa2025shortcut,
  author = {Espinosa-Dice, Nicolas and Zhang, Yiyi and Chen, Yiding and Guo, Bradley and Oertell, Owen and Swamy, Gokul and Brantley, Kiant{\'e} and Sun, Wen},
  title = {Scaling Offline {RL} via Efficient and Expressive Shortcut Models},
  booktitle = {Advances in Neural Information Processing Systems},
  volume = {38},
  year = {2025},
  url = {https://papers.neurips.cc/paper_files/paper/2025/hash/03715f9a330c916da8144d1f8dad4554-Abstract-Conference.html}
}

@inproceedings{wang2026meanflow,
  author = {Wang, Zeyuan and Li, Da and Chen, Yulin and Shi, Ye and Bai, Liang and Yu, Tianyuan and Fu, Yanwei},
  title = {One-Step Generative Policies with {Q}-Learning: A Reformulation of {MeanFlow}},
  booktitle = {Proceedings of the AAAI Conference on Artificial Intelligence},
  volume = {40},
  pages = {26751--26759},
  year = {2026},
  doi = {10.1609/aaai.v40i31.39885}
}

@inproceedings{wang2023benefits,
  author = {Wang, Kaiwen and Zhou, Kevin and Wu, Runzhe and Kallus, Nathan and Sun, Wen},
  title = {The Benefits of Being Distributional: Small-Loss Bounds for Reinforcement Learning},
  booktitle = {Advances in Neural Information Processing Systems},
  volume = {36},
  pages = {2275--2312},
  year = {2023},
  doi = {10.52202/075280-0107},
  url = {https://proceedings.neurips.cc/paper_files/paper/2023/hash/06fc38f5c21ae66ef955e28b7a78ece5-Abstract-Conference.html}
}

@inproceedings{wang2024more,
  author = {Wang, Kaiwen and Oertell, Owen and Agarwal, Alekh and Kallus, Nathan and Sun, Wen},
  title = {More Benefits of Being Distributional: Second-Order Bounds for Reinforcement Learning},
  booktitle = {International Conference on Machine Learning},
  series = {Proceedings of Machine Learning Research},
  volume = {235},
  pages = {51192--51213},
  publisher = {PMLR},
  year = {2024},
  url = {https://proceedings.mlr.press/v235/wang24ba.html}
}

@inproceedings{cho2025bellman,
  author = {Cho, Taehyun and Han, Seungyub and Ju, Seokhun and Kim, Dohyeong and Lee, Kyungjae and Lee, Jungwoo},
  title = {{Bellman} Unbiasedness: Toward Provably Efficient Distributional Reinforcement Learning with General Value Function Approximation},
  booktitle = {International Conference on Machine Learning},
  series = {Proceedings of Machine Learning Research},
  volume = {267},
  pages = {10499--10523},
  publisher = {PMLR},
  year = {2025},
  url = {https://proceedings.mlr.press/v267/cho25a.html}
}

@inproceedings{kumar2019stabilizing,
  author = {Kumar, Aviral and Fu, Justin and Soh, Matthew and Tucker, George and Levine, Sergey},
  title = {Stabilizing off-policy {Q}-Learning via bootstrapping error reduction},
  booktitle = {Advances in Neural Information Processing Systems},
  volume = {32},
  year = {2019},
  url = {https://proceedings.neurips.cc/paper/2019/hash/c2073ffa77b5357a498057413bb09d3a-Abstract.html}
}

@article{nair2020awac,
  author = {Nair, Ashvin and Gupta, Abhishek and Dalal, Murtaza and Levine, Sergey},
  title = {{AWAC}: Accelerating online reinforcement learning with offline datasets},
  journal = {arXiv preprint arXiv:2006.09359},
  year = {2020},
  url = {https://arxiv.org/abs/2006.09359}
}

@inproceedings{fedus2020revisiting,
  author = {Fedus, William and Ramachandran, Prajit and Agarwal, Rishabh and Bengio, Yoshua and Larochelle, Hugo and Rowland, Mark and Dabney, Will},
  title = {Revisiting fundamentals of experience replay},
  booktitle = {International Conference on Machine Learning},
  series = {Proceedings of Machine Learning Research},
  volume = {119},
  pages = {3061--3071},
  publisher = {PMLR},
  year = {2020},
  url = {https://proceedings.mlr.press/v119/fedus20a.html}
}

@inproceedings{park2025ogbench,
  author = {Park, Seohong and Frans, Kevin and Eysenbach, Benjamin and Levine, Sergey},
  title = {{OGBench}: Benchmarking offline goal-conditioned {RL}},
  booktitle = {International Conference on Learning Representations},
  year = {2025},
  url = {https://proceedings.iclr.cc/paper_files/paper/2025/hash/ecd92623ac899357312aaa8915853699-Abstract-Conference.html}
}

@inproceedings{tarasov2023rebrac,
  author = {Tarasov, Denis and Kurenkov, Vladislav and Nikulin, Alexander and Kolesnikov, Sergey},
  title = {Revisiting the minimalist approach to offline reinforcement learning},
  booktitle = {Advances in Neural Information Processing Systems},
  volume = {36},
  pages = {11592--11620},
  year = {2023},
  url = {https://proceedings.neurips.cc/paper_files/paper/2023/hash/26cce1e512793f2072fd27c391e04652-Abstract-Conference.html}
}

@misc{jax2018github,
  author = {Bradbury, James and Frostig, Roy and Hawkins, Peter and Johnson, Matthew James and Leary, Chris and Maclaurin, Dougal and Necula, George and Paszke, Adam and VanderPlas, Jake and Wanderman-Milne, Skye and Zhang, Qiao},
  title = {{JAX}: Composable Transformations of {Python}+{NumPy} Programs},
  year = {2018},
  howpublished = {\url{https://github.com/jax-ml/jax}}
}

@article{hendrycks2016gelu,
  author = {Hendrycks, Dan and Gimpel, Kevin},
  title = {{Gaussian} Error Linear Units ({GELU}s)},
  journal = {arXiv preprint arXiv:1606.08415},
  year = {2016},
  url = {https://arxiv.org/abs/1606.08415}
}

@inproceedings{kingma2014adam,
  author = {Kingma, Diederik P. and Ba, Jimmy},
  title = {{Adam}: A Method for Stochastic Optimization},
  booktitle = {International Conference on Learning Representations},
  year = {2015},
  url = {https://openreview.net/forum?id=8gmWwjFyLj}
}

@article{abraham2026long,
  author = {Abraham, Armaan A. and Shi, Lucy Xiaoyang and Finn, Chelsea},
  title = {Long-Horizon {Q}-Learning: Accurate Value Learning via n-Step Inequalities},
  journal = {arXiv preprint arXiv:2605.05812},
  year = {2026},
  url = {https://arxiv.org/abs/2605.05812}
}
\bibliographystyle{style/iclr2027_conference}

\newpage
\appendix

\newpage

\makeatletter

\theoremstyle{plain}

\@ifundefined{theorem}{%
  \newtheorem{theorem}{Theorem}[section]
}{}

\@ifundefined{lemma}{%
  \newtheorem{lemma}[theorem]{Lemma}
}{}

\theoremstyle{definition}

\@ifundefined{definition}{%
  \newtheorem{definition}[theorem]{Definition}
}{}

\@ifundefined{assumption}{%
  \newtheorem{assumption}[theorem]{Assumption}
}{}

\theoremstyle{plain}

\makeatother

\section{Future Work}

There exist several promising directions for future work. First, scaling NQA to larger, more capable models (\textit{e.g.}, Vision-Language-Action models) in real-world scenarios represents a vital step toward practical robotic deployment. Second, extending NQA to discrete action spaces could enhance large language models (LLMs) while improving RL training efficiency, given that current LLM post-training relies heavily on on-policy algorithms. We hope NQA serves as a foundational step toward scalable, highly efficient reinforcement learning for next-generation self-improving AI.

\section{Theoretical Guarantees}
\label{appendix:theory}

\subsection{Tilted Distribution Velocity Field $v_\beta^*$}
\label{appendix:v_beta_star}

Fix $s\in\mathcal S$ and $\alpha>0$.
Recall that Adjoint Matching considers the memoryless SDE process
\begin{equation}
\label{eq:nqa_controlled_sde}
dX_t^u
=
\left[
b_\beta(X_t^u,t;s)
+
\sigma(t)u(X_t^u,t;s)
\right]dt
+
\sigma(t)dB_t,
\qquad
0<t<1,
\end{equation}
where $B_t$ is standard $m$-dimensional Brownian motion, $\sigma(t)>0$
is scalar, $u$ is the control vector field, and $b_\beta$ is the drift associated
with the exact population behavior velocity field $v_\beta$. For the linear
interpolation $x_t=(1-t)\epsilon+ta$, with independent
$\epsilon\sim\mathcal N(0,I_m)$ and $a\sim p_\beta(\cdot\mid s)$,
the corresponding noise schedule and behavior drift are
\begin{equation}
\label{eq:nqa_memoryless_dynamics}
\sigma(t)^2
=
\frac{2(1-t)}{t},
\qquad
b_\beta(x,t;s)
=
2v_\beta(x,t;s)-\frac{x}{t},
\qquad
0<t<1.
\end{equation}

Since $\sigma(t)$ is singular at zero, we use the SDE only for $t>0$
and assume that the distribution of $X_t^u$ converges to
$\mathcal N(0,I_m)$ as $t\to0^+$. This is a limit of marginal
distributions, not an ordinary It\^o initial condition at zero.
Integrals starting at zero are understood as limits of integrals
starting at a positive time.

For a frozen control $\bar u=\operatorname{stopgrad}(u)$, let
$\mathbb E_s^{\bar u}$ denote expectation under the trajectory law of
$X^{\bar u}$. The corresponding lean adjoint with the value function $Z$
satisfies
\begin{equation}
\label{eq:nqa_lean_adjoint}
\frac{d}{dt}\tilde a_t
=
-
\left[
\nabla_x b_\beta(X_t^{\bar u},t;s)
\right]^\top
\tilde a_t,
\qquad
\tilde a_1
=
-\frac{1}{\alpha}
\nabla_x Z(s,X_1^{\bar u}).
\end{equation}
Assume that $Z(s,\cdot)$ and $b_\beta(\cdot,t;s)$ are continuously
differentiable, that the processes, adjoints, and conditional expectations
below are well-defined, and that
$\mathbb E_s^{\bar u}\int_0^1\sigma(t)^2\|\tilde a_t\|_2^2dt<\infty$
for each frozen control considered. Adjoint Matching minimizes the
unrestricted population regression objective
\begin{equation}
\label{eq:nqa_am_objective}
\mathcal L_{\mathrm{AM}}(u;\bar u)
=
\mathbb E_s^{\bar u}
\left[
\int_0^1
\frac{1}{2}
\left\|
u(X_t^{\bar u},t;s)
+
\sigma(t)\tilde a_t
\right\|_2^2dt
\right].
\end{equation}

\begin{tcolorbox}[
  enhanced,
  frame hidden,
  colback=green0!30!white,
  coltext=black,
  borderline west={2pt}{0pt}{green1},
  borderline east={2pt}{0pt}{green0},
  borderline north={2pt}{0pt}{green0},
  borderline south={2pt}{0pt}{green0},
  arc=0mm
]
\begin{lemma}[Conditional minimizer of Adjoint Matching]
\label{lem:nqa_am_conditional_minimizer}
\normalfont
Fix $s\in\mathcal S$ and a frozen control $\bar u$. For almost every
$t\in(0,1)$ and almost every $x$ under the marginal law of $X_t^{\bar u}$,
\begin{align}
&\operatorname*{arg\,min}_{q\in\mathbb R^m}
\mathbb E_s^{\bar u}
\left[
\frac{1}{2}
\left\|
q+\sigma(t)\tilde a_t
\right\|_2^2
\,\middle|\,
X_t^{\bar u}=x
\right]
\notag\\
&\qquad=
-\sigma(t)
\mathbb E_s^{\bar u}
\left[
\tilde a_t
\,\middle|\,
X_t^{\bar u}=x
\right].
\label{eq:nqa_conditional_control}
\end{align}
Consequently, if $u^*$ is an unrestricted population fixed point of
Adjoint Matching, then, with the same almost-everywhere qualification,
\begin{equation}
\label{eq:nqa_optimal_control}
u^*(x,t;s)
=
-\sigma(t)
\mathbb E_s^*
\left[
\tilde a_t
\,\middle|\,
X_t^*=x
\right],
\end{equation}
where $\mathbb E_s^*:=\mathbb E_s^{u^*}$.
\end{lemma}
\end{tcolorbox}

\begin{proof}
With $\bar u$ frozen, the trajectory law and adjoint target are fixed.
For almost every $(t,x)$, the conditional squared-error objective is
strictly convex in $q$, and its gradient is
\begin{equation}
q+\sigma(t)\mathbb E_s^{\bar u}
[\tilde a_t\mid X_t^{\bar u}=x].
\notag
\end{equation}
Setting this gradient to zero proves
Eq.\ref{eq:nqa_conditional_control}. At a population fixed point,
$\bar u=u^*$, which gives Eq.\ref{eq:nqa_optimal_control}.
\end{proof}

\begin{tcolorbox}[
  enhanced,
  frame hidden,
  colback=green0,
  coltext=black,
  borderline={2pt}{0pt}{green2},
  arc=2mm
]
\begin{theorem}[\textbf{Conditional recovery of the tilted velocity field}]
\label{thm:nqa_tilted_velocity}
\normalfont
Fix $s\in\mathcal S$, $\alpha>0$, and $Z$, and assume
$0<\mathbb E_{a\sim p_\beta(\cdot\mid s)}[e^{Z(s,a)/\alpha}]<\infty$.
Let $p_\beta^*(\cdot\mid s)$ be the distribution obtained by reweighting
$p_\beta(\cdot\mid s)$ by $e^{Z(s,a)/\alpha}$ and normalizing.
Suppose $u^*$ is a population fixed point of Adjoint Matching that is
optimal for the memoryless control problem with running cost
$\|u\|_2^2/2$ and terminal cost $-Z(s,\cdot)/\alpha$.
Let $X_t^*$ and $\tilde a_t$ be its controlled process and lean adjoint.
Assume the exact memoryless correspondence: $X_1^*$ has distribution
$p_\beta^*(\cdot\mid s)$, and its drift and associated velocity satisfy
$b_\beta^*(x,t;s)=2v_\beta^*(x,t;s)-x/t$.
Then, for almost every $t\in(0,1)$ and almost every $x$ under
the distribution of $X_t^*$,
\begin{equation}
\label{eq:nqa_exact_tilted_velocity}
\mathbb E_s^*
\left[
v_\beta(X_t^*,t;s)
-
\frac{\sigma(t)^2}{2}\tilde a_t
\,\middle|\,
X_t^*=x
\right]
=
v_\beta^*(x,t;s).
\end{equation}
\end{theorem}
\end{tcolorbox}

\begin{proof}
By Lemma~\ref{lem:nqa_am_conditional_minimizer}, the optimal control
satisfies Eq.\ref{eq:nqa_optimal_control}. Therefore, the drift of the
optimal controlled process is
\begin{align}
b_\beta^*(x,t;s)
&=
b_\beta(x,t;s)
+
\sigma(t)u^*(x,t;s)
\notag\\
&=
b_\beta(x,t;s)
-
\sigma(t)^2
\mathbb E_s^*
\left[
\tilde a_t
\,\middle|\,
X_t^*=x
\right].
\label{eq:nqa_tilted_drift}
\end{align}

By the assumed exact memoryless correspondence,
\begin{equation}
\label{eq:nqa_tilted_memoryless_dynamics}
b_\beta^*(x,t;s)
=
2v_\beta^*(x,t;s)-\frac{x}{t}.
\end{equation}
Subtracting Eq.\ref{eq:nqa_memoryless_dynamics} from
Eq.\ref{eq:nqa_tilted_memoryless_dynamics} and using
Eq.\ref{eq:nqa_tilted_drift} gives
\begin{equation}
\label{eq:nqa_tilted_velocity_mean}
v_\beta^*(x,t;s)
=
v_\beta(x,t;s)
-
\frac{\sigma(t)^2}{2}
\mathbb E_s^*
\left[
\tilde a_t
\,\middle|\,
X_t^*=x
\right].
\end{equation}

Conditioning on $X_t^*=x$ fixes $v_\beta(X_t^*,t;s)$ at
$v_\beta(x,t;s)$. Thus Eq.\ref{eq:nqa_tilted_velocity_mean} is exactly
Eq.\ref{eq:nqa_exact_tilted_velocity}.
\end{proof}

\newpage

\subsection{Q-Adjoint Anchoring}
\label{appendix:qaa}

Independently sample $s\sim\mathcal D$,
$\epsilon\sim\mathcal N(0,I_m)$, and
$t\sim\operatorname{Unif}([0,1])$. Define
\begin{equation}
x_{t,\theta}
=
(1-t)\epsilon+t\mu_\theta^\pi(s,\epsilon),
\qquad
d_\theta
=
\mu_\theta^\pi(s,\epsilon)-\epsilon.
\notag
\end{equation}
Thus,
\begin{equation}
x_{0,\theta}=\epsilon,
\qquad
x_{1,\theta}=\mu_\theta^\pi(s,\epsilon),
\qquad
\frac{d}{dt}x_{t,\theta}=d_\theta.
\notag
\end{equation}
The actor distribution is defined by sampling:
\begin{equation}
\mu_\theta^\pi(s,\epsilon)\sim\pi_\theta(\cdot\mid s),
\qquad
\epsilon\sim\mathcal N(0,I_m).
\notag
\end{equation}

Let $v_\beta^*$ denote the tilted velocity field characterized in
Theorem~\ref{thm:nqa_tilted_velocity}. Define the ideal Q-Adjoint Anchoring
objective using this exact velocity as
\begin{equation}
\label{eq:nqa_aa_loss}
\mathcal L_{\mathrm{AA}}(\theta)
:=
\mathbb E_{s,\epsilon,t}
\left[
\left\|
d_\theta
-
v_\beta^*(x_{t,\theta},t;s)
\right\|_2^2
\right].
\end{equation}
The stop-gradient copy $x_{t,\bar\theta}$ has the same forward value as
$x_{t,\theta}$, so it leaves this loss value unchanged, but changes its
gradient. The result below uses the ideal loss; it does not prove
convergence of stop-gradient updates. Also,
Theorem~\ref{thm:nqa_tilted_velocity} takes a conditional mean under the
optimal SDE law, not an adjoint from an arbitrary actor-generated path.

\begin{assumption}[Regularity of the tilted flow]
\label{ass:nqa_lipschitz}
Assume the actor and $v_\beta^*$ are jointly measurable.
For each $s\in\mathcal S$, the ODE
\begin{equation}
\label{eq:nqa_tilted_ode}
\frac{d}{dt}X_t
=
v_\beta^*(X_t,t;s),
\qquad
X_0\sim\mathcal N(0,I_m),
\end{equation}
admits a unique absolutely continuous solution on $[0,1]$ for every
initial point. With the stated Gaussian initialization,
$X_1\sim p_\beta^*(\cdot\mid s)$. Moreover, there exists
$L\geq 0$, uniformly over $(s,t)$, such that
\begin{equation}
\left\|
v_\beta^*(x,t;s)
-
v_\beta^*(y,t;s)
\right\|_2
\leq
L\|x-y\|_2.
\notag
\end{equation}
The distributions $\pi_\theta(\cdot\mid s)$ and
$p_\beta^*(\cdot\mid s)$ have finite second moments, and
$\mathcal L_{\mathrm{AA}}(\theta)<\infty$.
\end{assumption}

\begin{tcolorbox}[
  enhanced,
  frame hidden,
  colback=green0!30!white,
  coltext=black,
  borderline west={2pt}{0pt}{green1},
  borderline east={2pt}{0pt}{green0},
  borderline north={2pt}{0pt}{green0},
  borderline south={2pt}{0pt}{green0},
  arc=0mm
]
\begin{lemma}[Endpoint mismatch is controlled by the flow residual]
\label{lem:nqa_endpoint}
\normalfont
Under Assumption~\ref{ass:nqa_lipschitz}, let $X_t$ solve
Eq.\ref{eq:nqa_tilted_ode}, and let $y_t$ be any absolutely continuous
path initialized at the same point, $y_0=X_0$. Then
\begin{equation}
\label{eq:nqa_endpoint_bound}
\|y_1-X_1\|_2^2
\leq
e^{2L}
\int_0^1
\left\|
\dot y_t-v_\beta^*(y_t,t;s)
\right\|_2^2dt.
\end{equation}
\end{lemma}
\end{tcolorbox}

\begin{proof}
The claim is immediate if the integral on the right is infinite.
Otherwise, define
\begin{equation}
e_t:=y_t-X_t,
\qquad
r_t:=\dot y_t-v_\beta^*(y_t,t;s).
\notag
\end{equation}
Since $e_0=0$, the ODE and the Lipschitz assumption give
\begin{equation}
\|e_t\|_2
\leq
\int_0^t\bigl(L\|e_\tau\|_2+\|r_\tau\|_2\bigr)\,d\tau.
\notag
\end{equation}
Gr\"onwall's inequality and Cauchy--Schwarz therefore yield
\begin{align}
\|e_1\|_2
&\leq \int_0^1 e^{L(1-t)}\|r_t\|_2\,dt
\notag\\
&\leq e^L\left(\int_0^1\|r_t\|_2^2\,dt\right)^{1/2}.
\notag
\end{align}
Squaring proves Eq.\ref{eq:nqa_endpoint_bound}.
\end{proof}

\begin{tcolorbox}[
  enhanced,
  frame hidden,
  colback=green0,
  coltext=black,
  borderline={2pt}{0pt}{green2},
  arc=2mm
]
\begin{theorem}[\textbf{Wasserstein guarantee for Q-Adjoint Anchoring}]
\label{thm:nqa_qaa}
\normalfont
Under Assumption~\ref{ass:nqa_lipschitz},
\begin{equation}
\label{eq:nqa_qaa_bound}
\mathbb E_{s\sim\mathcal D}
\left[
W_2^2
\left(
\pi_\theta(\cdot\mid s),
p_\beta^*(\cdot\mid s)
\right)
\right]
\leq
e^{2L}
\mathcal L_{\mathrm{AA}}(\theta).
\end{equation}
Let $X_t(s,\epsilon)$ denote the solution of
Eq.\ref{eq:nqa_tilted_ode} with $X_0=\epsilon$.
In particular, the loss vanishes in the straight-flow
case where, for almost every $(s,\epsilon)$,
\begin{equation}
X_t(s,\epsilon)
=
x_{t,\theta}
=
(1-t)\epsilon+t\mu_\theta^\pi(s,\epsilon),
\qquad
0\leq t\leq1,
\notag
\end{equation}
or equivalently,
$v_\beta^*(x_{t,\theta},t;s)=d_\theta$ for almost every $t$. In this case,
$\mathcal L_{\mathrm{AA}}(\theta)=0$ and
$\pi_\theta(\cdot\mid s)=p_\beta^*(\cdot\mid s)$ for
$\mathcal D$-almost every $s$.
\end{theorem}
\end{tcolorbox}

\begin{proof}
For fixed $s$ and $\epsilon$, let $X_t$ solve
Eq.\ref{eq:nqa_tilted_ode} with $X_0=\epsilon$.
When $\epsilon\sim\mathcal N(0,I_m)$, the two endpoints
$\mu_\theta^\pi(s,\epsilon)$ and $X_1$ have distributions
$\pi_\theta(\cdot\mid s)$ and $p_\beta^*(\cdot\mid s)$.
Using the same noise gives a coupling, so
\begin{equation}
\label{eq:nqa_noise_coupling}
W_2^2\left(\pi_\theta(\cdot\mid s),p_\beta^*(\cdot\mid s)\right)
\leq
\mathbb E_\epsilon
\left[\|\mu_\theta^\pi(s,\epsilon)-X_1\|_2^2\right].
\end{equation}
Apply Lemma~\ref{lem:nqa_endpoint} to $y_t=x_{t,\theta}$.
Since $y_0=X_0=\epsilon$ and $\dot y_t=d_\theta$,
\begin{equation}
\label{eq:nqa_pathwise_aa_bound}
\|\mu_\theta^\pi(s,\epsilon)-X_1\|_2^2
\leq
 e^{2L}\int_0^1
\|d_\theta-v_\beta^*(x_{t,\theta},t;s)\|_2^2\,dt.
\end{equation}
Taking expectations over $s$ and $\epsilon$ and using the uniform
sampling of $t$ proves Eq.\ref{eq:nqa_qaa_bound}.
In the straight-flow case the integrand vanishes, so both the loss and
the Wasserstein distance are zero.
\end{proof}

\newpage

\subsection{Noise-conditioned Q-Chunking}
\label{appendix:nqc}

\begin{definition}[Conditional horizon reduction]
\label{def:nqa_horizon_reduction}
Fix the policy $\pi_\theta$ and horizons $H\geq n\geq1$, with the actor
producing $n$-step action chunks. Partition an
$H$-step action sequence into the retained prefix and omitted suffix:
\begin{equation}
c:=a_{0:n-1},
\qquad
b:=a_{n:H-1},
\qquad
a_{0:H-1}=(c,b).
\notag
\end{equation}
Here, $c$ is the $n$-step action chunk retained by the reduced value
function, while $b$ contains the remaining $H-n$ actions. When $H=n$,
the suffix $b$ is empty.

Conditioned on the retained input $(s,c)$, independently sample the
omitted suffix $B$ and critic noise $E$:
\begin{equation}
\label{eq:nqa_suffix_noise_law}
B\sim\mathcal D(\cdot\mid s,c),
\qquad
E\sim\mathcal N(0,I_m).
\end{equation}
All expectations over $B,E$ below use this conditional sampling rule.

For a bounded critic $Q$, define
\begin{equation}
\label{eq:nqa_conditional_q_random_variable}
X_{s,c}^{Q}
:=
Q(s,(c,B),E).
\end{equation}
Its randomness comes from the omitted suffix $B$ and critic noise $E$.
\end{definition}

\begin{definition}[Expectile and essential-supremum functionals]
\label{def:nqa_expectile}
For $\kappa\in[\tfrac12,1)$, define the asymmetric squared loss
\begin{equation}
L_2^\kappa(w)
:=
\left|
\kappa-\mathbf 1\{w<0\}
\right|w^2.
\notag
\end{equation}
For a bounded random variable $X$, its $\kappa$-expectile is
\begin{equation}
\label{eq:nqa_expectile_definition}
e_\kappa(X)
:=
\operatorname*{arg\,min}_{z\in\mathbb R}
\mathbb E
\left[
L_2^\kappa(X-z)
\right],
\end{equation}
where the expectation is taken with respect to the law of $X$.

For the limiting case $\kappa=1$, define
\begin{equation}
\label{eq:nqa_e1_definition}
e_1(X)
:=
\operatorname*{ess\,sup}X.
\end{equation}
The essential supremum is the smallest number that bounds $X$ with
probability one. Thus, $e_\kappa(X_{s,c}^{Q})$ is the conditional upper
expectile over the suffix and noise, while $e_1(X_{s,c}^{Q})$ is their
conditional essential supremum. The latter is defined directly, not as
a unique minimizer of the squared loss at $\kappa=1$.
\end{definition}

\begin{tcolorbox}[
  enhanced,
  frame hidden,
  colback=green0!30!white,
  coltext=black,
  borderline west={2pt}{0pt}{green1},
  borderline east={2pt}{0pt}{green0},
  borderline north={2pt}{0pt}{green0},
  borderline south={2pt}{0pt}{green0},
  arc=0mm
]
\begin{lemma}[Non-expansiveness of expectiles]
\label{lem:nqa_expectile}
\normalfont
Let $X$ and $Y$ be bounded random variables on the same probability space. For
$\kappa\in[\tfrac12,1]$, if $|X-Y|\leq\delta$ almost surely, then
\begin{equation}
\label{eq:nqa_expectile_nonexpansive}
\left|
e_\kappa(X)-e_\kappa(Y)
\right|
\leq
\delta.
\end{equation}
For $\kappa<1$, $e_\kappa(X)$ is unique, non-decreasing in $\kappa$, and
satisfies
\begin{equation}
e_{1/2}(X)
=
\mathbb E[X],
\qquad
\operatorname*{ess\,inf}X
\leq
e_\kappa(X)
\leq
e_1(X).
\notag
\end{equation}
\end{lemma}
\end{tcolorbox}

\begin{proof}
For $\kappa<1$, strict convexity and coercivity give a unique minimizer.
Its first-order condition is
\begin{equation}
\label{eq:nqa_expectile_foc}
\kappa\mathbb E[(X-z)_+]
=
(1-\kappa)\mathbb E[(z-X)_+],
\end{equation}
where $(w)_+:=\max\{w,0\}$.
The left side minus the right side is strictly decreasing in $z$ and
non-decreasing in $X$ and $\kappa$, so its zero is monotone in $X$ and
$\kappa$. Shifting $X$ and $z$ by the same constant leaves the equation
unchanged, proving $e_\kappa(X+c)=e_\kappa(X)+c$.
At $\kappa=1/2$, the equation gives $z=\mathbb E[X]$; for all
$\kappa<1$, the root lies between the essential infimum and supremum of $X$.
Finally, $Y-\delta\leq X\leq Y+\delta$ implies
\begin{equation}
e_\kappa(Y)-\delta\leq e_\kappa(X)\leq e_\kappa(Y)+\delta,
\notag
\end{equation}
which proves Eq.\ref{eq:nqa_expectile_nonexpansive}.
For $\kappa=1$, the same argument applies because the essential
supremum is also monotone and translation equivariant.
\end{proof}

\begin{definition}[Noise-conditioned Bellman operator]
\label{def:nqa_bellman_operator}
Let
\begin{equation}
R_H
:=
\sum_{i=0}^{H-1}\gamma^i r_i.
\notag
\end{equation}
For a bounded critic $Q$, define
\begin{align}
(\mathsf T_\kappa^\pi Q)
(s,a_{0:H-1},\varepsilon)
&:=
\mathbb E
\left[
R_H
+
\gamma^H
e_\kappa
\left(
X_{s_H,c_H}^{Q}
\right)
\,\middle|\,
s_0=s,\,
a_{0:H-1}
\right],
\label{eq:nqa_bellman_operator}\\
c_H
&:=
\mu_\theta^\pi(s_H,\varepsilon).
\notag
\end{align}
Here, $\varepsilon$ is held fixed in the conditional expectation and
determines the retained chunk at $s_H$. In contrast,
$X_{s_H,c_H}^{Q}$ varies over the omitted suffix and independent critic
noise according to Definition~\ref{def:nqa_horizon_reduction}.

The corresponding population critic-regression objective is
\begin{equation}
\label{eq:nqa_q_population_loss}
\mathcal L_Q(\widetilde Q;Q)
:=
\mathbb E
\left[
\left(
\widetilde Q(s_0,a_{0:H-1},\epsilon')
-
\left[
R_H
+
\gamma^H
e_\kappa
\left(
X_{s_H,c_H'}^{Q}
\right)
\right]
\right)^2
\right],
\end{equation}
where
\begin{equation}
\epsilon'\sim\mathcal N(0,I_m),
\qquad
c_H'
:=
\mu_\theta^\pi(s_H,\epsilon'),
\notag
\end{equation}
and the expectation is over the sampled $H$-step trajectory and
$\epsilon'$, which is independent of that trajectory.
\end{definition}

Let $\mathcal Q$ be the space of bounded measurable critics, with
\begin{equation}
\|Q\|_\infty
:=
\sup_{s,a_{0:H-1},\epsilon}
|Q(s,a_{0:H-1},\epsilon)|.
\notag
\end{equation}
Assume bounded rewards, $0\leq\gamma<1$, a fixed measurable policy, and
fixed measurable conditional trajectory and suffix laws. These laws agree
with the regression sampling law on its support and are specified at all
inputs needed by the operator, including queried inputs outside the data support.

\begin{tcolorbox}[
  enhanced,
  frame hidden,
  colback=green0,
  coltext=black,
  borderline={2pt}{0pt}{green2},
  arc=2mm
]
\begin{theorem}[\textbf{Contraction of the noise-conditioned Bellman operator}]
\label{thm:nqa_contraction}
\normalfont
For every $\kappa\in[\tfrac12,1]$, the unrestricted population
minimizer of Eq.\ref{eq:nqa_q_population_loss} is
$\mathsf T_\kappa^\pi Q$ almost everywhere under the critic-input
distribution. Moreover,
\begin{equation}
\label{eq:nqa_contraction}
\|\mathsf T_\kappa^\pi Q_1-\mathsf T_\kappa^\pi Q_2\|_\infty
\leq
\gamma^H\|Q_1-Q_2\|_\infty.
\end{equation}
Therefore, $\mathsf T_\kappa^\pi$ has a unique bounded fixed point
$Q_\kappa^\pi$, and its exact operator iterates
$Q_{j+1}=\mathsf T_\kappa^\pi Q_j$ converge uniformly to $Q_\kappa^\pi$
from every $Q_0\in\mathcal Q$.
\end{theorem}
\end{tcolorbox}

\begin{proof}
Squared-error regression is minimized by the conditional mean of its
target. Since $\epsilon'$ is independent of the sampled trajectory,
this mean is Eq.\ref{eq:nqa_bellman_operator}.

Set $\delta=\|Q_1-Q_2\|_\infty$. Using the same $B,E$ for both critics
gives $|X_{s,c}^{Q_1}-X_{s,c}^{Q_2}|\leq\delta$ with probability one.
By Lemma~\ref{lem:nqa_expectile},
\begin{equation}
|e_\kappa(X_{s,c}^{Q_1})-e_\kappa(X_{s,c}^{Q_2})|
\leq\delta.
\notag
\end{equation}
The reward terms cancel when subtracting the two Bellman targets.
Taking their conditional expectations and then the supremum gives
\begin{equation}
\|\mathsf T_\kappa^\pi Q_1-\mathsf T_\kappa^\pi Q_2\|_\infty
\leq\gamma^H\delta.
\notag
\end{equation}
Bounded rewards and fixed measurable conditional laws ensure that
$\mathsf T_\kappa^\pi$ maps $\mathcal Q$ into itself.
The space $\mathcal Q$ is complete in the supremum norm, and
$\gamma^H<1$. Banach's fixed-point theorem therefore gives a unique
fixed point and uniform convergence of the exact operator iterates.
\end{proof}

\begin{definition}[Upper expectile regression]
\label{def:nqa_upper_expectile_regression}
For $\kappa\in[\tfrac12,1)$, a fixed bounded critic $Q$, and a candidate
reduced value function $\widetilde Z$, define
\begin{equation}
\label{eq:nqa_z_population_loss}
\mathcal L_Z(\widetilde Z;Q)
:=
\mathbb E_{\substack{
(s,a_{0:H-1})\sim\mathcal D,\\
\epsilon\sim\mathcal N(0,I_m)
}}
\left[
L_2^\kappa
\left(
Q(s,a_{0:H-1},\epsilon)
-
\widetilde Z(s,a_{0:n-1})
\right)
\right].
\end{equation}
The input to $\widetilde Z$ retains only the first $n$ actions, whereas
the regression target varies over both the omitted suffix
$a_{n:H-1}$ and the critic noise $\epsilon$.
\end{definition}

\begin{tcolorbox}[
  enhanced,
  frame hidden,
  colback=green0,
  coltext=black,
  borderline={2pt}{0pt}{green2},
  arc=2mm
]
\begin{theorem}[\textbf{Convergence to the suffix--noise essential supremum}]
\label{thm:nqa_expectile_limit}
\normalfont
Fix a bounded critic $Q$. For $\kappa\in[\tfrac12,1)$, choose the
population minimizer of Eq.\ref{eq:nqa_z_population_loss} as
\begin{equation}
\label{eq:nqa_z_population_minimizer}
\widetilde Z_\kappa^*(s,c)
=
e_\kappa(X_{s,c}^{Q}).
\end{equation}
This minimizer is unique up to equality almost everywhere under the
data distribution. For the displayed choice, at every $(s,c)$ with a
specified conditional law,
\begin{align}
\lim_{\kappa\to1^-}
\widetilde Z_\kappa^*(s,c)
&=
e_1(X_{s,c}^{Q})
\notag\\
&=
\operatorname*{ess\,sup}_{B,E}
Q(s,(c,B),E).
\label{eq:nqa_expectile_supremum_limit}
\end{align}
Consequently, for $Q=Q_N^\pi:=Q_1^\pi$, the unique fixed point of
$\mathsf T_1^\pi$ from Theorem~\ref{thm:nqa_contraction},
\begin{align}
\lim_{\kappa\to1^-}
\widetilde Z_\kappa^*(s,a_{0:n-1})
&=
\operatorname*{ess\,sup}_{\substack{
a_{n:H-1}\sim
\mathcal D(\cdot\mid s,a_{0:n-1}),\\
\epsilon\sim\mathcal N(0,I_m)
}}
Q_N^\pi(s,a_{0:H-1},\epsilon).
\label{eq:nqa_Qpi_recovery}
\end{align}
At finite $\kappa<1$, the population target is the conditional
$\kappa$-expectile rather than the conditional essential supremum.
The critic $Q$ is held fixed throughout this expectile limit.
The essential supremum is over the conditional suffix and noise in
Eq.\ref{eq:nqa_suffix_noise_law}, not over all environment outcomes.
\end{theorem}
\end{tcolorbox}

\begin{proof}
Conditioning on the retained input $(s,c)$ gives
\begin{equation}
\mathcal L_Z(\widetilde Z;Q)
=
\mathbb E_{(s,c)\sim\mathcal D}
\left[
\mathbb E_{B,E}
\left[L_2^\kappa\bigl(Q(s,(c,B),E)-\widetilde Z(s,c)\bigr)\right]
\right],
\notag
\end{equation}
where the inner expectation uses Eq.\ref{eq:nqa_suffix_noise_law}.
By the definition of the expectile, each conditional loss is uniquely
minimized at $e_\kappa(X_{s,c}^Q)$, proving
Eq.\ref{eq:nqa_z_population_minimizer}.

Fix $(s,c)$ and abbreviate
\begin{equation}
X:=X_{s,c}^{Q},
\qquad
\ell:=\operatorname*{ess\,inf}X,
\qquad
U:=\operatorname*{ess\,sup}X.
\notag
\end{equation}
Lemma~\ref{lem:nqa_expectile} implies that $e_\kappa(X)$ increases to
some $z^*\leq U$ as $\kappa\to1^-$. Its first-order condition gives
\begin{align}
0\leq\mathbb E[(X-e_\kappa(X))_+]
&=\frac{1-\kappa}{\kappa}\mathbb E[(e_\kappa(X)-X)_+]
\notag\\
&\leq\frac{1-\kappa}{\kappa}(U-\ell)
\xrightarrow[\kappa\to1^-]{}0.
\label{eq:nqa_positive_residual_limit}
\end{align}
The positive part is bounded by $U-\ell$, so dominated convergence
yields $\mathbb E[(X-z^*)_+]=0$.
Thus $X\leq z^*$ with probability one, which implies $U\leq z^*$.
Therefore $z^*=U$, proving Eq.\ref{eq:nqa_expectile_supremum_limit}.
Taking $Q=Q_N^\pi=Q_1^\pi$ proves Eq.\ref{eq:nqa_Qpi_recovery}.
\end{proof}

\newpage

\section{Extended Ablation Studies}
\label{appendix:ablation}

\subsection{Full Result on Ablation Study 1}
\label{appendix:H_sensitivity}

To ensure a fair comparison, our main baseline evaluations in \Cref{tab:full_result} fix the horizon length at $H = 5$. In ablation study 1, we scale the horizon length to $H \ge 10$ to evaluate how performance varies with longer horizon lengths, setting $\alpha=1$ and $\lambda=3$.

% \horizonablationcell{offline lower}{offline upper}{offline mean}{online lower}{online upper}{online mean}
% Renders mean [lower,upper] -> mean [lower,upper] as a single stacked table cell.
% Requires \usepackage[table]{xcolor} for \cellcolor, and green0-green2 colors.
% Keep this table's formatting independent of other tables.
\begingroup
\newcommand{\horizonablationvalue}[3]{%
  \overset{\text{\footnotesize [#1,#2]}}{\text{\huge \makebox[1.8em][c]{#3}}}%
}
\newcommand{\horizonablationcell}[6]{%
  \smash{\scalebox{0.35}{$
    \horizonablationvalue{#1}{#2}{#3}
    \hspace{-0.40em}\raisebox{1.2ex}{\scalebox{1.5}[1.3]{$\to$}}\hspace{-0.40em}
    \horizonablationvalue{#4}{#5}{#6}
  $}}%
}

%%% Ablation on the critic chunk horizon $H$
\vspace{-0.1in}
\begin{table}[h]
  \caption{\textbf{Full result on the critic chunk horizon $H$.}
  Each cell shows 95\% confidence interval of offline $\to$ online success rate averaged over 4 seeds.
  Numbers are bolded within 95\% of the task's best value. Shading goes dark to light from 90\%, 70\% to 50\% of the task's best online value.
  The final row averages the success rates on five tasks of \texttt{humanoidmaze-giant-navigate}.}
  \label{tab:h_ablation}
  \begin{center}
    \begin{small}
    \begin{sc}
      \setlength{\tabcolsep}{3pt}
      \renewcommand{\arraystretch}{1.3}
      \resizebox{\textwidth}{!}{%
      \begin{tabular}{c|cccc}
        \toprule
        Task $\backslash$ $H$ & \scriptsize 10 & \scriptsize 15 & \scriptsize 20 & \scriptsize 25 \\
        \midrule
        \scriptsize humanoidmaze-giant-navigate-singletask-task1-v0 & \cellcolor{green1!80}\horizonablationcell{82}{89}{85}{77}{91}{84} & \cellcolor{green2!80}\horizonablationcell{85}{92}{\textbf{89}}{88}{95}{\textbf{92}} & \cellcolor{green2!80}\horizonablationcell{88}{94}{\textbf{91}}{87}{92}{90} & \cellcolor{green2!80}\horizonablationcell{86}{95}{\textbf{91}}{93}{98}{\textbf{96}} \\
        \midrule
        \scriptsize humanoidmaze-giant-navigate-singletask-task2-v0 & \cellcolor{green2!80}\horizonablationcell{92}{96}{94}{97}{99}{\textbf{98}} & \cellcolor{green2!80}\horizonablationcell{97}{99}{\textbf{98}}{99}{100}{\textbf{100}} & \cellcolor{green2!80}\horizonablationcell{97}{98}{\textbf{98}}{99}{100}{\textbf{100}} & \cellcolor{green2!80}\horizonablationcell{98}{100}{\textbf{99}}{99}{100}{\textbf{99}} \\
        \midrule
        \scriptsize humanoidmaze-giant-navigate-singletask-task3-v0 & \cellcolor{green1!80}\horizonablationcell{53}{60}{57}{78}{88}{83} & \cellcolor{green2!80}\horizonablationcell{70}{81}{76}{90}{96}{\textbf{93}} & \cellcolor{green2!80}\horizonablationcell{75}{84}{79}{90}{96}{\textbf{93}} & \cellcolor{green2!80}\horizonablationcell{81}{87}{\textbf{84}}{93}{97}{\textbf{95}} \\
        \midrule
        \scriptsize humanoidmaze-giant-navigate-singletask-task4-v0 & \cellcolor{green2!80}\horizonablationcell{90}{96}{93}{97}{100}{\textbf{98}} & \cellcolor{green2!80}\horizonablationcell{95}{98}{\textbf{97}}{98}{100}{\textbf{99}} & \cellcolor{green2!80}\horizonablationcell{96}{99}{\textbf{98}}{98}{100}{\textbf{99}} & \cellcolor{green2!80}\horizonablationcell{97}{99}{\textbf{98}}{98}{100}{\textbf{99}} \\
        \midrule
        \scriptsize humanoidmaze-giant-navigate-singletask-task5-v0 & \cellcolor{green2!80}\horizonablationcell{97}{100}{\textbf{99}}{98}{100}{\textbf{99}} & \cellcolor{green1!80}\horizonablationcell{95}{99}{\textbf{98}}{66}{100}{88} & \cellcolor{green2!80}\horizonablationcell{95}{98}{\textbf{97}}{98}{100}{\textbf{99}} & \cellcolor{green2!80}\horizonablationcell{92}{99}{\textbf{96}}{98}{100}{\textbf{99}} \\
        \midrule
        \midrule
        \scriptsize \textbf{average} & \cellcolor{green2!80}\horizonablationcell{83}{88}{86}{89}{96}{92} & \cellcolor{green2!80}\horizonablationcell{88}{94}{\textbf{92}}{88}{98}{\textbf{94}} & \cellcolor{green2!80}\horizonablationcell{90}{95}{\textbf{93}}{94}{98}{\textbf{96}} & \cellcolor{green2!80}\horizonablationcell{91}{96}{\textbf{94}}{96}{99}{\textbf{98}} \\
        \bottomrule
      \end{tabular}
      }
    \end{sc}
    \end{small}
  \end{center}
  \vskip -0.1in
\end{table}
\endgroup

\Cref{tab:h_ablation} presents the performance of NQA across five tasks from the OGBench~\citep{park2025ogbench} \texttt{humanoidmaze-giant-navigate} suite, where we observe that NQA's performance scales with the horizon length $H$. To the best of our knowledge, the prior state-of-the-art algorithm on OGBench \texttt{humanoidmaze-giant-navigate} with a 100M-sample dataset is Long-horizon Q-Learning (LQL)~\citep{abraham2026long}, achieving an average success rate of 76\% after 1M+1M offline-to-online training steps with $H=64$. NQA achieves a higher average success rate ($>90\%$) in fewer training steps (1M+0.5M steps) while operating over a significantly shorter horizon ($H \le 25$).

\subsection{Noise-conditioned Q-Chunking (NQC) for FAN and QAM-F}
\label{appendix:ablation_2}

We further apply \textcolor{green1}{\textbf{Noise-conditioned Q-Chunking (NQC)}} to FAN~\citep{lee2026fan} and QAM-F~\citep{li2026qam}, both of which learn straight flow policies. We compare each method with and without NQC on \texttt{humanoidmaze-medium-navigate-singletask-task1}, and include \textcolor{green1}{\textbf{Q-Adjoint Anchoring (QAA)}} versus \textcolor{green2}{\textbf{NQA}} as a reference.

\begin{figure}[h]
    \centering
    \vskip -0.05in
    % Trim format: trim={left bottom right top}
    \includegraphics[trim=10mm 2mm 5mm 5mm, clip, width=\textwidth]{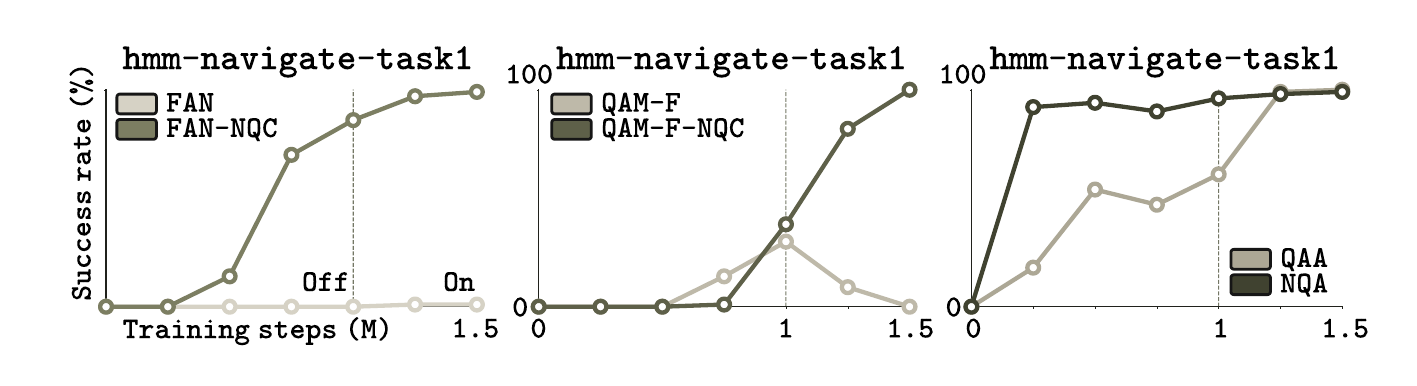}
    \vspace{-0.3in}
    \caption{\textbf{NQC with straight flow policy learning.} NQC improves the performance of all three.}
    \label{fig:ablation2_nqc}
    \vskip -0.05in
\end{figure}

Figure~\ref{fig:ablation2_nqc} shows that NQC improves all three policy learning methods. FAN and QAM-F exhibit substantially higher success rates when equipped with NQC, while \textcolor{green2}{\textbf{NQA}} improves the learning speed of QAA. These results suggest that the benefits of NQC extend beyond QAA and complement different objectives for learning straight flow policies.

\subsection{DQC vs. CGQ vs. NQA with increasing horizon length $H$}
\label{appendix:ablation_3}

We further compare Decoupled Q-Chunking (DQC)~\citep{li2026dqc}, Chunk Guided Q-Learning (CGQ)~\citep{song2026chunk} and \textcolor{green2}{\textbf{NQA}}, where all three detach value learning horizons with policy execution horizons. We use \texttt{humanoidmaze-giant-navigate-singletask} cases.

\begin{figure}[h]
    \centering
    \vskip -0.05in
    % Trim format: trim={left bottom right top}
    \includegraphics[trim=5mm 2mm 2mm 5mm, clip, width=\textwidth]{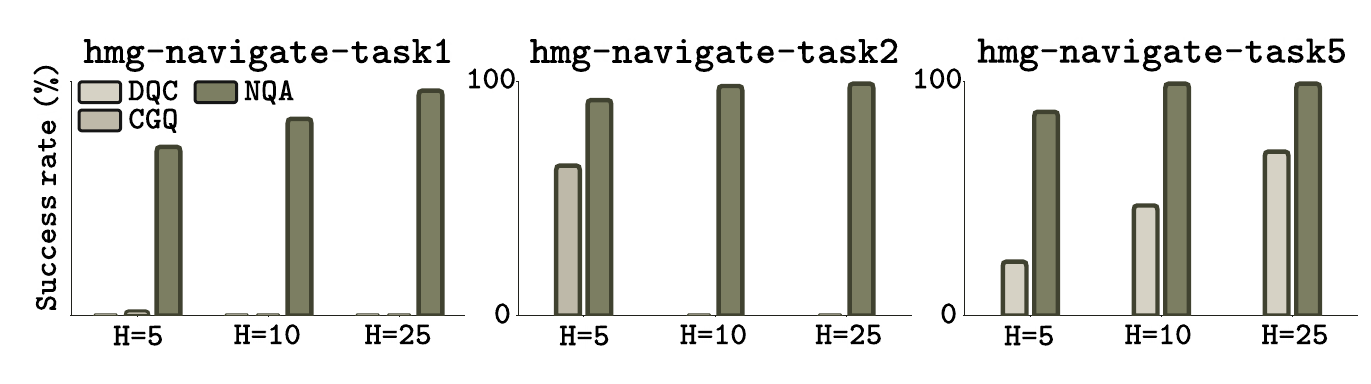}
    \vspace{-0.3in}
    \caption{\textbf{DQC vs. CGQ vs. NQC. on $H\in\{5,10,15\}$.} NQC scales the best with increasing $H$.}
    \label{fig:ablation3}
    \vskip -0.05in
\end{figure}

Figure~\ref{fig:ablation3} shows the results extracted using three random seeds. \textcolor{green2}{\textbf{NQA}} consistently outperforms DQC and CGQ across all three horizons. While increasing $H$ improves DQC on task 5, it provides little benefit on task 1 and degrades CGQ on task 2. \textcolor{green2}{\textbf{NQA}} maintains strong performance across all tasks with larger horizons.

\subsection{Sensitivity Analysis}

\subsubsection{$\alpha,\lambda$}
\label{appendix:alpha_lambda}

We further analyze the sensitivity of task success rates to our main hyperparameters, $\alpha$ and $\lambda$.

\begingroup
\newcommand{\sensitivitygridvalue}[3]{%
  \overset{\text{\footnotesize [#1,#2]}}{\text{\huge \makebox[1.8em][c]{#3}}}%
}
\newcommand{\sensitivitygridcell}[6]{%
  \smash{\scalebox{0.35}{$
    \sensitivitygridvalue{#1}{#2}{#3}
    \hspace{-0.40em}\raisebox{1.2ex}{\scalebox{1.5}[1.3]{$\to$}}\hspace{-0.40em}
    \sensitivitygridvalue{#4}{#5}{#6}
  $}}%
}

%%% Sensitivity on \alpha, \lambda
\vspace{-0.15in}
\begin{table}[h]
  \caption{\textbf{Sensitivity Analysis on $\alpha$ and $\lambda$.}
  Each cell shows 95\% confidence interval of offline $\to$ online success rate averaged over 4 seeds.
  Numbers are bolded within 95\% of the task's best value. Shading goes dark to light from 90\%, 70\% to 50\% of the task's best online value.}
  \label{tab:sensitivity}
  \begin{center}
    \begin{small}
    \begin{sc}
      \setlength{\tabcolsep}{3pt}
      \renewcommand{\arraystretch}{1.6}
      \noindent
      \begin{minipage}[t]{0.49\textwidth}
        \centering
        \scriptsize antmaze-giant-navigate-singletask-task1-v0\\[0.3em]
        \resizebox{\linewidth}{!}{%
      \begin{tabular}{c|ccccc}
        \toprule
        $\alpha \backslash \lambda$ & 0.1 & 0.3 & 1.0 & 3.0 & -1 \\
        \midrule
        0.3 & \sensitivitygridcell{0}{0}{0}{0}{0}{0} & \sensitivitygridcell{0}{0}{0}{6}{9}{7} & \cellcolor{green1!80}\sensitivitygridcell{3}{8}{\textbf{6}}{47}{77}{64} & \cellcolor{green2!80}\sensitivitygridcell{2}{12}{\textbf{6}}{81}{90}{\textbf{87}} & \cellcolor{green2!80}\sensitivitygridcell{0}{22}{\textbf{6}}{84}{96}{\textbf{88}} \\
        1.0 & \sensitivitygridcell{0}{0}{0}{0}{0}{0} & \sensitivitygridcell{0}{1}{0}{0}{1}{0} & \sensitivitygridcell{3}{6}{4}{21}{37}{30} & \cellcolor{green0!80}\sensitivitygridcell{3}{9}{\textbf{6}}{41}{53}{46} & \cellcolor{green0!80}\sensitivitygridcell{2}{6}{4}{35}{58}{44} \\
        3.0 & \sensitivitygridcell{0}{0}{0}{0}{0}{0} & \sensitivitygridcell{0}{0}{0}{0}{0}{0} & \sensitivitygridcell{0}{0}{0}{0}{2}{1} & \sensitivitygridcell{0}{1}{0}{0}{2}{1} & \sensitivitygridcell{0}{1}{0}{0}{3}{1} \\
        10 & \sensitivitygridcell{0}{0}{0}{0}{0}{0} & \sensitivitygridcell{0}{0}{0}{0}{0}{0} & \sensitivitygridcell{0}{0}{0}{0}{0}{0} & \sensitivitygridcell{0}{0}{0}{0}{0}{0} & \sensitivitygridcell{0}{0}{0}{0}{0}{0} \\
        30 & \sensitivitygridcell{0}{0}{0}{0}{0}{0} & \sensitivitygridcell{0}{0}{0}{0}{0}{0} & \sensitivitygridcell{0}{0}{0}{0}{0}{0} & \sensitivitygridcell{0}{0}{0}{0}{0}{0} & \sensitivitygridcell{0}{0}{0}{0}{0}{0} \\
        \bottomrule
      \end{tabular}
        }
      \end{minipage}
      \hfill
      \begin{minipage}[t]{0.49\textwidth}
        \centering
        \scriptsize humanoidmaze-large-navigate-singletask-task1-v0\\[0.3em]
        \resizebox{\linewidth}{!}{%
      \begin{tabular}{c|ccccc}
        \toprule
        $\alpha \backslash \lambda$ & 0.1 & 0.3 & 1.0 & 3.0 & -1 \\
        \midrule
        0.3 & \sensitivitygridcell{0}{1}{0}{0}{1}{0} & \cellcolor{green0!80}\sensitivitygridcell{28}{44}{33}{47}{59}{55} & \cellcolor{green2!80}\sensitivitygridcell{55}{86}{\textbf{68}}{91}{99}{\textbf{95}} & \cellcolor{green2!80}\sensitivitygridcell{0}{81}{51}{98}{100}{\textbf{99}} & \cellcolor{green0!80}\sensitivitygridcell{0}{55}{36}{0}{98}{64} \\
        1.0 & \sensitivitygridcell{0}{0}{0}{0}{1}{0} & \sensitivitygridcell{10}{15}{13}{24}{33}{29} & \cellcolor{green1!80}\sensitivitygridcell{57}{70}{64}{67}{85}{76} & \cellcolor{green1!80}\sensitivitygridcell{60}{78}{\textbf{69}}{80}{90}{85} & \cellcolor{green0!80}\sensitivitygridcell{0}{71}{45}{0}{85}{54} \\
        3.0 & \sensitivitygridcell{0}{0}{0}{0}{0}{0} & \sensitivitygridcell{0}{1}{0}{0}{1}{1} & \sensitivitygridcell{1}{5}{2}{5}{9}{7} & \sensitivitygridcell{8}{9}{8}{14}{15}{15} & \sensitivitygridcell{1}{8}{6}{0}{15}{10} \\
        10 & \sensitivitygridcell{0}{0}{0}{0}{0}{0} & \sensitivitygridcell{0}{0}{0}{0}{1}{0} & \sensitivitygridcell{0}{1}{0}{0}{0}{0} & \sensitivitygridcell{0}{0}{0}{0}{0}{0} & \sensitivitygridcell{0}{0}{0}{0}{0}{0} \\
        30 & \sensitivitygridcell{0}{0}{0}{0}{0}{0} & \sensitivitygridcell{0}{0}{0}{0}{1}{0} & \sensitivitygridcell{0}{0}{0}{0}{1}{0} & \sensitivitygridcell{0}{0}{0}{0}{0}{0} & \sensitivitygridcell{0}{0}{0}{0}{0}{0} \\
        \bottomrule
      \end{tabular}
        }
      \end{minipage}

      \vspace{0.5em}

      \begin{minipage}[t]{0.49\textwidth}
        \centering
        \scriptsize puzzle-4x4-play-singletask-task4-v0\\[0.3em]
        \resizebox{\linewidth}{!}{%
      \begin{tabular}{c|ccccc}
        \toprule
        $\alpha \backslash \lambda$ & 0.1 & 0.3 & 1.0 & 3.0 & -1 \\
        \midrule
        0.3 & \sensitivitygridcell{1}{1}{1}{0}{0}{0} & \cellcolor{green2!80}\sensitivitygridcell{9}{13}{11}{85}{97}{91} & \cellcolor{green2!80}\sensitivitygridcell{39}{49}{\textbf{43}}{92}{100}{\textbf{97}} & \cellcolor{green0!80}\sensitivitygridcell{0}{4}{2}{34}{97}{60} & \sensitivitygridcell{0}{0}{0}{0}{0}{0} \\
        1.0 & \sensitivitygridcell{0}{1}{1}{0}{0}{0} & \cellcolor{green2!80}\sensitivitygridcell{9}{14}{11}{92}{99}{\textbf{95}} & \cellcolor{green2!80}\sensitivitygridcell{15}{30}{23}{99}{100}{\textbf{99}} & \sensitivitygridcell{13}{39}{23}{2}{97}{47} & \sensitivitygridcell{0}{0}{0}{0}{0}{0} \\
        3.0 & \sensitivitygridcell{0}{2}{1}{0}{0}{0} & \cellcolor{green2!80}\sensitivitygridcell{11}{17}{14}{88}{95}{92} & \cellcolor{green2!80}\sensitivitygridcell{19}{32}{26}{100}{100}{\textbf{100}} & \cellcolor{green2!80}\sensitivitygridcell{15}{23}{18}{99}{100}{\textbf{100}} & \sensitivitygridcell{0}{32}{12}{0}{64}{21} \\
        10 & \sensitivitygridcell{0}{1}{0}{0}{0}{0} & \sensitivitygridcell{9}{14}{11}{1}{80}{31} & \cellcolor{green2!80}\sensitivitygridcell{20}{34}{28}{100}{100}{\textbf{100}} & \cellcolor{green2!80}\sensitivitygridcell{24}{29}{26}{99}{100}{\textbf{100}} & \cellcolor{green0!80}\sensitivitygridcell{15}{25}{20}{30}{100}{65} \\
        30 & \sensitivitygridcell{0}{1}{0}{0}{0}{0} & \sensitivitygridcell{4}{8}{6}{1}{3}{2} & \cellcolor{green1!80}\sensitivitygridcell{27}{30}{29}{83}{90}{88} & \cellcolor{green2!80}\sensitivitygridcell{19}{27}{24}{97}{100}{\textbf{98}} & \cellcolor{green0!80}\sensitivitygridcell{23}{25}{24}{39}{63}{51} \\
        \bottomrule
      \end{tabular}
        }
      \end{minipage}
      \hfill
      \begin{minipage}[t]{0.49\textwidth}
        \centering
        \scriptsize scene-play-singletask-task2-v0\\[0.3em]
        \resizebox{\linewidth}{!}{%
      \begin{tabular}{c|ccccc}
        \toprule
        $\alpha \backslash \lambda$ & 0.1 & 0.3 & 1.0 & 3.0 & -1 \\
        \midrule
        0.3 & \cellcolor{green0!80}\sensitivitygridcell{7}{12}{10}{50}{65}{57} & \cellcolor{green2!80}\sensitivitygridcell{68}{77}{71}{99}{100}{\textbf{100}} & \cellcolor{green2!80}\sensitivitygridcell{100}{100}{\textbf{100}}{99}{100}{\textbf{100}} & \cellcolor{green2!80}\sensitivitygridcell{54}{86}{67}{100}{100}{\textbf{100}} & \cellcolor{green2!80}\sensitivitygridcell{27}{32}{28}{99}{100}{\textbf{100}} \\
        1.0 & \sensitivitygridcell{7}{14}{10}{32}{55}{41} & \cellcolor{green2!80}\sensitivitygridcell{70}{81}{75}{99}{100}{\textbf{100}} & \cellcolor{green2!80}\sensitivitygridcell{100}{100}{\textbf{100}}{99}{100}{\textbf{100}} & \cellcolor{green2!80}\sensitivitygridcell{66}{99}{88}{99}{100}{\textbf{100}} & \cellcolor{green2!80}\sensitivitygridcell{47}{88}{71}{99}{100}{\textbf{100}} \\
        3.0 & \sensitivitygridcell{6}{12}{10}{33}{47}{41} & \cellcolor{green2!80}\sensitivitygridcell{58}{65}{62}{100}{100}{\textbf{100}} & \cellcolor{green2!80}\sensitivitygridcell{100}{100}{\textbf{100}}{99}{100}{\textbf{100}} & \cellcolor{green2!80}\sensitivitygridcell{100}{100}{\textbf{100}}{99}{100}{\textbf{100}} & \cellcolor{green2!80}\sensitivitygridcell{99}{100}{\textbf{100}}{100}{100}{\textbf{100}} \\
        10 & \sensitivitygridcell{6}{16}{11}{22}{45}{31} & \cellcolor{green2!80}\sensitivitygridcell{56}{70}{63}{98}{100}{\textbf{99}} & \cellcolor{green2!80}\sensitivitygridcell{99}{100}{\textbf{100}}{100}{100}{\textbf{100}} & \cellcolor{green2!80}\sensitivitygridcell{99}{100}{\textbf{100}}{99}{100}{\textbf{100}} & \cellcolor{green2!80}\sensitivitygridcell{100}{100}{\textbf{100}}{100}{100}{\textbf{100}} \\
        30 & \sensitivitygridcell{5}{8}{6}{18}{28}{23} & \cellcolor{green2!80}\sensitivitygridcell{38}{46}{42}{85}{95}{91} & \cellcolor{green2!80}\sensitivitygridcell{80}{98}{91}{99}{99}{\textbf{99}} & \cellcolor{green2!80}\sensitivitygridcell{90}{99}{\textbf{95}}{99}{100}{\textbf{100}} & \cellcolor{green2!80}\sensitivitygridcell{88}{100}{\textbf{96}}{100}{100}{\textbf{100}} \\
        \bottomrule
      \end{tabular}
        }
      \end{minipage}
    \end{sc}
    \end{small}
  \end{center}
  \vskip -0.1in
\end{table}
\endgroup

Table~\ref{tab:sensitivity} reports these results. A tight clipping bound ($\lambda=0.1$) degrades performance across all tasks, indicating that the policy requires sufficient flexibility to deviate from the offline behavior policy. Navigation tasks (\texttt{antmaze-giant}, \texttt{humanoidmaze-large}) require a small $\alpha$ ($\le 1.0$) and fail with larger values, whereas manipulation tasks (\texttt{puzzle-4x4}, \texttt{scene}) remain robust across nearly the entire $\alpha$ range. Notably, \texttt{puzzle-4x4} is the only case where removing the clipping bound entirely ($\lambda=-1$) harms performance, particularly when paired with a small $\alpha$. Overall, NQA degrades smoothly as $\alpha$ and $\lambda$ deviate from their optimal values, except when clipping is excessively restrictive.

\subsubsection{$\kappa$}
\label{appendix:kappa}

We also evaluate the impact of different $\kappa$ values on the final performance of \textcolor{green2}{\textbf{NQA}}.

\begingroup
\newcommand{\sensitivitykappavalue}[3]{%
  \overset{\text{\footnotesize [#1,#2]}}{\text{\huge \makebox[1.8em][c]{#3}}}%
}
\newcommand{\sensitivitykappacell}[6]{%
  \smash{\scalebox{0.35}{$
    \sensitivitykappavalue{#1}{#2}{#3}
    \hspace{-0.40em}\raisebox{1.2ex}{\scalebox{1.5}[1.3]{$\to$}}\hspace{-0.40em}
    \sensitivitykappavalue{#4}{#5}{#6}
  $}}%
}

%%% Sensitivity on \kappa
\vspace{-0.1in}
\begin{table}[h]
  \caption{\textbf{Sensitivity analysis on $\kappa$.}
  Each cell shows 95\% confidence interval of offline $\to$ online success rate.
  Numbers are bolded within 95\% of the task's best value. Shading goes dark to light from 90\%, 70\% to 50\% of the task's best online value.}
  \label{tab:kappa_sensitivity}
  \begin{center}
    \begin{small}
    \begin{sc}
      \setlength{\tabcolsep}{3pt}
      \renewcommand{\arraystretch}{1.3}
      \resizebox{\textwidth}{!}{%
      \begin{tabular}{c|ccccc}
        \toprule
        Task $\backslash$ $\kappa$ & \scriptsize 0.5 & \scriptsize 0.7 & \scriptsize 0.9 & \scriptsize 0.95 & \scriptsize 0.99 \\
        \midrule
        \scriptsize antmaze-giant-navigate-singletask-task1-v0 & \cellcolor{green1!80}\sensitivitykappacell{0}{8}{4}{70}{90}{83} & \cellcolor{green2!80}\sensitivitykappacell{0}{8}{3}{88}{98}{\textbf{93}} & \cellcolor{green2!80}\sensitivitykappacell{0}{11}{\textbf{6}}{84}{96}{88} & \cellcolor{green0!80}\sensitivitykappacell{0}{2}{1}{32}{88}{58} & \sensitivitykappacell{0}{0}{0}{0}{0}{0} \\
        \midrule
        \scriptsize humanoidmaze-large-navigate-singletask-task1-v0 & \cellcolor{green2!80}\sensitivitykappacell{80}{94}{\textbf{88}}{86}{94}{\textbf{90}} & \cellcolor{green2!80}\sensitivitykappacell{72}{88}{80}{90}{98}{\textbf{93}} & \cellcolor{green2!80}\sensitivitykappacell{60}{78}{69}{80}{90}{85} & \sensitivitykappacell{23}{74}{50}{0}{72}{19} & \sensitivitykappacell{14}{20}{17}{0}{6}{2} \\
        \midrule
        \scriptsize puzzle-4x4-play-singletask-task4-v0 & \cellcolor{green1!80}\sensitivitykappacell{20}{44}{\textbf{33}}{0}{100}{75} & \cellcolor{green2!80}\sensitivitykappacell{28}{36}{31}{100}{100}{\textbf{100}} & \cellcolor{green2!80}\sensitivitykappacell{20}{34}{28}{100}{100}{\textbf{100}} & \cellcolor{green2!80}\sensitivitykappacell{24}{42}{31}{96}{100}{\textbf{99}} & \cellcolor{green1!80}\sensitivitykappacell{16}{50}{30}{84}{92}{86} \\
        \midrule
        \scriptsize scene-play-singletask-task2-v0 & \cellcolor{green2!80}\sensitivitykappacell{96}{100}{\textbf{98}}{100}{100}{\textbf{100}} & \cellcolor{green2!80}\sensitivitykappacell{100}{100}{\textbf{100}}{100}{100}{\textbf{100}} & \cellcolor{green2!80}\sensitivitykappacell{88}{100}{\textbf{96}}{100}{100}{\textbf{100}} & \cellcolor{green2!80}\sensitivitykappacell{96}{100}{\textbf{98}}{88}{100}{\textbf{97}} & \cellcolor{green2!80}\sensitivitykappacell{80}{92}{87}{82}{100}{90} \\
        \bottomrule
      \end{tabular}
      }
    \end{sc}
    \end{small}
  \end{center}
  \vskip -0.1in
\end{table}
\endgroup

As reported in Table~\ref{tab:kappa_sensitivity}, NQA achieves optimal performance across all four tasks when $\kappa$ lies between $0.7$ and $0.9$. Setting $\kappa$ too high (e.g., $0.95$ or $0.99$) degrades performance, validating our choice of $\kappa=0.9$ as a reliable default.

\subsubsection{$n$}
\label{appendix:action_horizon}

We also evaluate the impact of different $n$ values on the final performance of \textcolor{green2}{\textbf{NQA}}.

% \sensitivityncell{offline lower}{offline upper}{offline mean}{online lower}{online upper}{online mean}
% Renders "mean [lower,upper] -> mean [lower,upper]" as a single stacked table cell.
% Wrap a mean in \textbf{...} to bold it.
% Requires \usepackage[table]{xcolor} for \cellcolor, and green0-green2
% color definitions (already used elsewhere in the paper, e.g. result.tex).
% Cell colors are used at 80% opacity via xcolor's "!80" blend-with-white syntax.
% Keep this table's formatting independent of other tables.
\begingroup
\newcommand{\sensitivitynvalue}[3]{%
  \overset{\text{\footnotesize [#1,#2]}}{\text{\huge \makebox[1.8em][c]{#3}}}%
}
\newcommand{\sensitivityncell}[6]{%
  \smash{\scalebox{0.35}{$
    \sensitivitynvalue{#1}{#2}{#3}
    \hspace{-0.40em}\raisebox{1.2ex}{\scalebox{1.5}[1.3]{$\to$}}\hspace{-0.40em}
    \sensitivitynvalue{#4}{#5}{#6}
  $}}%
}

%%% Sensitivity on n

\vspace{-0.1in}
\begin{table}[h]
  \caption{\textbf{Sensitivity analysis on the action horizon length $n$.}
  Each cell shows 95\% confidence interval of offline $\to$ online success rate.
  Numbers are bolded within 95\% of the task's best value. Shading goes dark to light from 90\%, 70\% to 50\% of the task's best online value.}
  \label{tab:n_sensitivity}
  \begin{center}
    \begin{small}
    \begin{sc}
      \setlength{\tabcolsep}{3pt}
      \renewcommand{\arraystretch}{1.3}
      \resizebox{\textwidth}{!}{%
      \begin{tabular}{c|ccccc}
        \toprule
        Task $\backslash$ $n$ & \scriptsize 1 & \scriptsize 2 & \scriptsize 3 & \scriptsize 4 & \scriptsize 5 \\
        \midrule
        \scriptsize antmaze-giant-navigate-singletask-task1-v0 & \cellcolor{green2!80}\sensitivityncell{0}{22}{\textbf{6}}{84}{96}{\textbf{88}} & \cellcolor{green1!80}\sensitivityncell{0}{1}{0}{43}{85}{64} & \sensitivityncell{0}{0}{0}{0}{55}{28} & \sensitivityncell{0}{0}{0}{18}{55}{37} & \sensitivityncell{0}{0}{0}{1}{25}{13} \\
        \midrule
        \scriptsize humanoidmaze-large-navigate-singletask-task1-v0 & \cellcolor{green2!80}\sensitivityncell{60}{78}{\textbf{69}}{80}{90}{\textbf{85}} & \cellcolor{green2!80}\sensitivityncell{51}{59}{55}{87}{89}{\textbf{88}} & \cellcolor{green0!80}\sensitivityncell{29}{39}{34}{56}{61}{58} & \sensitivityncell{3}{5}{4}{3}{8}{6} & \sensitivityncell{0}{0}{0}{0}{0}{0} \\
        \midrule
        \scriptsize puzzle-4x4-play-singletask-task4-v0 & \cellcolor{green0!80}\sensitivityncell{10}{14}{12}{41}{57}{50} & \cellcolor{green2!80}\sensitivityncell{29}{33}{31}{99}{100}{\textbf{99}} & \cellcolor{green2!80}\sensitivityncell{20}{34}{28}{100}{100}{\textbf{100}} & \cellcolor{green2!80}\sensitivityncell{29}{39}{\textbf{33}}{99}{100}{\textbf{100}} & \cellcolor{green2!80}\sensitivityncell{21}{27}{24}{100}{100}{\textbf{100}} \\
        \midrule
        \scriptsize scene-play-singletask-task2-v0 & \cellcolor{green0!80}\sensitivityncell{63}{88}{76}{43}{68}{55} & \cellcolor{green2!80}\sensitivityncell{90}{96}{93}{98}{100}{\textbf{99}} & \cellcolor{green2!80}\sensitivityncell{88}{100}{\textbf{96}}{100}{100}{\textbf{100}} & \cellcolor{green2!80}\sensitivityncell{98}{100}{\textbf{99}}{99}{100}{\textbf{100}} & \cellcolor{green2!80}\sensitivityncell{98}{100}{\textbf{99}}{100}{100}{\textbf{100}} \\
        \bottomrule
      \end{tabular}
      }
    \end{sc}
    \end{small}
  \end{center}
  \vskip -0.1in
\end{table}
\endgroup

As reported in Table~\ref{tab:n_sensitivity}, the optimal action horizon length $n$ is task-dependent: the navigation tasks (\texttt{antmaze-giant}, \texttt{humanoidmaze-large}) achieve their best performance at a short horizon ($n=1$) and degrade as $n$ grows, collapsing to near-zero success at $n=5$, whereas the manipulation tasks (\texttt{puzzle-4x4}, \texttt{scene}) perform poorly at $n=1$ and instead require $n \ge 2$. Setting $n$ to the wrong regime for a given task category substantially degrades performance, validating our choice of a short action horizon for navigation and a longer one for manipulation.

\newpage

\section{Experimental Details}
\label{appendix:experiments}

NQA is built on JAX~\citep{jax2018github}, following the code implementations of QAM~\citep{li2026qam} and FAN~\citep{lee2026fan}.

\subsection{Benchmark}

\textbf{OGBench.} OGBench~\citep{park2025ogbench} is a benchmark originally proposed for offline goal-conditioned RL algorithms. In addition to goal-conditioned tasks, it provides \texttt{singletask} variants for general offline RL, as well as online evaluation environments for general off-policy algorithms. These \texttt{singletask} environments use semi-sparse reward functions, where the transition reward equals the negative number of remaining subtasks at a given state. Locomotion tasks involve a single subtask, yielding rewards of $-1$ or $0$. Manipulation tasks comprise multiple subtasks, bounding rewards between $-n_{\text{subtask}}$ and $0$.

We evaluate on 65 state-based \texttt{singletask-v0} datasets from OGBench, focusing particularly on the benchmark's most challenging environments, such as \texttt{humanoidmaze-giant-navigate}, \texttt{cube-quadruple-play}, and \texttt{puzzle-4x6-play}. The 65 datasets consist of:

\begin{enumerate}
  \item \textbf{1M-sized State-based Datasets} (5 dataset variants per task):
  \begin{itemize}
    \item \texttt{antmaze-large-navigate}
    \item \texttt{antmaze-giant-navigate}
    \item \texttt{antsoccer-arena-navigate}
    \item \texttt{humanoidmaze-medium-navigate}
    \item \texttt{humanoidmaze-large-navigate}
    \item \texttt{cube-double-play}
    \item \texttt{cube-triple-play}
    \item \texttt{puzzle-4x4-play}
    \item \texttt{puzzle-4x5-play}
    \item \texttt{scene-play}
  \end{itemize}
  \item \textbf{100M-sized State-based Datasets} (5 dataset variants per task):
  \begin{itemize}
    \item \texttt{humanoidmaze-giant-navigate}
    \item \texttt{cube-quadruple-play}
    \item \texttt{puzzle-4x6-play}
  \end{itemize}
\end{enumerate}

For locomotion tasks, we target \texttt{navigate} datasets: \texttt{antmaze-\{large,giant\}} for quadrupedal maze navigation, \texttt{antsoccer-arena} for quadrupedal ball dribbling, and \texttt{humanoidmaze-\{medium,large,giant\}} for high-dimensional humanoid maze navigation.

For manipulation tasks, we use \texttt{play} datasets: \texttt{cube-\{double,triple,quadruple\}} for pick-and-place manipulation, \texttt{puzzle-\{4x4,4x5,4x6\}} for combinatorial generalization on ``Lights Out'' puzzles, and \texttt{scene} for long-horizon object interaction.

\newpage

\subsection{Baseline Methods}
We compare NQA against eight representative baselines, sweeping hyperparameters for each method over the ranges specified below. For each task domain, we tune hyperparameters on a single representative task and apply the best-performing configuration across all related tasks. Specifically, tuning on \texttt{task1} is applied to \texttt{cube-triple-play}, \texttt{cube-quadruple-play}, \texttt{puzzle-4x5-play}, and \texttt{puzzle-4x6-play}. All other task environments are tuned on their respective default tasks.

\textbf{IDQL.}
Implicit Diffusion Q-Learning (IDQL)~\citep{hansen2023idql} combines IQL~\citep{kostrikov2021iql} value learning with policy extraction from an expressive behavior diffusion model.
Following the prior work of \citeauthor{park2025fql}, we evaluate its flow counterpart, \textit{i.e.}, IFQL, which samples action candidates from a behavior-cloning flow and selects the highest-value action.
We use 10 flow steps and sweep the expectile $\kappa\in\{0.5,0.6,0.7,0.8,0.9,0.95\}$ and fix the number of candidates $N=32$.

\textbf{DSRL.}
Diffusion Steering via Reinforcement Learning (DSRL)~\citep{wagenmaker2025steering} performs RL in the latent noise space of a pretrained diffusion or flow policy, steering its outputs without backpropagating through the generative trajectory.
We use the flow variant with 10 flow steps and sweep the latent noise scale $\sigma_z\in\{0.1,0.2,0.4,0.5,0.6,0.8,1,1.2,1.4\}$.

\textbf{QAM.}
Q-learning with Adjoint Matching (QAM)~\citep{li2026qam} converts terminal critic gradients into step-wise policy objectives through adjoint matching, avoiding BPTT while retaining an expressive multi-step flow policy.
We use 10 integration steps and sweep the temperature coefficient $\tau\in\{0.1,0.3,1,3,10,30\}$.

\textbf{DQC.}
Decoupled Q-Chunking (DQC)~\citep{li2026dqc} decouples the critic and policy chunk horizons, allowing long-horizon value propagation with shorter policy execution horizons.
We fix the critic chunk horizon to $h=5$ and use the action chunk horizon $h_a=1$ for locomotion and $h_a=3$ for manipulation tasks.
We sweep the distillation expectile $\kappa_d\in\{0.5,0.7,0.8,0.9,0.95\}$ and the backup quantile $\kappa_b\in\{0.5,0.7,0.9,0.95\}$.

\textbf{ReBRAC.}
ReBRAC~\citep{tarasov2023rebrac} extends TD3+BC~\citep{fujimoto2021minimalist} with separate behavior-cloning regularization for the actor and critic.
We sweep the actor coefficient $\alpha_1\in\{0.003,0.01,0.03,0.1,0.3,1\}$ and set critic coefficient $\alpha_2=0$. We sweep the actor noise scale $\sigma_a\in\{0.0,0.1,0.2\}$.

\textbf{FQL.}
Flow Q-Learning (FQL)~\citep{park2025fql} trains a straight flow policy to maximize the critic while remaining close to actions generated by a behavior-cloning flow.
We use 10 flow steps for the behavior flow during training and sweep the behavior-regularization coefficient $\alpha\in\{0.3,1,3,10,30,100,300,1000\}$.

\textbf{CGQ.}
Chunk-Guided Q-Learning (CGQ)~\citep{song2026chunk} regularizes a fine-grained critic toward an action-chunked critic trained with multi-step TD backups.
We fix the critic chunk horizon to $h=5$ and use the action chunk horizon $h_a=1$ for locomotion and $h_a=3$ for manipulation tasks.
Following the original paper, we sweep $(\alpha,\alpha_{\mathrm{step}})\in\{100,300\}^2$, $\beta\in\{0.01,0.1,1\}$, and $\tau\in\{0.5,0.7,0.8,0.95\}$ for manipulation tasks, and for locomotion tasks, we sweep $\alpha\in\{30,100,300\}$, $\alpha_{\mathrm{step}}\in\{10,30\}$, $\beta\in\{0.01,0.1,0.5,1\}$, and $\tau\in\{0.5,0.6,0.7,0.8,0.95\}$.

\textbf{FAN.}
Flow-Anchored Noise-conditioned Q-Learning (FAN)~\citep{lee2026fan} combines a one-step flow-anchored policy with a noise-conditioned distributional critic that requires only a single noise sample per critic update.
We fix the expectile $\kappa=0.9$ and sweep $\alpha_1\in\{10,30,100,300\}$ and $\alpha_2\in\{0,0.1,0.3,1,3\}$.

\textbf{NQA.}
We sweep $\alpha\in\{0.3,1.0,3.0,10,30\}$ and $\lambda\in\{-1,1,3\}$, where $\lambda=-1$ indicates that there is no clipping bound for the adjoint term. We fix the expectile $\kappa=0.9$ for all tasks.

\textbf{QAM+DQC, QAM+NQC, QAA+DQC.}
In Ablation Study 2, we cross-evaluate the actor and critic components across QAM, DQC, and NQA. We sweep the temperature parameter $\tau(=\alpha) \in \{1.0, 3.0, 10, 30\}$ for QAM/QAA, the QAA clipping bound $\lambda \in \{1, 3\}$, and the DQC backup quantile $\kappa_b \in \{0.5, 0.7\}$. Meanwhile, we fix the DQC distillation expectile to $\kappa_d = 0.5$ and the NQC critic expectile to $\kappa = 0.9$. Specifically, we first determine the optimal hyperparameter combination for QAM, which yields $\tau = \alpha = 30$. Fixing this temperature, we subsequently sweep the remaining hyperparameter configurations for the other approaches.

\newpage

\subsection{Hyperparameters and Results}
\label{appendix:hyperparameters}

\begin{table}[h]
  \caption{\textbf{Hyperparameter configurations for NQA} shared across experiments.}
  \label{tab:nqa_hyperparams}
  \begin{center}
    \begin{tabular}{ll}
      \toprule
      Hyperparameter & Value \\
      \midrule
      Learning rate & 0.0003 \\
      Optimizer & Adam~\citep{kingma2014adam} \\
      Offline-to-Online Gradient steps (Offline) & 1000000 (1M) \\
      Offline-to-Online Gradient steps (Online) & 500000 (0.5M) \\
      Minibatch size & 256 \\
      MLP dimensions & $[512, 512, 512, 512]$ \\
      Nonlinearity & GELU~\citep{hendrycks2016gelu} \\
      Target network smoothing coefficient & 0.005 \\
      Critic chunk horizon $H$ & 5 \\
      Action chunk horizon $n$ & 1 (locomotion), 3 (manipulation) \\
      Expectile $\kappa$ & 0.9 \\
      Discount factor $\gamma$ & 0.995 (default), 0.999 (\texttt{humanoid}, 100M datasets) \\
      Flow time sampling distribution & Unif($[0, 1]$) \\
      Number of flow steps (adjoint backward, etc) & 10 \\
      Number of $Q_\phi$ ensembles & 2\\
      Number of $Z_\psi$ ensembles & 2\\
      Target value aggregation & mean \\
      Temperature coefficient $\alpha$ & Please refer to Table~\ref{tab:hyperparams_baselines} \\
      Adjoint clipping coefficient $\lambda$ & Please refer to Table~\ref{tab:hyperparams_baselines} \\
      \bottomrule
    \end{tabular}
  \end{center}
  \vskip -0.1in
\end{table}

\begin{table}[h]
  \caption{\textbf{Detailed hyperparameter configurations.} We adopt the search space used in prior work, and do not allow hyperparameter changes in offline-to-online conversions. The critic chunk horizon is 5 for all methods, and the action chunk horizons for DQC and CGQ follow Table~\ref{tab:nqa_hyperparams}. We use rejection sampling for multi-step flow methods, and fix the number of candidates to 32.}
  \label{tab:hyperparams_baselines}
  \begin{center}
    \begin{small}
    \begin{sc}
      \resizebox{\textwidth}{!}{%
        \begin{tabular}{l*{16}{c}}
          \toprule
          &
          \multicolumn{5}{c}{Multi-step Flow Inference}
          & \multicolumn{11}{c}{Single-step Flow Inference}
          \\
          \cmidrule(lr){2-6}
          \cmidrule(lr){7-17}

          &
          IDQL
          & DSRL
          & QAM
          & \multicolumn{2}{c}{DQC}
          & \multicolumn{2}{c}{ReBRAC}
          & FQL
          & \multicolumn{4}{c}{CGQ}
          & \multicolumn{2}{c}{FAN}
          & \multicolumn{2}{c}{NQA}
          \\
          \cmidrule(lr){2-2}
          \cmidrule(lr){3-3}
          \cmidrule(lr){4-4}
          \cmidrule(lr){5-6}
          \cmidrule(lr){7-8}
          \cmidrule(lr){9-9}
          \cmidrule(lr){10-13}
          \cmidrule(lr){14-15}
          \cmidrule(lr){16-17}

          Task
          & $\kappa$
          & $\sigma_z$
          & $\tau$
          & $\kappa_d$
          & $\kappa_b$
          & $\alpha$
          & $\sigma_a$
          & $\alpha$
          & $\alpha$
          & $\alpha_{\mathrm{step}}$
          & $\beta$
          & $\tau$
          & $\alpha_1$
          & $\alpha_2$
          & $\alpha$
          & $\lambda$
          \\
          \midrule

          antmaze-large-navigate
          & 0.9 & 0.8 & 1 & 0.5 & 0.5
          & 0.01 & 0
          & 3
          & 100 & 10 & 0.01 & 0.7
          & 10 & 0.1
          & 1 & 3 \\

          antmaze-giant-navigate
          & 0.8 & 1.2 & 3 & 0.5 & 0.5
          & 0.01 & 0.1 & 3
          & 300 & 10 & 0.01 & 0.8
          & 10 & 0.1
          & 0.3 & -1 \\

          antsoccer-arena-navigate
          & 0.9 & 0.8 & 10 & 0.5 & 0.5
          & 0.01 & 0
          & 3
          & 100 & 10 & 0.01 & 0.7
          & 10 & 0.1
          & 0.3 & 3 \\

          humanoidmaze-medium-navigate
          & 0.7 & 0.6 & 3 & 0.5 & 0.5
          & 0.01 & 0
          & 30
          & 100 & 10 & 0.5 & 0.8
          & 10 & 0.1
          & 1 & 3 \\

          humanoidmaze-large-navigate
          & 0.8 & 0.8 & 3 & 0.5 & 0.5
          & 0.01 & 0.1
          & 30
          & 100 & 10 & 0.5 & 0.8
          & 10 & 0.1
          & 1 & 3 \\

          humanoidmaze-giant-navigate-100M
          & 0.8 & 0.8 & 3 & 0.5 & 0.5
          & 0.01 & 0.1
          & 30
          & 100 & 10 & 0.5 & 0.8
          & 10 & 0.1
          & 1 & 3 \\

          cube-double-play
          & 0.9 & 1 & 1 & 0.8 & 0.5
          & 0.01 & 0
          & 300
          & 100 & 100 & 1 & 0.8
          & 100 & 0
          & 1 & 1 \\

          cube-triple-play
          & 0.95 & 1.4 & 3 & 0.8 & 0.5
          & 0.01 & 0.2
          & 30
          & 300 & 300 & 0.01 & 0.8
          & 100 & 0
          & 1 & 3 \\

          cube-quadruple-play-100M
          & 0.95 & 1.4 & 1 & 0.8 & 0.5
          & 0.01 & 0.2
          & 100
          & 300 & 300 & 0.01 & 0.95
          & 100 & 0
          & 1 & 1 \\

          puzzle-4x4-play
          & 0.9 & 0.5 & 10 & 0.5 & 0.9
          & 0.01 & 0.2
          & 300
          & 300 & 300 & 0.1 & 0.5
          & 100 & 3
          & 10 & 1 \\

          puzzle-4x5-play
          & 0.9 & 1 & 30 & 0.5 & 0.5
          & 0.01 & 0.2
          & 100
          & 300 & 300 & 0.1 & 0.7
          & 100 & 3
          & 3 & 3 \\

          puzzle-4x6-play-100M
          & 0.9 & 1 & 30 & 0.5 & 0.5
          & 0.01 & 0.2
          & 300
          & 300 & 300 & 0.1 & 0.5
          & 100 & 3
          & 10 & 1 \\

          scene-play
          & 0.9 & 0.4 & 1 & 0.5 & 0.5
          & 0.03 & 0
          & 300
          & 300 & 100 & 0.1 & 0.8
          & 100 & 0
          & 30 & -1 \\

          \bottomrule
        \end{tabular}
      }
    \end{sc}
    \end{small}
  \end{center}
  \vskip -0.1in
\end{table}

\begin{table}[h]
  \caption{\textbf{Hyperparameter configurations for Observation 1.}
  All variants use Q-chunking, where the critic backup horizon and policy execution horizon are both 5 for all cases. We fix $N=32$ for all variants, the number of action candidates used for rejection sampling. The remaining hyperparameters follow Table~\ref{tab:nqa_hyperparams} and are kept fixed throughout the offline-to-online transition. SDE variants retain the diffusion weighting of QAM, and ODE variants omit the diffusion weighting. We use 4 random seeds to plot \Cref{fig:obs1}.}
  \vspace{-0.1in}
  \label{tab:hyperparams_observation1}
  \begin{center}
    \begin{small}
    \begin{sc}
      \resizebox{\textwidth}{!}{%
        \begin{tabular}{lcccc}
          \toprule
          & \multicolumn{1}{c}{\normalfont\textit{(i) QAM-SDE-Endpoint}} & \multicolumn{1}{c}{\normalfont\textit{(ii) QAM-SDE-QGF}} & \multicolumn{1}{c}{\normalfont\textit{(iii) QAM-ODE-Endpoint}} & \multicolumn{1}{c}{\normalfont\textit{(iv) QAM-ODE-QGF}} \\
          \cmidrule(lr){2-2} \cmidrule(lr){3-3} \cmidrule(lr){4-4} \cmidrule(lr){5-5}
          Task & $\alpha$ & $\alpha$ & $\alpha$ & $\alpha$ \\
          \midrule

          antmaze-large-navigate (task 1) & 1 & 1 & 1 & 1 \\
          antsoccer-arena-navigate (task 4) & 10 & 10 & 10 & 10 \\
          cube-double-play (task 2) & 1 & 1 & 1 & 1 \\
          puzzle-4x4-play (task 4) & 10 & 10 & 10 & 10 \\
          \bottomrule
        \end{tabular}
      }
    \end{sc}
    \end{small}
  \end{center}
  \vspace{-0.2in}
\end{table}

\begin{table}[h]
  \caption{\textbf{Hyperparameter configurations for Observation 2.}
  All variants retain FQL's policy learning mechanism, and $n$ denotes the policy execution horizon. Hyperparameters are kept fixed throughout the offline-to-online transition. We use 4 random seeds to plot \Cref{fig:obs2}.}
  \vspace{-0.1in}
  \label{tab:hyperparams_observation2}
  \begin{center}
    \begin{small}
    \begin{sc}
      \resizebox{\textwidth}{!}{%
        \begin{tabular}{l*{15}{c}}
          \toprule
          & \multicolumn{2}{c}{\normalfont\textit{(i) FQL-TD(1)}} & \multicolumn{2}{c}{\normalfont\textit{(ii) FQL-TD(5)}} & \multicolumn{2}{c}{\normalfont\textit{(iii) FQL-QC(5)}} & \multicolumn{3}{c}{\normalfont\textit{(iv) NFQL-TD(1)}} & \multicolumn{3}{c}{\normalfont\textit{(v) NFQL-TD(5)}} & \multicolumn{3}{c}{\normalfont\textit{(vi) NFQL-QC(5)}} \\
          \cmidrule(lr){2-3} \cmidrule(lr){4-5} \cmidrule(lr){6-7} \cmidrule(lr){8-10} \cmidrule(lr){11-13} \cmidrule(lr){14-16}
          Task & $\alpha$ & $n$ & $\alpha$ & $n$ & $\alpha$ & $n$ & $\alpha$ & $\kappa$ & $n$ & $\alpha$ & $\kappa$ & $n$ & $\alpha$ & $\kappa$ & $n$ \\
          \midrule

          cube-double-play (task 2) & 300 & 1 & 300 & 1 & 300 & 5 & 300 & 0.9 & 1 & 300 & 0.9 & 1 & 300 & 0.9 & 5 \\
          puzzle-4x4-play (task 4) & 300 & 1 & 300 & 1 & 300 & 5 & 300 & 0.9 & 1 & 300 & 0.9 & 1 & 300 & 0.9 & 5 \\
          \bottomrule
        \end{tabular}
      }
    \end{sc}
    \end{small}
  \end{center}
  % \vspace{-0.1in}
\end{table}

\begin{table}[h]
  \caption{\textbf{Hyperparameter configurations for ablation study 2, \Cref{fig:ablation} \textit{(Right)}.}
  The remaining hyperparameters follow Table~\ref{tab:nqa_hyperparams} and are kept fixed throughout the offline-to-online transition. For a fair comparison, we first search for the best hyperparameter combination for QAM + DQC, and then apply similar parameter values to the other methods. We use 4 random seeds.}
  \label{tab:hyperparams_ablation2}
  \begin{center}
    \begin{small}
    \begin{sc}
      \resizebox{\textwidth}{!}{%
        \begin{tabular}{lcccccccccccccc}
          \toprule
          & \multicolumn{4}{c}{QAM + DQC} & \multicolumn{3}{c}{QAM + NQC} & \multicolumn{4}{c}{QAA + DQC} & \multicolumn{3}{c}{NQA (QAA + NQC)} \\
          \cmidrule(lr){2-5} \cmidrule(lr){6-8} \cmidrule(lr){9-12} \cmidrule(lr){13-15}
          Task & $\alpha$ & $\kappa_b$ & $\kappa_d$ & $N$ & $\alpha$ & $\kappa$ & $N$ & $\alpha$ & $\lambda$ & $\kappa_b$ & $\kappa_d$ & $\alpha$ & $\lambda$ & $\kappa$ \\
          \midrule

          % OGBench State Group
          puzzle-4x6-play (task1) & 30 & 0.7 & 0.5 & 32 & 30 & 0.9 & 32 & 30 & 3 & 0.7 & 0.5 & 30 & 3 & 0.9 \\
          \bottomrule
        \end{tabular}
      }
    \end{sc}
    \end{small}
  \end{center}
  \vskip -0.1in
\end{table}

\vspace{-0.2in}
\begin{table}[h]
  \caption{\textbf{Hyperparameter configurations for ablation study 2, \Cref{fig:ablation2_nqc}.}
  All methods use a policy execution horizon of 1.
  The critic action input and TD backup horizons are 1 for FAN, QAM-F, and QAA, and 5 for FAN-NQC, QAM-F-NQC, and NQA.
  The remaining hyperparameters follow Table~\ref{tab:nqa_hyperparams} and are kept fixed throughout the offline-to-online transition. We use 4 random seeds.}
  \label{tab:hyperparams_ablation2_nqc}
  \vspace{-0.1in}
  \begin{center}
    \begin{small}
    \begin{sc}
      \resizebox{\textwidth}{!}{%
        \begin{tabular}{l*{12}{c}}
          \toprule
          & \multicolumn{2}{c}{FAN} & \multicolumn{2}{c}{FAN-NQC} & \multicolumn{2}{c}{QAM-F} & \multicolumn{2}{c}{QAM-F-NQC} & \multicolumn{2}{c}{QAA} & \multicolumn{2}{c}{NQA} \\
          \cmidrule(lr){2-3} \cmidrule(lr){4-5} \cmidrule(lr){6-7} \cmidrule(lr){8-9} \cmidrule(lr){10-11} \cmidrule(lr){12-13}
          Task & $\alpha_1$ & $\alpha_2$ & $\alpha_1$ & $\alpha_2$ & $\alpha$ & $\alpha_{\mathrm{FQL}}$ & $\alpha$ & $\alpha_{\mathrm{FQL}}$ & $\alpha$ & $\lambda$ & $\alpha$ & $\lambda$ \\
          \midrule

          humanoidmaze-medium-navigate (task 1) & 10 & 0.1 & 10 & 0.1 & 1 & 30 & 1 & 30 & 1 & 3 & 1 & 3 \\
          \bottomrule
        \end{tabular}
      }
    \end{sc}
    \end{small}
  \end{center}
  \vskip -0.1in
\end{table}

\newpage

\begingroup
\newcommand{\fullresultvalue}[3]{%
  \overset{\text{\tiny [#1,#2]}}{\text{\huge \makebox[1.8em][c]{#3}}}%
}
\newcommand{\fullresultcell}[6]{%
  \smash{\scalebox{0.35}{$
    \fullresultvalue{#1}{#2}{#3}
    \hspace{-0.40em}\raisebox{1.2ex}{\scalebox{1.5}[1.3]{$\to$}}\hspace{-0.40em}
    \fullresultvalue{#4}{#5}{#6}
  $}}%
}

\begin{table*}[ht]
  \caption{\textbf{Full offline-to-online results} for Table~\ref{tab:main_result}. We evaluate across 8 random seeds using the hyperparameters specified in Tables~\ref{tab:nqa_hyperparams}--\ref{tab:hyperparams_baselines}. Bracketed bounds denote 95\% confidence intervals. Result numbers are bolded if they fall within 95\% of the best performance on each task, and are colored in green if both offline and online results are bolded except for zero success rates. The offline dataset size is 100M transitions for \texttt{humanoidmaze-giant-navigate}, \texttt{cube-quadruple-play}, and \texttt{puzzle-4x6-play}, while all other tasks use default dataset sizes.}
  \vspace{5pt}
  \label{tab:full_result}

  \centering
  \begin{small}
  \begin{sc}
  \renewcommand{\arraystretch}{0.82}
  \setlength{\tabcolsep}{3pt}

  \resizebox{\textwidth}{!}{%
    \begin{tabular}{llcccccccccc}
      \toprule
      & &
      \multicolumn{4}{c}{Multi-step Flow Inference} &
      \multicolumn{5}{c}{Single-step Flow Inference} \\
      \cmidrule(lr){3-6}
      \cmidrule(lr){7-11}

      Task Env & Task
      & \textcolor{green3}{\textbf{IDQL}}
      & \textcolor{green3}{\textbf{DSRL}}
      & \textcolor{green3}{\textbf{QAM}}
      & \textcolor{green3}{\textbf{DQC}}
      & \textcolor{green3}{\textbf{ReBRAC}}
      & \textcolor{green3}{\textbf{FQL}}
      & \textcolor{green3}{\textbf{CGQ}}
      & \textcolor{green3}{\textbf{FAN}}
      & \textbf{NQA} \\
      \midrule

            \multirow{5}{*}{antmaze-large}
        & task1 & \fullresultcell{0}{2}{1}{94}{96}{\textbf{95}} & \fullresultcell{4}{10}{7}{86}{90}{88} & \fullresultcell{6}{8}{7}{92}{98}{\textbf{95}} & \fullresultcell{4}{6}{5}{18}{36}{27} & \fullresultcell{84}{90}{\textbf{87}}{0}{90}{31} & \fullresultcell{0}{0}{0}{92}{100}{\textbf{97}} & \textcolor{green3}{\fullresultcell{88}{94}{\textbf{91}}{98}{100}{\textbf{99}}} & \fullresultcell{20}{22}{21}{88}{98}{92} &
        \textcolor{green3}{\fullresultcell{83}{91}{\textbf{87}}{92}{99}{\textbf{96}}} \\
        & task2 & \fullresultcell{0}{2}{1}{76}{88}{81} & \fullresultcell{0}{0}{0}{86}{92}{89} & \fullresultcell{0}{0}{0}{94}{96}{\textbf{95}} & \fullresultcell{0}{0}{0}{0}{2}{1} & \fullresultcell{66}{76}{71}{0}{0}{0} & \fullresultcell{0}{0}{0}{0}{78}{27} & \fullresultcell{0}{0}{0}{94}{98}{\textbf{97}} & \fullresultcell{0}{0}{0}{0}{90}{37} &
        \fullresultcell{78}{82}{\textbf{80}}{88}{95}{92} \\
        & task3 & \fullresultcell{10}{24}{15}{84}{98}{91} & \fullresultcell{0}{10}{4}{90}{100}{\textbf{95}} & \fullresultcell{6}{26}{15}{96}{98}{\textbf{97}} & \fullresultcell{2}{4}{3}{0}{2}{1} & \textcolor{green3}{\fullresultcell{84}{94}{\textbf{90}}{96}{100}{\textbf{99}}} & \fullresultcell{0}{0}{0}{36}{100}{79} & \fullresultcell{72}{90}{81}{100}{100}{\textbf{100}} & \fullresultcell{0}{0}{0}{94}{98}{\textbf{96}} &
        \textcolor{green3}{\fullresultcell{87}{93}{\textbf{90}}{94}{97}{\textbf{95}}} \\
        & task4 & \fullresultcell{0}{10}{7}{82}{86}{83} & \fullresultcell{0}{0}{0}{80}{84}{82} & \fullresultcell{0}{0}{0}{86}{92}{89} & \fullresultcell{4}{16}{9}{6}{32}{15} & \fullresultcell{80}{92}{\textbf{84}}{92}{96}{94} & \fullresultcell{0}{0}{0}{80}{86}{84} & \fullresultcell{4}{6}{5}{98}{100}{\textbf{99}} & \fullresultcell{0}{0}{0}{66}{82}{76} &
        \fullresultcell{83}{88}{\textbf{85}}{91}{97}{94} \\
        & task5 & \fullresultcell{2}{6}{5}{80}{86}{83} & \fullresultcell{18}{32}{25}{82}{88}{85} & \fullresultcell{10}{20}{15}{88}{90}{89} & \fullresultcell{20}{34}{26}{42}{56}{51} & \fullresultcell{0}{2}{1}{2}{92}{59} & \fullresultcell{0}{0}{0}{0}{78}{43} & \textcolor{green3}{\fullresultcell{92}{96}{\textbf{94}}{96}{100}{\textbf{98}}} & \fullresultcell{0}{0}{0}{74}{92}{83} &
        \textcolor{green3}{\fullresultcell{88}{92}{\textbf{90}}{92}{97}{\textbf{95}}} \\
      \midrule

            \multirow{5}{*}{antmaze-giant}
        & task1 & \fullresultcell{0}{0}{0}{0}{0}{0} & \fullresultcell{0}{0}{0}{0}{84}{33} & \fullresultcell{0}{0}{0}{84}{88}{87} & \fullresultcell{0}{0}{0}{0}{0}{0} & \fullresultcell{0}{14}{5}{46}{54}{51} & \fullresultcell{0}{0}{0}{0}{2}{1} & \fullresultcell{0}{0}{0}{88}{98}{\textbf{94}} & \fullresultcell{0}{0}{0}{0}{10}{3} &
        \fullresultcell{2}{12}{\textbf{6}}{86}{91}{88} \\
        & task2 & \fullresultcell{0}{6}{3}{20}{28}{23} & \fullresultcell{0}{0}{0}{52}{74}{61} & \fullresultcell{0}{0}{0}{76}{90}{83} & \fullresultcell{0}{0}{0}{0}{0}{0} & \fullresultcell{36}{40}{38}{86}{88}{\textbf{87}} & \fullresultcell{0}{0}{0}{0}{94}{39} & \fullresultcell{0}{0}{0}{82}{98}{\textbf{91}} & \fullresultcell{0}{0}{0}{80}{86}{82} &
        \textcolor{green3}{\fullresultcell{78}{84}{\textbf{82}}{83}{94}{\textbf{89}}} \\
        & task3 & \fullresultcell{0}{0}{0}{0}{0}{0} & \fullresultcell{0}{0}{0}{34}{42}{37} & \fullresultcell{0}{0}{0}{4}{62}{40} & \fullresultcell{0}{0}{0}{0}{0}{0} & \fullresultcell{10}{16}{14}{48}{62}{53} & \fullresultcell{0}{0}{0}{0}{68}{23} & \fullresultcell{0}{0}{0}{44}{48}{45} & \fullresultcell{0}{0}{0}{28}{48}{40} &
        \textcolor{green3}{\fullresultcell{39}{51}{\textbf{45}}{75}{80}{\textbf{77}}} \\
        & task4 & \fullresultcell{0}{0}{0}{0}{4}{1} & \fullresultcell{0}{0}{0}{64}{82}{72} & \fullresultcell{0}{0}{0}{68}{88}{\textbf{80}} & \fullresultcell{0}{0}{0}{0}{0}{0} & \fullresultcell{0}{2}{1}{14}{48}{27} & \fullresultcell{0}{0}{0}{0}{60}{31} & \fullresultcell{0}{0}{0}{64}{86}{77} & \fullresultcell{0}{0}{0}{0}{74}{35} &
        \textcolor{green3}{\fullresultcell{26}{53}{\textbf{40}}{58}{95}{\textbf{82}}} \\
        & task5 & \fullresultcell{0}{4}{1}{66}{70}{69} & \fullresultcell{0}{0}{0}{68}{86}{77} & \fullresultcell{0}{0}{0}{82}{90}{87} & \fullresultcell{0}{0}{0}{0}{0}{0} & \textcolor{green3}{\fullresultcell{72}{80}{\textbf{77}}{88}{100}{\textbf{94}}} & \fullresultcell{0}{0}{0}{26}{94}{67} & \fullresultcell{0}{0}{0}{94}{100}{\textbf{98}} & \fullresultcell{0}{0}{0}{0}{86}{57} &
        \fullresultcell{44}{63}{54}{89}{96}{93} \\
      \midrule

      \multirow{5}{*}{antsoccer-arena}
        & task1 & \fullresultcell{14}{18}{17}{26}{38}{31} & \fullresultcell{22}{40}{31}{60}{80}{70} & \fullresultcell{48}{62}{56}{86}{88}{87} & \fullresultcell{38}{48}{42}{0}{2}{1} & \fullresultcell{42}{56}{49}{16}{24}{20} & \fullresultcell{0}{0}{0}{2}{6}{4} & \fullresultcell{74}{76}{75}{94}{98}{\textbf{95}} & \fullresultcell{0}{0}{0}{60}{82}{69} &
        \textcolor{green3}{\fullresultcell{87}{93}{\textbf{90}}{95}{98}{\textbf{96}}} \\
        & task2 & \fullresultcell{0}{0}{0}{0}{8}{5} & \fullresultcell{18}{24}{22}{76}{84}{81} & \fullresultcell{44}{50}{47}{80}{94}{87} & \fullresultcell{0}{6}{3}{0}{0}{0} & \fullresultcell{14}{16}{15}{12}{26}{17} & \fullresultcell{0}{0}{0}{8}{18}{13} & \textcolor{green3}{\fullresultcell{86}{88}{\textbf{87}}{94}{100}{\textbf{97}}} & \fullresultcell{0}{0}{0}{82}{84}{83} &
        \textcolor{green3}{\fullresultcell{86}{92}{\textbf{89}}{96}{99}{\textbf{98}}} \\
        & task3 & \fullresultcell{6}{8}{7}{2}{6}{5} & \fullresultcell{2}{12}{8}{52}{60}{57} & \fullresultcell{30}{34}{33}{70}{84}{77} & \fullresultcell{6}{16}{11}{0}{2}{1} & \fullresultcell{38}{48}{43}{8}{26}{14} & \fullresultcell{0}{0}{0}{10}{14}{12} & \fullresultcell{40}{56}{49}{80}{86}{\textbf{83}} & \fullresultcell{0}{0}{0}{58}{66}{63} &
        \textcolor{green3}{\fullresultcell{52}{60}{\textbf{56}}{80}{88}{\textbf{84}}} \\
        & task4 & \fullresultcell{0}{0}{0}{0}{2}{1} & \fullresultcell{0}{2}{1}{46}{60}{51} & \fullresultcell{10}{20}{15}{38}{56}{45} & \fullresultcell{4}{10}{7}{0}{2}{1} & \fullresultcell{10}{30}{21}{0}{4}{2} & \fullresultcell{0}{0}{0}{0}{0}{0} & \fullresultcell{52}{56}{\textbf{54}}{66}{74}{69} & \fullresultcell{0}{0}{0}{42}{64}{56} &
        \textcolor{green3}{\fullresultcell{46}{58}{\textbf{52}}{72}{80}{\textbf{76}}} \\
        & task5 & \fullresultcell{0}{2}{1}{0}{0}{0} & \fullresultcell{2}{2}{2}{48}{56}{52} & \fullresultcell{16}{18}{17}{60}{68}{65} & \fullresultcell{0}{8}{3}{0}{0}{0} & \fullresultcell{16}{30}{21}{0}{10}{5} & \fullresultcell{0}{0}{0}{0}{12}{5} & \fullresultcell{34}{64}{\textbf{51}}{80}{86}{82} & \fullresultcell{0}{0}{0}{40}{64}{52} &
        \fullresultcell{20}{35}{27}{83}{90}{\textbf{87}} \\
      \midrule

            \multirow{5}{*}{humanoidmaze-medium}
        & task1 & \fullresultcell{14}{22}{17}{0}{6}{3} & \fullresultcell{36}{62}{47}{40}{66}{51} & \fullresultcell{2}{4}{3}{2}{14}{7} & \fullresultcell{46}{60}{53}{52}{54}{53} & \fullresultcell{26}{60}{43}{0}{0}{0} & \fullresultcell{0}{0}{0}{0}{0}{0} & \fullresultcell{0}{0}{0}{0}{0}{0} & \fullresultcell{0}{0}{0}{0}{0}{0} &
        \textcolor{green3}{\fullresultcell{95}{98}{\textbf{96}}{98}{100}{\textbf{99}}} \\
        & task2 & \fullresultcell{6}{26}{17}{2}{6}{5} & \fullresultcell{56}{70}{64}{58}{70}{63} & \fullresultcell{6}{18}{12}{8}{12}{10} & \fullresultcell{52}{60}{55}{4}{8}{6} & \fullresultcell{84}{94}{88}{0}{70}{23} & \fullresultcell{0}{0}{0}{40}{54}{46} & \textcolor{green3}{\fullresultcell{90}{98}{\textbf{94}}{94}{98}{\textbf{96}}} & \fullresultcell{0}{0}{0}{0}{4}{1} &
        \textcolor{green3}{\fullresultcell{97}{99}{\textbf{98}}{98}{100}{\textbf{100}}} \\
        & task3 & \fullresultcell{44}{52}{48}{10}{36}{24} & \fullresultcell{22}{38}{29}{62}{78}{71} & \fullresultcell{30}{46}{37}{84}{94}{88} & \fullresultcell{66}{86}{78}{2}{16}{9} & \fullresultcell{0}{14}{7}{0}{0}{0} & \fullresultcell{0}{0}{0}{0}{0}{0} & \fullresultcell{0}{0}{0}{0}{0}{0} & \fullresultcell{0}{0}{0}{0}{0}{0} &
        \textcolor{green3}{\fullresultcell{92}{99}{\textbf{96}}{98}{100}{\textbf{99}}} \\
        & task4 & \fullresultcell{2}{14}{9}{0}{4}{1} & \fullresultcell{0}{0}{0}{38}{54}{48} & \fullresultcell{0}{0}{0}{56}{60}{\textbf{58}} & \fullresultcell{0}{0}{0}{0}{0}{0} & \fullresultcell{4}{22}{15}{0}{0}{0} & \fullresultcell{0}{0}{0}{0}{0}{0} & \fullresultcell{0}{0}{0}{0}{0}{0} & \fullresultcell{0}{0}{0}{0}{0}{0} &
        \textcolor{green3}{\fullresultcell{58}{86}{\textbf{75}}{25}{87}{\textbf{61}}} \\
        & task5 & \fullresultcell{32}{54}{45}{32}{48}{39} & \fullresultcell{46}{66}{55}{66}{86}{75} & \fullresultcell{0}{0}{0}{0}{0}{0} & \fullresultcell{42}{58}{49}{2}{8}{5} & \fullresultcell{92}{98}{\textbf{95}}{74}{90}{83} & \fullresultcell{0}{8}{3}{84}{96}{89} & \textcolor{green3}{\fullresultcell{94}{98}{\textbf{96}}{98}{100}{\textbf{99}}} & \fullresultcell{0}{0}{0}{90}{94}{93} &
        \textcolor{green3}{\fullresultcell{97}{100}{\textbf{98}}{99}{100}{\textbf{100}}} \\
      \midrule

      \multirow{5}{*}{humanoidmaze-large}
        & task1 & \fullresultcell{0}{0}{0}{0}{0}{0} & \fullresultcell{0}{0}{0}{0}{26}{12} & \fullresultcell{0}{0}{0}{0}{0}{0} & \fullresultcell{4}{18}{10}{0}{2}{1} & \fullresultcell{0}{2}{1}{0}{0}{0} & \fullresultcell{0}{0}{0}{0}{0}{0} & \fullresultcell{0}{0}{0}{0}{0}{0} & \fullresultcell{0}{0}{0}{0}{0}{0} &
        \textcolor{green3}{\fullresultcell{64}{73}{\textbf{69}}{83}{87}{\textbf{85}}} \\
        & task2 & \fullresultcell{0}{0}{0}{0}{0}{0} & \fullresultcell{0}{0}{0}{0}{0}{0} & \fullresultcell{0}{0}{0}{0}{0}{0} & \fullresultcell{0}{0}{0}{0}{0}{0} & \fullresultcell{0}{0}{0}{0}{0}{0} & \fullresultcell{0}{0}{0}{0}{0}{0} & \fullresultcell{0}{0}{0}{0}{0}{0} & \fullresultcell{0}{0}{0}{0}{0}{0} &
        \textcolor{green3}{\fullresultcell{26}{35}{\textbf{30}}{47}{56}{\textbf{52}}} \\
        & task3 & \fullresultcell{0}{2}{1}{0}{0}{0} & \fullresultcell{0}{0}{0}{34}{66}{45} & \fullresultcell{0}{0}{0}{6}{8}{7} & \fullresultcell{6}{14}{10}{0}{0}{0} & \fullresultcell{8}{10}{9}{2}{10}{5} & \fullresultcell{0}{0}{0}{0}{0}{0} & \fullresultcell{0}{2}{1}{44}{88}{63} & \fullresultcell{0}{0}{0}{0}{0}{0} &
        \textcolor{green3}{\fullresultcell{82}{92}{\textbf{87}}{98}{100}{\textbf{99}}} \\
        & task4 & \fullresultcell{0}{0}{0}{0}{0}{0} & \fullresultcell{0}{0}{0}{0}{6}{2} & \fullresultcell{0}{0}{0}{0}{0}{0} & \fullresultcell{0}{4}{1}{0}{0}{0} & \fullresultcell{0}{0}{0}{0}{0}{0} & \fullresultcell{0}{0}{0}{0}{0}{0} & \fullresultcell{0}{0}{0}{0}{0}{0} & \fullresultcell{0}{0}{0}{0}{0}{0} &
        \textcolor{green3}{\fullresultcell{30}{69}{\textbf{51}}{56}{91}{\textbf{79}}} \\
        & task5 & \fullresultcell{0}{0}{0}{0}{0}{0} & \fullresultcell{0}{0}{0}{0}{4}{1} & \fullresultcell{0}{0}{0}{0}{0}{0} & \fullresultcell{4}{8}{7}{0}{8}{3} & \fullresultcell{0}{0}{0}{0}{0}{0} & \fullresultcell{0}{0}{0}{0}{0}{0} & \fullresultcell{0}{0}{0}{0}{0}{0} & \fullresultcell{0}{0}{0}{0}{0}{0} &
        \textcolor{green3}{\fullresultcell{26}{65}{\textbf{47}}{26}{83}{\textbf{57}}} \\
      \midrule

      \multirow{5}{*}{humanoidmaze-giant-100m}
        & task1 & \fullresultcell{0}{0}{0}{0}{0}{0} & \fullresultcell{0}{0}{0}{0}{0}{0} & \fullresultcell{0}{0}{0}{0}{0}{0} & \fullresultcell{0}{0}{0}{0}{0}{0} & \fullresultcell{0}{2}{1}{4}{8}{6} & \fullresultcell{0}{0}{0}{0}{0}{0} & \fullresultcell{0}{0}{0}{0}{4}{2} & \fullresultcell{0}{0}{0}{0}{0}{0} &
        \textcolor{green3}{\fullresultcell{12}{39}{\textbf{25}}{66}{78}{\textbf{72}}} \\
        & task2 & \fullresultcell{0}{2}{1}{0}{0}{0} & \fullresultcell{0}{0}{0}{0}{2}{1} & \fullresultcell{0}{0}{0}{0}{0}{0} & \fullresultcell{2}{4}{3}{0}{2}{1} & \fullresultcell{10}{36}{23}{34}{46}{41} & \fullresultcell{0}{0}{0}{0}{0}{0} & \fullresultcell{0}{0}{0}{36}{90}{64} & \fullresultcell{0}{0}{0}{0}{0}{0} &
        \textcolor{green3}{\fullresultcell{28}{44}{\textbf{35}}{88}{95}{\textbf{92}}} \\
        & task3 & \fullresultcell{0}{0}{0}{0}{0}{0} & \fullresultcell{0}{0}{0}{0}{0}{0} & \fullresultcell{0}{0}{0}{0}{0}{0} & \fullresultcell{0}{0}{0}{0}{0}{0} & \fullresultcell{0}{2}{1}{0}{0}{0} & \fullresultcell{0}{0}{0}{0}{0}{0} & \fullresultcell{0}{0}{0}{0}{0}{0} & \fullresultcell{0}{0}{0}{0}{0}{0} &
        \textcolor{green3}{\fullresultcell{28}{37}{\textbf{32}}{38}{56}{\textbf{46}}} \\
        & task4 & \fullresultcell{0}{2}{1}{0}{0}{0} & \fullresultcell{0}{0}{0}{0}{0}{0} & \fullresultcell{0}{0}{0}{0}{0}{0} & \fullresultcell{0}{0}{0}{0}{0}{0} & \fullresultcell{0}{0}{0}{0}{0}{0} & \fullresultcell{0}{0}{0}{0}{0}{0} & \fullresultcell{0}{0}{0}{0}{0}{0} & \fullresultcell{0}{0}{0}{0}{0}{0} &
        \textcolor{green3}{\fullresultcell{37}{60}{\textbf{49}}{19}{64}{\textbf{42}}} \\
        & task5 & \fullresultcell{44}{48}{46}{0}{0}{0} & \fullresultcell{0}{0}{0}{0}{2}{1} & \fullresultcell{0}{8}{5}{0}{0}{0} & \fullresultcell{56}{70}{61}{2}{42}{23} & \fullresultcell{0}{6}{3}{58}{82}{66} & \fullresultcell{0}{0}{0}{0}{0}{0} & \fullresultcell{0}{0}{0}{0}{0}{0} & \fullresultcell{0}{0}{0}{0}{0}{0} &
        \textcolor{green3}{\fullresultcell{70}{87}{\textbf{79}}{68}{97}{\textbf{87}}} \\
      \midrule

      \multirow{5}{*}{cube-double}
        & task1 & \fullresultcell{12}{22}{18}{98}{100}{\textbf{99}} & \textcolor{green3}{\fullresultcell{86}{92}{\textbf{89}}{100}{100}{\textbf{100}}} & \textcolor{green3}{\fullresultcell{90}{96}{\textbf{93}}{100}{100}{\textbf{100}}} & \fullresultcell{10}{32}{18}{98}{100}{\textbf{99}} & \fullresultcell{16}{22}{19}{96}{98}{\textbf{97}} & \fullresultcell{52}{68}{60}{98}{100}{\textbf{99}} & \fullresultcell{46}{76}{63}{98}{100}{\textbf{99}} & \fullresultcell{58}{86}{75}{98}{100}{\textbf{99}} &
        \fullresultcell{81}{91}{86}{99}{100}{\textbf{100}} \\
        & task2 & \fullresultcell{8}{14}{10}{52}{78}{67} & \textcolor{green3}{\fullresultcell{76}{80}{\textbf{78}}{96}{98}{\textbf{97}}} & \fullresultcell{48}{68}{58}{100}{100}{\textbf{100}} & \fullresultcell{10}{14}{13}{72}{86}{80} & \fullresultcell{2}{4}{3}{86}{94}{89} & \fullresultcell{36}{54}{45}{100}{100}{\textbf{100}} & \fullresultcell{38}{50}{45}{94}{100}{\textbf{97}} & \fullresultcell{20}{54}{40}{100}{100}{\textbf{100}} &
        \fullresultcell{61}{74}{68}{98}{100}{\textbf{99}} \\
        & task3 & \fullresultcell{12}{18}{15}{66}{88}{75} & \textcolor{green3}{\fullresultcell{80}{92}{\textbf{87}}{98}{100}{\textbf{99}}} & \fullresultcell{46}{64}{57}{100}{100}{\textbf{100}} & \fullresultcell{8}{12}{11}{84}{90}{87} & \fullresultcell{0}{0}{0}{72}{76}{75} & \fullresultcell{22}{34}{28}{100}{100}{\textbf{100}} & \fullresultcell{44}{54}{49}{90}{94}{93} & \fullresultcell{28}{38}{33}{100}{100}{\textbf{100}} &
        \fullresultcell{54}{76}{65}{98}{100}{\textbf{99}} \\
        & task4 & \fullresultcell{2}{4}{3}{4}{6}{5} & \fullresultcell{12}{32}{22}{90}{96}{92} & \fullresultcell{10}{32}{21}{94}{100}{\textbf{97}} & \fullresultcell{2}{4}{3}{0}{4}{1} & \fullresultcell{0}{0}{0}{14}{40}{28} & \fullresultcell{4}{8}{7}{78}{92}{86} & \fullresultcell{2}{2}{2}{34}{54}{47} & \fullresultcell{0}{6}{2}{98}{100}{\textbf{99}} &
        \fullresultcell{26}{36}{\textbf{31}}{92}{96}{94} \\
        & task5 & \fullresultcell{10}{16}{13}{74}{80}{77} & \fullresultcell{62}{72}{66}{96}{100}{\textbf{98}} & \textcolor{green3}{\fullresultcell{68}{86}{\textbf{77}}{100}{100}{\textbf{100}}} & \fullresultcell{0}{4}{2}{82}{86}{84} & \fullresultcell{0}{2}{1}{12}{30}{24} & \fullresultcell{18}{34}{28}{98}{100}{\textbf{99}} & \fullresultcell{38}{46}{41}{92}{96}{94} & \fullresultcell{54}{72}{60}{98}{100}{\textbf{99}} &
        \textcolor{green3}{\fullresultcell{70}{81}{\textbf{76}}{95}{99}{\textbf{97}}} \\
      \midrule

            \multirow{5}{*}{cube-triple}
        & task1 & \fullresultcell{0}{4}{2}{0}{2}{1} & \fullresultcell{10}{36}{21}{32}{48}{39} & \fullresultcell{4}{22}{12}{96}{100}{\textbf{98}} & \fullresultcell{0}{2}{1}{0}{0}{0} & \fullresultcell{8}{20}{13}{86}{96}{92} & \fullresultcell{0}{2}{1}{0}{0}{0} & \fullresultcell{16}{26}{20}{100}{100}{\textbf{100}} & \fullresultcell{16}{32}{22}{98}{100}{\textbf{99}} &
        \textcolor{green3}{\fullresultcell{20}{45}{\textbf{33}}{99}{100}{\textbf{100}}} \\
        & task2 & \fullresultcell{0}{0}{0}{0}{0}{0} & \fullresultcell{0}{0}{0}{0}{0}{0} & \fullresultcell{0}{2}{1}{0}{6}{3} & \fullresultcell{0}{0}{0}{0}{0}{0} & \fullresultcell{0}{0}{0}{0}{4}{1} & \fullresultcell{0}{0}{0}{0}{0}{0} & \fullresultcell{0}{2}{1}{54}{84}{71} & \fullresultcell{0}{4}{2}{96}{98}{\textbf{97}} &
        \fullresultcell{2}{5}{\textbf{4}}{77}{93}{85} \\
        & task3 & \fullresultcell{0}{0}{0}{0}{0}{0} & \fullresultcell{0}{4}{3}{0}{2}{1} & \fullresultcell{0}{6}{2}{50}{70}{60} & \fullresultcell{0}{0}{0}{0}{0}{0} & \fullresultcell{0}{0}{0}{0}{2}{1} & \fullresultcell{0}{0}{0}{0}{0}{0} & \fullresultcell{0}{2}{1}{50}{58}{55} & \fullresultcell{0}{10}{4}{94}{98}{\textbf{96}} &
        \fullresultcell{5}{12}{\textbf{8}}{79}{85}{82} \\
        & task4 & \fullresultcell{0}{0}{0}{0}{0}{0} & \fullresultcell{0}{0}{0}{0}{2}{1} & \fullresultcell{0}{0}{0}{0}{8}{3} & \fullresultcell{0}{0}{0}{0}{0}{0} & \fullresultcell{0}{0}{0}{0}{0}{0} & \fullresultcell{0}{0}{0}{0}{2}{1} & \fullresultcell{0}{0}{0}{2}{8}{4} & \fullresultcell{0}{2}{1}{94}{96}{\textbf{95}} &
        \fullresultcell{1}{4}{\textbf{3}}{76}{88}{82} \\
        & task5 & \fullresultcell{0}{0}{0}{0}{0}{0} & \fullresultcell{0}{0}{0}{0}{0}{0} & \fullresultcell{0}{0}{0}{0}{0}{0} & \fullresultcell{0}{0}{0}{0}{0}{0} & \fullresultcell{0}{0}{0}{0}{0}{0} & \fullresultcell{0}{0}{0}{0}{0}{0} & \fullresultcell{0}{0}{0}{0}{4}{1} & \fullresultcell{0}{0}{0}{54}{68}{59} &
        \textcolor{green3}{\fullresultcell{0}{2}{\textbf{1}}{66}{80}{\textbf{72}}} \\
      \midrule

      \multirow{5}{*}{cube-quadruple-100m}
        & task1 & \textcolor{green3}{\fullresultcell{18}{58}{\textbf{35}}{96}{100}{\textbf{99}}} & \fullresultcell{8}{38}{21}{100}{100}{\textbf{100}} & \fullresultcell{12}{34}{21}{100}{100}{\textbf{100}} & \fullresultcell{0}{4}{3}{0}{0}{0} & \fullresultcell{4}{24}{11}{100}{100}{\textbf{100}} & \fullresultcell{0}{58}{29}{100}{100}{\textbf{100}} & \fullresultcell{0}{6}{2}{100}{100}{\textbf{100}} & \fullresultcell{0}{0}{0}{98}{100}{\textbf{99}} &
        \fullresultcell{18}{41}{30}{88}{100}{\textbf{95}} \\
        & task2 & \fullresultcell{2}{4}{3}{72}{94}{81} & \fullresultcell{0}{4}{2}{100}{100}{\textbf{100}} & \fullresultcell{0}{0}{0}{98}{100}{\textbf{99}} & \fullresultcell{0}{0}{0}{0}{0}{0} & \fullresultcell{0}{2}{1}{98}{100}{\textbf{99}} & \fullresultcell{0}{0}{0}{94}{98}{\textbf{95}} & \fullresultcell{0}{0}{0}{0}{74}{25} & \fullresultcell{0}{0}{0}{86}{94}{89} &
        \fullresultcell{2}{8}{\textbf{5}}{82}{93}{88} \\
        & task3 & \fullresultcell{4}{8}{6}{62}{76}{69} & \fullresultcell{0}{2}{1}{88}{94}{\textbf{91}} & \fullresultcell{0}{0}{0}{86}{98}{\textbf{92}} & \fullresultcell{0}{0}{0}{0}{0}{0} & \fullresultcell{0}{0}{0}{8}{44}{25} & \fullresultcell{0}{0}{0}{0}{4}{1} & \fullresultcell{0}{0}{0}{14}{30}{21} & \fullresultcell{0}{0}{0}{74}{92}{85} &
        \fullresultcell{4}{9}{\textbf{7}}{71}{83}{77} \\
        & task4 & \fullresultcell{0}{0}{\textbf{0}}{20}{46}{33} & \fullresultcell{0}{0}{\textbf{0}}{94}{100}{\textbf{98}} & \fullresultcell{0}{0}{\textbf{0}}{92}{96}{\textbf{94}} & \fullresultcell{0}{0}{\textbf{0}}{0}{0}{0} & \fullresultcell{0}{0}{\textbf{0}}{6}{54}{27} & \fullresultcell{0}{0}{\textbf{0}}{0}{2}{1} & \fullresultcell{0}{0}{\textbf{0}}{0}{0}{0} & \fullresultcell{0}{0}{\textbf{0}}{36}{72}{54} &
        \fullresultcell{0}{0}{\textbf{0}}{69}{82}{75} \\
        & task5 & \fullresultcell{0}{0}{\textbf{0}}{0}{0}{0} & \fullresultcell{0}{0}{\textbf{0}}{0}{8}{5} & \fullresultcell{0}{0}{\textbf{0}}{0}{0}{0} & \fullresultcell{0}{0}{\textbf{0}}{0}{0}{0} & \fullresultcell{0}{0}{\textbf{0}}{0}{0}{0} & \fullresultcell{0}{0}{\textbf{0}}{0}{0}{0} & \fullresultcell{0}{0}{\textbf{0}}{0}{0}{0} & \fullresultcell{0}{0}{\textbf{0}}{0}{0}{0} &
        \fullresultcell{0}{0}{\textbf{0}}{3}{28}{\textbf{14}} \\
      \midrule

      \multirow{5}{*}{scene}
        & task1 & \fullresultcell{56}{66}{63}{0}{8}{3} & \textcolor{green3}{\fullresultcell{100}{100}{\textbf{100}}{100}{100}{\textbf{100}}} & \textcolor{green3}{\fullresultcell{100}{100}{\textbf{100}}{100}{100}{\textbf{100}}} & \textcolor{green3}{\fullresultcell{98}{100}{\textbf{99}}{100}{100}{\textbf{100}}} & \fullresultcell{82}{100}{91}{100}{100}{\textbf{100}} & \textcolor{green3}{\fullresultcell{100}{100}{\textbf{100}}{100}{100}{\textbf{100}}} & \fullresultcell{76}{86}{81}{100}{100}{\textbf{100}} & \textcolor{green3}{\fullresultcell{99}{100}{\textbf{100}}{100}{100}{\textbf{100}}} &
        \textcolor{green3}{\fullresultcell{100}{100}{\textbf{100}}{100}{100}{\textbf{100}}} \\
        & task2 & \fullresultcell{0}{2}{1}{0}{2}{1} & \textcolor{green3}{\fullresultcell{100}{100}{\textbf{100}}{100}{100}{\textbf{100}}} & \textcolor{green3}{\fullresultcell{100}{100}{\textbf{100}}{100}{100}{\textbf{100}}} & \fullresultcell{0}{0}{0}{0}{0}{0} & \fullresultcell{76}{92}{83}{100}{100}{\textbf{100}} & \textcolor{green3}{\fullresultcell{96}{99}{\textbf{98}}{100}{100}{\textbf{100}}} & \fullresultcell{80}{96}{90}{100}{100}{\textbf{100}} & \textcolor{green3}{\fullresultcell{93}{98}{\textbf{96}}{100}{100}{\textbf{100}}} &
        \textcolor{green3}{\fullresultcell{93}{99}{\textbf{96}}{100}{100}{\textbf{100}}} \\
        & task3 & \fullresultcell{4}{8}{6}{2}{8}{5} & \textcolor{green3}{\fullresultcell{98}{100}{\textbf{99}}{100}{100}{\textbf{100}}} & \fullresultcell{76}{80}{78}{98}{100}{\textbf{99}} & \fullresultcell{80}{96}{89}{94}{98}{\textbf{95}} & \fullresultcell{0}{8}{3}{92}{98}{\textbf{95}} & \fullresultcell{54}{70}{61}{100}{100}{\textbf{100}} & \fullresultcell{0}{0}{0}{98}{100}{\textbf{99}} & \fullresultcell{43}{78}{61}{99}{100}{\textbf{100}} &
        \textcolor{green3}{\fullresultcell{92}{98}{\textbf{95}}{98}{100}{\textbf{99}}} \\
        & task4 & \fullresultcell{0}{0}{0}{0}{2}{1} & \textcolor{green3}{\fullresultcell{100}{100}{\textbf{100}}{100}{100}{\textbf{100}}} & \fullresultcell{0}{0}{0}{98}{100}{\textbf{99}} & \fullresultcell{30}{38}{35}{60}{66}{63} & \fullresultcell{0}{6}{2}{0}{0}{0} & \fullresultcell{0}{4}{1}{30}{92}{64} & \fullresultcell{0}{0}{0}{92}{92}{92} & \fullresultcell{0}{0}{0}{2}{94}{62} &
        \textcolor{green3}{\fullresultcell{95}{98}{\textbf{97}}{98}{100}{\textbf{99}}} \\
        & task5 & \fullresultcell{0}{0}{0}{0}{0}{0} & \textcolor{green3}{\fullresultcell{92}{96}{\textbf{94}}{98}{100}{\textbf{99}}} & \fullresultcell{0}{0}{0}{0}{4}{1} & \fullresultcell{0}{2}{1}{0}{4}{1} & \fullresultcell{2}{6}{4}{0}{0}{0} & \fullresultcell{0}{0}{0}{0}{0}{0} & \fullresultcell{0}{0}{0}{0}{0}{0} & \fullresultcell{0}{0}{0}{0}{0}{0} &
        \fullresultcell{86}{93}{\textbf{90}}{87}{99}{94} \\
      \midrule

      \multirow{5}{*}{puzzle-4x4}
        & task1 & \fullresultcell{24}{34}{29}{100}{100}{\textbf{100}} & \fullresultcell{54}{68}{61}{100}{100}{\textbf{100}} & \textcolor{green3}{\fullresultcell{62}{78}{\textbf{70}}{100}{100}{\textbf{100}}} & \fullresultcell{34}{42}{39}{100}{100}{\textbf{100}} & \fullresultcell{9}{19}{14}{98}{100}{\textbf{99}} & \fullresultcell{11}{30}{20}{33}{99}{66} & \fullresultcell{32}{50}{43}{100}{100}{\textbf{100}} & \fullresultcell{48}{63}{55}{99}{100}{\textbf{100}} &
        \fullresultcell{61}{72}{66}{99}{100}{\textbf{100}} \\
        & task2 & \fullresultcell{10}{16}{13}{99}{100}{\textbf{100}} & \fullresultcell{1}{4}{3}{33}{100}{67} & \fullresultcell{16}{25}{20}{100}{100}{\textbf{100}} & \fullresultcell{10}{19}{15}{100}{100}{\textbf{100}} & \fullresultcell{0}{1}{1}{0}{32}{13} & \fullresultcell{0}{0}{0}{0}{0}{0} & \fullresultcell{0}{1}{0}{33}{100}{67} & \fullresultcell{0}{0}{0}{0}{0}{0} &
        \textcolor{green3}{\fullresultcell{26}{36}{\textbf{31}}{98}{100}{\textbf{99}}} \\
        & task3 & \fullresultcell{15}{24}{20}{22}{84}{53} & \fullresultcell{36}{65}{50}{100}{100}{\textbf{100}} & \textcolor{green3}{\fullresultcell{68}{79}{\textbf{74}}{100}{100}{\textbf{100}}} & \fullresultcell{24}{34}{29}{100}{100}{\textbf{100}} & \fullresultcell{3}{7}{4}{97}{100}{\textbf{99}} & \fullresultcell{1}{4}{2}{33}{100}{67} & \fullresultcell{17}{35}{26}{100}{100}{\textbf{100}} & \fullresultcell{33}{74}{54}{33}{100}{67} &
        \fullresultcell{45}{55}{50}{100}{100}{\textbf{100}} \\
        & task4 & \fullresultcell{9}{13}{11}{0}{0}{0} & \fullresultcell{7}{14}{11}{98}{100}{\textbf{99}} & \textcolor{green3}{\fullresultcell{28}{34}{\textbf{31}}{100}{100}{\textbf{100}}} & \fullresultcell{16}{20}{17}{52}{100}{80} & \fullresultcell{0}{2}{1}{33}{99}{66} & \fullresultcell{0}{2}{1}{0}{0}{0} & \fullresultcell{6}{12}{8}{33}{100}{67} & \fullresultcell{1}{40}{20}{33}{100}{67} &
        \fullresultcell{25}{31}{28}{100}{100}{\textbf{100}} \\
        & task5 & \fullresultcell{6}{11}{9}{0}{1}{0} & \fullresultcell{3}{14}{7}{0}{0}{0} & \fullresultcell{12}{21}{16}{100}{100}{\textbf{100}} & \fullresultcell{6}{13}{10}{100}{100}{\textbf{100}} & \fullresultcell{0}{0}{0}{0}{0}{0} & \fullresultcell{0}{0}{0}{0}{0}{0} & \fullresultcell{0}{1}{0}{0}{0}{0} & \fullresultcell{0}{0}{0}{0}{0}{0} &
        \textcolor{green3}{\fullresultcell{25}{38}{\textbf{31}}{99}{100}{\textbf{100}}} \\
      \midrule

      \multirow{5}{*}{puzzle-4x5}
        & task1 & \fullresultcell{39}{54}{47}{94}{99}{\textbf{97}} & \textcolor{green3}{\fullresultcell{93}{98}{\textbf{96}}{100}{100}{\textbf{100}}} & \fullresultcell{84}{90}{87}{100}{100}{\textbf{100}} & \textcolor{green3}{\fullresultcell{92}{98}{\textbf{95}}{100}{100}{\textbf{100}}} & \fullresultcell{72}{85}{78}{99}{100}{\textbf{100}} & \fullresultcell{52}{70}{61}{100}{100}{\textbf{100}} & \fullresultcell{48}{85}{66}{100}{100}{\textbf{100}} & \fullresultcell{62}{95}{79}{99}{100}{\textbf{100}} &
        \textcolor{green3}{\fullresultcell{100}{100}{\textbf{100}}{100}{100}{\textbf{100}}} \\
        & task2 & \fullresultcell{0}{0}{\textbf{0}}{0}{0}{\textbf{0}} & \fullresultcell{0}{0}{\textbf{0}}{0}{0}{\textbf{0}} & \fullresultcell{0}{0}{\textbf{0}}{0}{0}{\textbf{0}} & \fullresultcell{0}{0}{\textbf{0}}{0}{0}{\textbf{0}} & \fullresultcell{0}{0}{\textbf{0}}{0}{0}{\textbf{0}} & \fullresultcell{0}{0}{\textbf{0}}{0}{0}{\textbf{0}} & \fullresultcell{0}{0}{\textbf{0}}{0}{0}{\textbf{0}} & \fullresultcell{0}{0}{\textbf{0}}{0}{0}{\textbf{0}} &
        \fullresultcell{0}{0}{\textbf{0}}{0}{0}{\textbf{0}} \\
        & task3 & \fullresultcell{0}{0}{\textbf{0}}{0}{0}{\textbf{0}} & \fullresultcell{0}{0}{\textbf{0}}{0}{0}{\textbf{0}} & \fullresultcell{0}{0}{\textbf{0}}{0}{0}{\textbf{0}} & \fullresultcell{0}{0}{\textbf{0}}{0}{0}{\textbf{0}} & \fullresultcell{0}{0}{\textbf{0}}{0}{0}{\textbf{0}} & \fullresultcell{0}{0}{\textbf{0}}{0}{0}{\textbf{0}} & \fullresultcell{0}{0}{\textbf{0}}{0}{0}{\textbf{0}} & \fullresultcell{0}{0}{\textbf{0}}{0}{0}{\textbf{0}} &
        \fullresultcell{0}{0}{\textbf{0}}{0}{0}{\textbf{0}} \\
        & task4 & \fullresultcell{0}{0}{\textbf{0}}{0}{0}{\textbf{0}} & \fullresultcell{0}{0}{\textbf{0}}{0}{0}{\textbf{0}} & \fullresultcell{0}{0}{\textbf{0}}{0}{0}{\textbf{0}} & \fullresultcell{0}{0}{\textbf{0}}{0}{0}{\textbf{0}} & \fullresultcell{0}{0}{\textbf{0}}{0}{0}{\textbf{0}} & \fullresultcell{0}{0}{\textbf{0}}{0}{0}{\textbf{0}} & \fullresultcell{0}{0}{\textbf{0}}{0}{0}{\textbf{0}} & \fullresultcell{0}{0}{\textbf{0}}{0}{0}{\textbf{0}} &
        \fullresultcell{0}{0}{\textbf{0}}{0}{0}{\textbf{0}} \\
        & task5 & \fullresultcell{0}{0}{\textbf{0}}{0}{0}{\textbf{0}} & \fullresultcell{0}{0}{\textbf{0}}{0}{0}{\textbf{0}} & \fullresultcell{0}{0}{\textbf{0}}{0}{0}{\textbf{0}} & \fullresultcell{0}{0}{\textbf{0}}{0}{0}{\textbf{0}} & \fullresultcell{0}{0}{\textbf{0}}{0}{0}{\textbf{0}} & \fullresultcell{0}{0}{\textbf{0}}{0}{0}{\textbf{0}} & \fullresultcell{0}{0}{\textbf{0}}{0}{0}{\textbf{0}} & \fullresultcell{0}{0}{\textbf{0}}{0}{0}{\textbf{0}} &
        \fullresultcell{0}{0}{\textbf{0}}{0}{0}{\textbf{0}} \\
      \midrule

      \multirow{5}{*}{puzzle-4x6-100m}
        & task1 & \fullresultcell{6}{48}{23}{100}{100}{\textbf{100}} & \textcolor{green3}{\fullresultcell{96}{98}{\textbf{97}}{100}{100}{\textbf{100}}} & \fullresultcell{44}{52}{49}{100}{100}{\textbf{100}} & \fullresultcell{20}{50}{35}{100}{100}{\textbf{100}} & \fullresultcell{0}{32}{11}{100}{100}{\textbf{100}} & \fullresultcell{42}{88}{67}{100}{100}{\textbf{100}} & \fullresultcell{0}{0}{0}{100}{100}{\textbf{100}} & \fullresultcell{0}{70}{23}{100}{100}{\textbf{100}} & \fullresultcell{29}{52}{42}{92}{100}{\textbf{97}} \\
        & task2 & \fullresultcell{0}{0}{0}{0}{0}{\textbf{0}} & \fullresultcell{0}{0}{0}{0}{0}{\textbf{0}} & \fullresultcell{0}{0}{0}{0}{0}{\textbf{0}} & \fullresultcell{0}{2}{\textbf{1}}{0}{0}{\textbf{0}} & \fullresultcell{0}{0}{0}{0}{0}{\textbf{0}} & \fullresultcell{0}{0}{0}{0}{0}{\textbf{0}} & \fullresultcell{0}{0}{0}{0}{0}{\textbf{0}} & \fullresultcell{0}{0}{0}{0}{0}{\textbf{0}} & \fullresultcell{0}{2}{\textbf{1}}{0}{0}{\textbf{0}} \\
        & task3 & \fullresultcell{0}{0}{\textbf{0}}{0}{0}{\textbf{0}} & \fullresultcell{0}{0}{\textbf{0}}{0}{0}{\textbf{0}} & \fullresultcell{0}{0}{\textbf{0}}{0}{0}{\textbf{0}} & \fullresultcell{0}{0}{\textbf{0}}{0}{0}{\textbf{0}} & \fullresultcell{0}{0}{\textbf{0}}{0}{0}{\textbf{0}} & \fullresultcell{0}{0}{\textbf{0}}{0}{0}{\textbf{0}} & \fullresultcell{0}{0}{\textbf{0}}{0}{0}{\textbf{0}} & \fullresultcell{0}{0}{\textbf{0}}{0}{0}{\textbf{0}} & \fullresultcell{0}{0}{\textbf{0}}{0}{0}{\textbf{0}} \\
        & task4 & \fullresultcell{0}{0}{\textbf{0}}{0}{0}{\textbf{0}} & \fullresultcell{0}{0}{\textbf{0}}{0}{0}{\textbf{0}} & \fullresultcell{0}{0}{\textbf{0}}{0}{0}{\textbf{0}} & \fullresultcell{0}{0}{\textbf{0}}{0}{0}{\textbf{0}} & \fullresultcell{0}{0}{\textbf{0}}{0}{0}{\textbf{0}} & \fullresultcell{0}{0}{\textbf{0}}{0}{0}{\textbf{0}} & \fullresultcell{0}{0}{\textbf{0}}{0}{0}{\textbf{0}} & \fullresultcell{0}{0}{\textbf{0}}{0}{0}{\textbf{0}} & \fullresultcell{0}{0}{\textbf{0}}{0}{0}{\textbf{0}} \\
        & task5 & \fullresultcell{0}{0}{\textbf{0}}{0}{0}{\textbf{0}} & \fullresultcell{0}{0}{\textbf{0}}{0}{0}{\textbf{0}} & \fullresultcell{0}{0}{\textbf{0}}{0}{0}{\textbf{0}} & \fullresultcell{0}{0}{\textbf{0}}{0}{0}{\textbf{0}} & \fullresultcell{0}{0}{\textbf{0}}{0}{0}{\textbf{0}} & \fullresultcell{0}{0}{\textbf{0}}{0}{0}{\textbf{0}} & \fullresultcell{0}{0}{\textbf{0}}{0}{0}{\textbf{0}} & \fullresultcell{0}{0}{\textbf{0}}{0}{0}{\textbf{0}} & \fullresultcell{0}{0}{\textbf{0}}{0}{0}{\textbf{0}} \\

      \bottomrule
    \end{tabular}%
  }

  \end{sc}
  \end{small}
\end{table*}
\endgroup

\newpage

% Baseline columns: offline success rates as reported in the QAM, CGQ and FAN papers.
% Entries obtained under a different dataset size or training budget than ours are omitted.
\begin{table*}[ht]
  \caption{\textbf{Comparison with offline results reported in prior work.}
  Baseline success rates for IDQL, DSRL, QAM, ReBRAC, and FQL are from \citet{li2026qam}.
  DQC and CGQ results are from \citet{song2026chunk}, and FAN results are from \citet{lee2026fan}.
  Scores at least 95\% of the best value for each task are bolded.
  A dash (--) indicates that the source paper does not report a result with the same task variant,
  offline dataset size, and training budget as ours.}
  \vspace{5pt}
  \label{tab:prior_result}

  \centering
  \begin{small}
  \begin{sc}
  \renewcommand{\arraystretch}{0.9}
  \setlength{\tabcolsep}{4pt}

  \resizebox{\textwidth}{!}{%
    \begin{tabular}{llccccccccc}
      \toprule
      & &
      \multicolumn{4}{c}{Multi-step Flow Inference} &
      \multicolumn{5}{c}{Single-step Flow Inference} \\
      \cmidrule(lr){3-6}
      \cmidrule(lr){7-11}

      Task Env & Task
      & \textcolor{green3}{\textbf{IDQL}}
      & \textcolor{green3}{\textbf{DSRL}}
      & \textcolor{green3}{\textbf{QAM}}
      & \textcolor{green3}{\textbf{DQC}}
      & \textcolor{green3}{\textbf{ReBRAC}}
      & \textcolor{green3}{\textbf{FQL}}
      & \textcolor{green3}{\textbf{CGQ}}
      & \textcolor{green3}{\textbf{FAN}}
      & \textbf{NQA} \\
      \midrule

      \multirow{5}{*}{antmaze-large}
        & task1 & 41 & 62 & 77 & 72 & \textbf{98} & 93 & 88 & -- & 87 \\
        & task2 & 14 & 75 & 80 & 61 & \textbf{88} & \textbf{86} & 74 & -- & 80 \\
        & task3 & 54 & 81 & 89 & 74 & \textbf{98} & 59 & 92 & -- & 90 \\
        & task4 & 25 & 18 & 69 & 73 & \textbf{94} & 54 & 26 & -- & 85 \\
        & task5 & 45 & 69 & 89 & 74 & \textbf{95} & 86 & 55 & -- & 90 \\
      \midrule
      \multirow{5}{*}{antmaze-giant}
        & task1 & 0 & 0 & 7 & 0 & \textbf{36} & 0 & 0 & -- & 6 \\
        & task2 & 0 & 0 & 0 & 41 & 73 & 0 & 0 & -- & \textbf{82} \\
        & task3 & 1 & 0 & 0 & 1 & 13 & 0 & 0 & -- & \textbf{45} \\
        & task4 & 2 & 12 & 34 & 5 & \textbf{74} & 0 & 0 & -- & 40 \\
        & task5 & 2 & 2 & 49 & 2 & \textbf{89} & 0 & 17 & -- & 54 \\
      \midrule
      \multirow{5}{*}{antsoccer-arena}
        & task1 & -- & -- & -- & -- & -- & -- & -- & \textbf{89} & \textbf{90} \\
        & task2 & -- & -- & -- & -- & -- & -- & -- & \textbf{91} & \textbf{89} \\
        & task3 & -- & -- & -- & -- & -- & -- & -- & 49 & \textbf{56} \\
        & task4 & -- & -- & -- & -- & -- & -- & -- & 49 & \textbf{52} \\
        & task5 & -- & -- & -- & -- & -- & -- & -- & 21 & \textbf{27} \\
      \midrule
      \multirow{5}{*}{humanoidmaze-medium}
        & task1 & 86 & 49 & 40 & 87 & 38 & 34 & 0 & -- & \textbf{96} \\
        & task2 & 92 & 91 & \textbf{97} & \textbf{94} & 91 & \textbf{95} & 80 & -- & \textbf{98} \\
        & task3 & \textbf{93} & 36 & \textbf{96} & \textbf{94} & 83 & \textbf{96} & 26 & -- & \textbf{96} \\
        & task4 & 60 & 0 & 3 & \textbf{90} & 37 & 14 & 0 & -- & 75 \\
        & task5 & \textbf{98} & 90 & \textbf{99} & \textbf{98} & \textbf{96} & \textbf{99} & 62 & -- & \textbf{98} \\
      \midrule
      \multirow{5}{*}{humanoidmaze-large}
        & task1 & 36 & 14 & 6 & -- & 36 & 8 & -- & -- & \textbf{69} \\
        & task2 & 0 & 0 & 0 & -- & 1 & 0 & -- & -- & \textbf{30} \\
        & task3 & 55 & 1 & 16 & -- & 32 & 19 & -- & -- & \textbf{87} \\
        & task4 & 2 & 0 & 16 & -- & 10 & 9 & -- & -- & \textbf{51} \\
        & task5 & 29 & 2 & 19 & -- & 7 & 9 & -- & -- & \textbf{47} \\
      \midrule
      \multirow{5}{*}{cube-double}
        & task1 & 16 & \textbf{90} & 85 & 51 & 29 & 81 & 81 & 84 & \textbf{86} \\
        & task2 & 12 & \textbf{87} & 79 & 28 & 6 & 46 & 77 & 59 & 68 \\
        & task3 & 10 & \textbf{85} & 54 & 22 & 2 & 42 & 78 & 40 & 65 \\
        & task4 & 4 & \textbf{32} & 22 & 4 & 1 & 10 & 9 & 5 & \textbf{31} \\
        & task5 & 11 & 76 & \textbf{82} & 48 & 4 & 50 & 74 & 43 & 76 \\
      \midrule
      \multirow{5}{*}{cube-triple}
        & task1 & 2 & 7 & 14 & -- & 4 & 15 & -- & -- & \textbf{33} \\
        & task2 & 0 & 0 & 1 & -- & 0 & 0 & -- & -- & \textbf{4} \\
        & task3 & 0 & 0 & 2 & -- & 0 & 1 & -- & -- & \textbf{8} \\
        & task4 & 0 & 0 & 0 & -- & 0 & 0 & -- & -- & \textbf{3} \\
        & task5 & 0 & 0 & 0 & -- & 0 & 0 & -- & -- & \textbf{1} \\
      \midrule
      \multirow{5}{*}{cube-quadruple-100m}
        & task1 & 8 & 9 & 13 & -- & \textbf{35} & 11 & -- & -- & 30 \\
        & task2 & 0 & 1 & 0 & -- & \textbf{6} & 0 & -- & -- & 5 \\
        & task3 & 2 & 1 & 1 & -- & 3 & 0 & -- & -- & \textbf{7} \\
        & task4 & 0 & 0 & 0 & -- & 0 & 0 & -- & -- & 0 \\
        & task5 & 0 & 0 & 0 & -- & 0 & 0 & -- & -- & 0 \\
      \midrule
      \multirow{5}{*}{scene}
        & task1 & -- & -- & -- & -- & -- & -- & -- & \textbf{100} & \textbf{100} \\
        & task2 & -- & -- & -- & -- & -- & -- & -- & \textbf{96} & \textbf{96} \\
        & task3 & -- & -- & -- & -- & -- & -- & -- & \textbf{93} & \textbf{95} \\
        & task4 & -- & -- & -- & -- & -- & -- & -- & 0 & \textbf{97} \\
        & task5 & -- & -- & -- & -- & -- & -- & -- & 0 & \textbf{90} \\
      \midrule
      \multirow{5}{*}{puzzle-4x4}
        & task1 & -- & -- & -- & 13 & -- & -- & 65 & \textbf{83} & 66 \\
        & task2 & -- & -- & -- & 11 & -- & -- & 5 & 21 & \textbf{31} \\
        & task3 & -- & -- & -- & 6 & -- & -- & 51 & \textbf{81} & 50 \\
        & task4 & -- & -- & -- & 4 & -- & -- & 18 & 12 & \textbf{28} \\
        & task5 & -- & -- & -- & 3 & -- & -- & 2 & 13 & \textbf{31} \\

      \bottomrule
    \end{tabular}%
  }

  \end{sc}
  \end{small}
\end{table*}

Our baseline experiments use settings that may differ from those in the original papers,
including the discount factor and critic ensemble size. To complement these experiments,
\Cref{tab:prior_result} compares NQA with published offline success rates using the same task
variants, offline dataset sizes, and training budget of 1M gradient steps. The published results
retain the discount factors and other hyperparameters used in their source papers.
NQA achieves a higher average success rate than each baseline over the tasks for which that
baseline reports comparable results.

\end{document}